\documentclass[pdflatex,sn-apa]{sn-jnl}

\catcode`\|=12 % sn-jnl loads program.sty, which makes | active; pgfmath needs it as a character
\usepackage{tikz}
\usetikzlibrary{arrows.meta,positioning,fit,calc}
\usepackage[T1,T5]{fontenc}% T5 (Vietnamese) is the main encoding
\usepackage[utf8]{inputenc}
\usepackage{lmodern}
\usepackage[expansion=false]{microtype}% no font expansion: sizes in the PDF stay exact
\usepackage{graphicx}
\usepackage{url}
\makeatletter
\renewenvironment{APACrefURL}[1][]{\ifx\@empty#1\@empty\BRetrievedFrom\else\BRetrieved{#1}\fi\url}{}
\makeatother
\usepackage{booktabs}
\usepackage{multirow}
\usepackage{tabularx}
\usepackage{array}
\usepackage{amsmath}
\usepackage{amssymb}
\usepackage{pifont}
\usepackage{xcolor}
\usepackage{caption}
\newcommand{\cmark}{\ding{51}}
\newcommand{\xmark}{\ding{55}}
\newcommand{\pmark}{$\circ$}

\newif\ifshowphids \showphidsfalse
\newif\ifshowclaims \showclaimsfalse

\newcommand{\claim}[2]{#2\ifshowclaims\textsuperscript{\tiny\color{teal}\texttt{\detokenize{#1}}}\fi}

\makeatletter
\newcommand{\pvset}[2]{\expandafter\def\csname pv@\detokenize{#1}\endcsname{#2}}
\newcommand{\pvsetpct}[2]{\expandafter\def\csname pvpct@\detokenize{#1}\endcsname{#2}}
\newcommand{\ph@pending}[1]{\ifshowphids{\color{red}\scriptsize\texttt{\detokenize{#1}}}\else{\color{red}?.??}\fi}
\newcommand{\placeholder}[1]{%
  \ifcsname pv@\detokenize{#1}\endcsname\csname pv@\detokenize{#1}\endcsname\else\ph@pending{#1}\fi}
\newcommand{\placeholderpct}[1]{%
  \ifcsname pvpct@\detokenize{#1}\endcsname\ensuremath{\csname pvpct@\detokenize{#1}\endcsname}\else\ph@pending{#1}\fi}
\newcommand{\phreg}[3]{\expandafter\def\csname phreg@#1\endcsname{#2}}
\newcommand{\resultph}[1]{%
  \ifcsname phreg@#1\endcsname\else\PackageWarning{viomure}{Unregistered result placeholder #1}\fi
  \ifcsname pv@#1\endcsname\csname pv@#1\endcsname\else{\color{blue}[#1]}\fi}
\makeatother

\makeatletter
\newcommand{\ifgt}[4]{\ifcsname pv@\detokenize{#1}\endcsname\ifcsname pv@\detokenize{#2}\endcsname\edef\ig@a{\csname pv@\detokenize{#1}\endcsname}\edef\ig@b{\csname pv@\detokenize{#2}\endcsname}\pgfmathparse{\ig@a>\ig@b?1:0}\ifnum\pgfmathresult=1 #3\else #4\fi\else{\color{red}?}\fi\else{\color{red}?}\fi}
\makeatother
\makeatletter
\newcommand{\ifcell}[3]{\ifcsname pv@\detokenize{#1}\endcsname\edef\ic@tmp{\csname pv@\detokenize{#1}\endcsname}\def\ic@yes{yes}\ifx\ic@tmp\ic@yes #2\else #3\fi\else{\color{red}?}\fi}
\makeatother
\makeatletter
\newcommand{\placeholderpcti}[1]{\ifcsname pvpct@\detokenize{#1}\endcsname\pgfmathparse{int(round(\csname pvpct@\detokenize{#1}\endcsname))}\pgfmathresult\else\ph@pending{#1}\fi}
\makeatother
\makeatletter
\newcommand{\placeholderii}[1]{\ifcsname pv@\detokenize{#1}\endcsname\pgfmathprintnumber[fixed,zerofill,precision=2]{\csname pv@\detokenize{#1}\endcsname}\else\ph@pending{#1}\fi}
\makeatother
\makeatletter
\newcommand{\pval}[1]{\ifcsname pv@\detokenize{#1@p}\endcsname\csname pv@\detokenize{#1@p}\endcsname\else\ph@pending{#1}\fi}
\makeatother
\newcommand{\ExpCell}[1]{\ifcsname #1\endcsname\csname #1\endcsname\else{\color{red}?.??}\fi}
\newcommand{\ExpPct}[1]{\ifcsname #1\endcsname\pgfmathparse{\csname #1\endcsname/100}\pgfmathprintnumber[fixed,zerofill,precision=2]{\pgfmathresult}\else{\color{red}?.??}\fi}
\newcommand{\AsPct}[1]{\pgfmathparse{100*(#1)}\pgfmathprintnumber[fixed,precision=0]{\pgfmathresult}}

\phreg{R01}{P06}{best P1 (max over leaderboard:*:P1) and its model}
\phreg{R02}{P06}{one-sentence spread / rank-interval overlap summary, written from the filled table}
\phreg{R03}{P06}{count of models with cite_F1 <= P1 - 0.10 (BINDING rule 'well below', paper/README.md) | leaderboard}
\phreg{R04}{P20}{count of models with verdict_coverage < 0.8 | format_compliance}
\phreg{R05}{P01}{'exceeds' / 'does not exceed' from h1_pooled:H1_HT:test_pass}
\phreg{R07}{P01}{min per-model H1_HT over the pool | h1_models}
\phreg{R08}{P01}{max per-model H1_HT over the pool | h1_models}
\phreg{R09}{P01}{count of models excluded from H1 (< 30 answer-correct) | h1_models:*:excluded}
\phreg{R10}{P16}{min lower_one_sided over computable AC-9 variants | robustness}
\phreg{R11}{P16}{max lower_one_sided over computable AC-9 variants | robustness}
\phreg{R12}{P24}{count of models with chitchat_abstention >= 0.95 (BINDING rule 'near ceiling', paper/README.md) | leaderboard}
\phreg{R13}{P05}{C5 exploratory delta with CI and BH p | results/leaderboard.json (not yet a cell)}

\phreg{D01}{P31}{cross-gold vs clean distractor citation rate ratio / difference with CI}
\phreg{D02}{P31}{P1 change under evidence-order permutation, CI}

\phreg{M01}{P23}{max closed-book answer-correct rate on HAVE test | memorisation}
\phreg{M02}{P23}{count of flagged models | memorisation:*:flag}

\phreg{P01}{P18}{mean directional delta P(answer|no block) - P(answer|None) over models | twin_probe}
\phreg{P02}{P18}{range of per-model delta | twin_probe}
\phreg{P03}{P18}{CHITCHAT self-flip noise floor | twin_probe:*:noise_floor}
\phreg{P04}{P18}{share of no-context answers with >= 1 invented specific (rule pass, user-checked on 30)}

\phreg{Q01}{P21}{max |P1 delta| vi_T1 - vi_T0 over models | prompt_sensitivity}
\phreg{Q02}{P21}{max |verdict_coverage delta| | prompt_sensitivity}
\phreg{Q03}{P34}{ladders with monotone P1 in size (of 4)}
\phreg{Q04}{P34}{thinking-on minus thinking-off P1 (Qwen3.5), CI}

\phreg{X01}{P25}{Stage-1 registration date (annotated tag, X-33)}
\phreg{X02}{P29}{closed-model re-run agreement on 50 probe items (decision-level and exact text)}
\phreg{X03}{P35}{refusal-detector precision / recall on the 60-item audit, Wilson CIs}
\phreg{X04}{P01}{MDE rerun on E-00 dev-150 outcomes (replaces the synthetic 0.14 if > 0.18)}
\phreg{X05}{P36}{AC-16 Sailor2 short/long prompt parity outcome}
\phreg{X06}{P25}{Stage-2 registration date (annotated tag, X-31/X-33)}
\phreg{X07}{P29}{total GPU-hours from run manifests (all stacks)}
\phreg{X07a}{P29}{GPU-hours, local A100 (run manifests)}
\phreg{X07b}{P29}{GPU-hours, rented A100 80GB (run manifests)}
\phreg{X07c}{P29}{GPU-hours, rented RTX 5090 (run manifests)}
\phreg{X08}{P29}{total API cost USD (cost ledger, final)}
\phreg{X09}{P29}{D-1 Min-K\% equivalence check result (d1_plp_equivalence.json)}
\phreg{X10}{P29}{vast RTX 5090 / A100 vs local A100 fidelity check (results/vast_check_report.md)}
\phreg{H1a}{P01}{EXPLORATORY: points of H1 from answers with >= 1 statement judged unsupported by its own citations (ii-a) | h1 decomposition}
\phreg{H1b}{P01}{EXPLORATORY: points of H1 from answers whose statements are all supported but cite no gold sentence (ii-b) | h1 decomposition}
\phreg{H1s}{P01}{EXPLORATORY: support-only H1 (gold-sentence clause dropped), pooled, with one-sided lower bound | h1 decomposition}

\providecommand{\InsM}[2]{\ifcsname ins@#1@#2\endcsname\csname ins@#1@#2\endcsname\else{\color{red}?.??}\fi}
\expandafter\def\csname ins@acc@Gemma-4-26B-A4B\endcsname{0.88}
\expandafter\def\csname ins@accHT@Gemma-4-26B-A4B\endcsname{0.90}
\expandafter\def\csname ins@accHTHi@Gemma-4-26B-A4B\endcsname{0.95}
\expandafter\def\csname ins@accHTLo@Gemma-4-26B-A4B\endcsname{0.84}
\expandafter\def\csname ins@accHi@Gemma-4-26B-A4B\endcsname{0.94}
\expandafter\def\csname ins@accLo@Gemma-4-26B-A4B\endcsname{0.83}
\expandafter\def\csname ins@accU@Gemma-4-26B-A4B\endcsname{0.88}
\expandafter\def\csname ins@accUHi@Gemma-4-26B-A4B\endcsname{0.94}
\expandafter\def\csname ins@accULo@Gemma-4-26B-A4B\endcsname{0.83}
\expandafter\def\csname ins@accW@Gemma-4-26B-A4B\endcsname{0.90}
\expandafter\def\csname ins@accWHi@Gemma-4-26B-A4B\endcsname{0.95}
\expandafter\def\csname ins@accWLo@Gemma-4-26B-A4B\endcsname{0.84}
\expandafter\def\csname ins@gapCommonJudge@Gemma-4-26B-A4B\endcsname{0.44}
\expandafter\def\csname ins@gapCommonJudgeHi@Gemma-4-26B-A4B\endcsname{0.55}
\expandafter\def\csname ins@gapCommonJudgeLo@Gemma-4-26B-A4B\endcsname{0.33}
\expandafter\def\csname ins@gapNonclaim@Gemma-4-26B-A4B\endcsname{0.15}
\expandafter\def\csname ins@gapNonclaimHi@Gemma-4-26B-A4B\endcsname{0.26}
\expandafter\def\csname ins@gapNonclaimLo@Gemma-4-26B-A4B\endcsname{0.06}
\expandafter\def\csname ins@gapParagraph@Gemma-4-26B-A4B\endcsname{0.28}
\expandafter\def\csname ins@gapParagraphHi@Gemma-4-26B-A4B\endcsname{0.38}
\expandafter\def\csname ins@gapParagraphLo@Gemma-4-26B-A4B\endcsname{0.17}
\expandafter\def\csname ins@gapU@Gemma-4-26B-A4B\endcsname{0.45}
\expandafter\def\csname ins@gapUHi@Gemma-4-26B-A4B\endcsname{0.54}
\expandafter\def\csname ins@gapULo@Gemma-4-26B-A4B\endcsname{0.35}
\expandafter\def\csname ins@gapW@Gemma-4-26B-A4B\endcsname{0.44}
\expandafter\def\csname ins@gapWHi@Gemma-4-26B-A4B\endcsname{0.55}
\expandafter\def\csname ins@gapWLo@Gemma-4-26B-A4B\endcsname{0.33}
\expandafter\def\csname ins@lengap@Gemma-4-26B-A4B\endcsname{0.03}
\expandafter\def\csname ins@lengapHi@Gemma-4-26B-A4B\endcsname{0.06}
\expandafter\def\csname ins@lengapLo@Gemma-4-26B-A4B\endcsname{0.00}
\expandafter\def\csname ins@lengapU@Gemma-4-26B-A4B\endcsname{0.03}
\expandafter\def\csname ins@lengapUHi@Gemma-4-26B-A4B\endcsname{0.06}
\expandafter\def\csname ins@lengapULo@Gemma-4-26B-A4B\endcsname{0.00}
\expandafter\def\csname ins@lengapW@Gemma-4-26B-A4B\endcsname{0.03}
\expandafter\def\csname ins@lengapWHi@Gemma-4-26B-A4B\endcsname{0.06}
\expandafter\def\csname ins@lengapWLo@Gemma-4-26B-A4B\endcsname{0.00}
\expandafter\def\csname ins@missing@Gemma-4-26B-A4B\endcsname{0}
\expandafter\def\csname ins@missingHT@Gemma-4-26B-A4B\endcsname{0}
\expandafter\def\csname ins@multiShare@Gemma-4-26B-A4B\endcsname{78}
\expandafter\def\csname ins@noctxW@Gemma-4-26B-A4B\endcsname{1.00}
\expandafter\def\csname ins@noctxWHi@Gemma-4-26B-A4B\endcsname{1.00}
\expandafter\def\csname ins@noctxWLo@Gemma-4-26B-A4B\endcsname{1.00}
\expandafter\def\csname ins@offbyoneHT@Gemma-4-26B-A4B\endcsname{3}
\expandafter\def\csname ins@overrefW@Gemma-4-26B-A4B\endcsname{0.01}
\expandafter\def\csname ins@overrefWHi@Gemma-4-26B-A4B\endcsname{0.03}
\expandafter\def\csname ins@overrefWLo@Gemma-4-26B-A4B\endcsname{0.00}
\expandafter\def\csname ins@pOneHT@Gemma-4-26B-A4B\endcsname{0.50}
\expandafter\def\csname ins@pOneHTHi@Gemma-4-26B-A4B\endcsname{0.61}
\expandafter\def\csname ins@pOneHTLo@Gemma-4-26B-A4B\endcsname{0.41}
\expandafter\def\csname ins@pOneU@Gemma-4-26B-A4B\endcsname{0.49}
\expandafter\def\csname ins@pOneUHi@Gemma-4-26B-A4B\endcsname{0.59}
\expandafter\def\csname ins@pOneULo@Gemma-4-26B-A4B\endcsname{0.40}
\expandafter\def\csname ins@pOneW@Gemma-4-26B-A4B\endcsname{0.50}
\expandafter\def\csname ins@pOneWHi@Gemma-4-26B-A4B\endcsname{0.61}
\expandafter\def\csname ins@pOneWLo@Gemma-4-26B-A4B\endcsname{0.41}
\expandafter\def\csname ins@refusalW@Gemma-4-26B-A4B\endcsname{0.93}
\expandafter\def\csname ins@refusalWHi@Gemma-4-26B-A4B\endcsname{1.00}
\expandafter\def\csname ins@refusalWLo@Gemma-4-26B-A4B\endcsname{0.83}
\expandafter\def\csname ins@stprecision@Gemma-4-26B-A4B\endcsname{0.99}
\expandafter\def\csname ins@stprecisionHi@Gemma-4-26B-A4B\endcsname{1.00}
\expandafter\def\csname ins@stprecisionLo@Gemma-4-26B-A4B\endcsname{0.98}
\expandafter\def\csname ins@strecall@Gemma-4-26B-A4B\endcsname{0.77}
\expandafter\def\csname ins@strecallHi@Gemma-4-26B-A4B\endcsname{0.82}
\expandafter\def\csname ins@strecallLo@Gemma-4-26B-A4B\endcsname{0.71}
\expandafter\def\csname ins@supNonGold@Gemma-4-26B-A4B\endcsname{18}
\expandafter\def\csname ins@tsPerStD@Gemma-4-26B-A4B\endcsname{-0.04}
\expandafter\def\csname ins@tsPerStS@Gemma-4-26B-A4B\endcsname{0.98}
\expandafter\def\csname ins@tsPerStT@Gemma-4-26B-A4B\endcsname{1.02}
\expandafter\def\csname ins@tsPrecD@Gemma-4-26B-A4B\endcsname{0.00}
\expandafter\def\csname ins@tsPrecS@Gemma-4-26B-A4B\endcsname{0.68}
\expandafter\def\csname ins@tsPrecT@Gemma-4-26B-A4B\endcsname{0.68}
\expandafter\def\csname ins@undercited@Gemma-4-26B-A4B\endcsname{94}
\expandafter\def\csname ins@undercitedHT@Gemma-4-26B-A4B\endcsname{94}
\expandafter\def\csname ins@unsupotherHT@Gemma-4-26B-A4B\endcsname{3}
\expandafter\def\csname ins@unsupported@Gemma-4-26B-A4B\endcsname{6}
\expandafter\def\csname ins@unsupportedHT@Gemma-4-26B-A4B\endcsname{6}
\expandafter\def\csname ins@valid@Gemma-4-26B-A4B\endcsname{0.55}
\expandafter\def\csname ins@validHT@Gemma-4-26B-A4B\endcsname{0.56}
\expandafter\def\csname ins@validHTHi@Gemma-4-26B-A4B\endcsname{0.67}
\expandafter\def\csname ins@validHTLo@Gemma-4-26B-A4B\endcsname{0.45}
\expandafter\def\csname ins@validHi@Gemma-4-26B-A4B\endcsname{0.65}
\expandafter\def\csname ins@validLo@Gemma-4-26B-A4B\endcsname{0.46}
\expandafter\def\csname ins@acc@Gemma-4-E2B\endcsname{0.70}
\expandafter\def\csname ins@accHT@Gemma-4-E2B\endcsname{0.72}
\expandafter\def\csname ins@accHTHi@Gemma-4-E2B\endcsname{0.81}
\expandafter\def\csname ins@accHTLo@Gemma-4-E2B\endcsname{0.63}
\expandafter\def\csname ins@accHi@Gemma-4-E2B\endcsname{0.78}
\expandafter\def\csname ins@accLo@Gemma-4-E2B\endcsname{0.63}
\expandafter\def\csname ins@accU@Gemma-4-E2B\endcsname{0.70}
\expandafter\def\csname ins@accUHi@Gemma-4-E2B\endcsname{0.78}
\expandafter\def\csname ins@accULo@Gemma-4-E2B\endcsname{0.63}
\expandafter\def\csname ins@accW@Gemma-4-E2B\endcsname{0.72}
\expandafter\def\csname ins@accWHi@Gemma-4-E2B\endcsname{0.81}
\expandafter\def\csname ins@accWLo@Gemma-4-E2B\endcsname{0.63}
\expandafter\def\csname ins@gapCommonJudge@Gemma-4-E2B\endcsname{0.62}
\expandafter\def\csname ins@gapCommonJudgeHi@Gemma-4-E2B\endcsname{0.72}
\expandafter\def\csname ins@gapCommonJudgeLo@Gemma-4-E2B\endcsname{0.50}
\expandafter\def\csname ins@gapNonclaim@Gemma-4-E2B\endcsname{0.51}
\expandafter\def\csname ins@gapNonclaimHi@Gemma-4-E2B\endcsname{0.62}
\expandafter\def\csname ins@gapNonclaimLo@Gemma-4-E2B\endcsname{0.39}
\expandafter\def\csname ins@gapParagraph@Gemma-4-E2B\endcsname{0.34}
\expandafter\def\csname ins@gapParagraphHi@Gemma-4-E2B\endcsname{0.43}
\expandafter\def\csname ins@gapParagraphLo@Gemma-4-E2B\endcsname{0.24}
\expandafter\def\csname ins@gapU@Gemma-4-E2B\endcsname{0.60}
\expandafter\def\csname ins@gapUHi@Gemma-4-E2B\endcsname{0.70}
\expandafter\def\csname ins@gapULo@Gemma-4-E2B\endcsname{0.49}
\expandafter\def\csname ins@gapW@Gemma-4-E2B\endcsname{0.62}
\expandafter\def\csname ins@gapWHi@Gemma-4-E2B\endcsname{0.72}
\expandafter\def\csname ins@gapWLo@Gemma-4-E2B\endcsname{0.50}
\expandafter\def\csname ins@lengap@Gemma-4-E2B\endcsname{0.24}
\expandafter\def\csname ins@lengapHi@Gemma-4-E2B\endcsname{0.34}
\expandafter\def\csname ins@lengapLo@Gemma-4-E2B\endcsname{0.14}
\expandafter\def\csname ins@lengapU@Gemma-4-E2B\endcsname{0.22}
\expandafter\def\csname ins@lengapUHi@Gemma-4-E2B\endcsname{0.31}
\expandafter\def\csname ins@lengapULo@Gemma-4-E2B\endcsname{0.13}
\expandafter\def\csname ins@lengapW@Gemma-4-E2B\endcsname{0.24}
\expandafter\def\csname ins@lengapWHi@Gemma-4-E2B\endcsname{0.34}
\expandafter\def\csname ins@lengapWLo@Gemma-4-E2B\endcsname{0.14}
\expandafter\def\csname ins@missing@Gemma-4-E2B\endcsname{8}
\expandafter\def\csname ins@missingHT@Gemma-4-E2B\endcsname{6}
\expandafter\def\csname ins@multiShare@Gemma-4-E2B\endcsname{61}
\expandafter\def\csname ins@noctxW@Gemma-4-E2B\endcsname{1.00}
\expandafter\def\csname ins@noctxWHi@Gemma-4-E2B\endcsname{1.00}
\expandafter\def\csname ins@noctxWLo@Gemma-4-E2B\endcsname{1.00}
\expandafter\def\csname ins@offbyoneHT@Gemma-4-E2B\endcsname{5}
\expandafter\def\csname ins@overrefW@Gemma-4-E2B\endcsname{0.02}
\expandafter\def\csname ins@overrefWHi@Gemma-4-E2B\endcsname{0.05}
\expandafter\def\csname ins@overrefWLo@Gemma-4-E2B\endcsname{0.00}
\expandafter\def\csname ins@pOneHT@Gemma-4-E2B\endcsname{0.28}
\expandafter\def\csname ins@pOneHTHi@Gemma-4-E2B\endcsname{0.35}
\expandafter\def\csname ins@pOneHTLo@Gemma-4-E2B\endcsname{0.20}
\expandafter\def\csname ins@pOneU@Gemma-4-E2B\endcsname{0.28}
\expandafter\def\csname ins@pOneUHi@Gemma-4-E2B\endcsname{0.36}
\expandafter\def\csname ins@pOneULo@Gemma-4-E2B\endcsname{0.21}
\expandafter\def\csname ins@pOneW@Gemma-4-E2B\endcsname{0.28}
\expandafter\def\csname ins@pOneWHi@Gemma-4-E2B\endcsname{0.35}
\expandafter\def\csname ins@pOneWLo@Gemma-4-E2B\endcsname{0.20}
\expandafter\def\csname ins@refusalW@Gemma-4-E2B\endcsname{0.48}
\expandafter\def\csname ins@refusalWHi@Gemma-4-E2B\endcsname{0.66}
\expandafter\def\csname ins@refusalWLo@Gemma-4-E2B\endcsname{0.30}
\expandafter\def\csname ins@stprecision@Gemma-4-E2B\endcsname{0.91}
\expandafter\def\csname ins@stprecisionHi@Gemma-4-E2B\endcsname{0.95}
\expandafter\def\csname ins@stprecisionLo@Gemma-4-E2B\endcsname{0.86}
\expandafter\def\csname ins@strecall@Gemma-4-E2B\endcsname{0.61}
\expandafter\def\csname ins@strecallHi@Gemma-4-E2B\endcsname{0.66}
\expandafter\def\csname ins@strecallLo@Gemma-4-E2B\endcsname{0.56}
\expandafter\def\csname ins@supNonGold@Gemma-4-E2B\endcsname{20}
\expandafter\def\csname ins@tsPerStD@Gemma-4-E2B\endcsname{-0.22}
\expandafter\def\csname ins@tsPerStS@Gemma-4-E2B\endcsname{0.97}
\expandafter\def\csname ins@tsPerStT@Gemma-4-E2B\endcsname{1.19}
\expandafter\def\csname ins@tsPrecD@Gemma-4-E2B\endcsname{+0.05}
\expandafter\def\csname ins@tsPrecS@Gemma-4-E2B\endcsname{0.59}
\expandafter\def\csname ins@tsPrecT@Gemma-4-E2B\endcsname{0.53}
\expandafter\def\csname ins@undercited@Gemma-4-E2B\endcsname{63}
\expandafter\def\csname ins@undercitedHT@Gemma-4-E2B\endcsname{61}
\expandafter\def\csname ins@unsupotherHT@Gemma-4-E2B\endcsname{29}
\expandafter\def\csname ins@unsupported@Gemma-4-E2B\endcsname{29}
\expandafter\def\csname ins@unsupportedHT@Gemma-4-E2B\endcsname{33}
\expandafter\def\csname ins@valid@Gemma-4-E2B\endcsname{0.40}
\expandafter\def\csname ins@validHT@Gemma-4-E2B\endcsname{0.38}
\expandafter\def\csname ins@validHTHi@Gemma-4-E2B\endcsname{0.50}
\expandafter\def\csname ins@validHTLo@Gemma-4-E2B\endcsname{0.28}
\expandafter\def\csname ins@validHi@Gemma-4-E2B\endcsname{0.51}
\expandafter\def\csname ins@validLo@Gemma-4-E2B\endcsname{0.30}
\expandafter\def\csname ins@acc@Llama-3.1-8B\endcsname{0.50}
\expandafter\def\csname ins@accHT@Llama-3.1-8B\endcsname{0.52}
\expandafter\def\csname ins@accHTHi@Llama-3.1-8B\endcsname{0.60}
\expandafter\def\csname ins@accHTLo@Llama-3.1-8B\endcsname{0.44}
\expandafter\def\csname ins@accHi@Llama-3.1-8B\endcsname{0.58}
\expandafter\def\csname ins@accLo@Llama-3.1-8B\endcsname{0.43}
\expandafter\def\csname ins@accU@Llama-3.1-8B\endcsname{0.50}
\expandafter\def\csname ins@accUHi@Llama-3.1-8B\endcsname{0.58}
\expandafter\def\csname ins@accULo@Llama-3.1-8B\endcsname{0.43}
\expandafter\def\csname ins@accW@Llama-3.1-8B\endcsname{0.52}
\expandafter\def\csname ins@accWHi@Llama-3.1-8B\endcsname{0.60}
\expandafter\def\csname ins@accWLo@Llama-3.1-8B\endcsname{0.44}
\expandafter\def\csname ins@gapCommonJudge@Llama-3.1-8B\endcsname{0.66}
\expandafter\def\csname ins@gapCommonJudgeHi@Llama-3.1-8B\endcsname{0.76}
\expandafter\def\csname ins@gapCommonJudgeLo@Llama-3.1-8B\endcsname{0.55}
\expandafter\def\csname ins@gapNonclaim@Llama-3.1-8B\endcsname{0.64}
\expandafter\def\csname ins@gapNonclaimHi@Llama-3.1-8B\endcsname{0.74}
\expandafter\def\csname ins@gapNonclaimLo@Llama-3.1-8B\endcsname{0.52}
\expandafter\def\csname ins@gapParagraph@Llama-3.1-8B\endcsname{0.49}
\expandafter\def\csname ins@gapParagraphHi@Llama-3.1-8B\endcsname{0.60}
\expandafter\def\csname ins@gapParagraphLo@Llama-3.1-8B\endcsname{0.36}
\expandafter\def\csname ins@gapU@Llama-3.1-8B\endcsname{0.64}
\expandafter\def\csname ins@gapUHi@Llama-3.1-8B\endcsname{0.74}
\expandafter\def\csname ins@gapULo@Llama-3.1-8B\endcsname{0.52}
\expandafter\def\csname ins@gapW@Llama-3.1-8B\endcsname{0.64}
\expandafter\def\csname ins@gapWHi@Llama-3.1-8B\endcsname{0.74}
\expandafter\def\csname ins@gapWLo@Llama-3.1-8B\endcsname{0.52}
\expandafter\def\csname ins@lengap@Llama-3.1-8B\endcsname{0.48}
\expandafter\def\csname ins@lengapHi@Llama-3.1-8B\endcsname{0.59}
\expandafter\def\csname ins@lengapLo@Llama-3.1-8B\endcsname{0.35}
\expandafter\def\csname ins@lengapU@Llama-3.1-8B\endcsname{0.48}
\expandafter\def\csname ins@lengapUHi@Llama-3.1-8B\endcsname{0.58}
\expandafter\def\csname ins@lengapULo@Llama-3.1-8B\endcsname{0.35}
\expandafter\def\csname ins@lengapW@Llama-3.1-8B\endcsname{0.48}
\expandafter\def\csname ins@lengapWHi@Llama-3.1-8B\endcsname{0.59}
\expandafter\def\csname ins@lengapWLo@Llama-3.1-8B\endcsname{0.35}
\expandafter\def\csname ins@missing@Llama-3.1-8B\endcsname{13}
\expandafter\def\csname ins@missingHT@Llama-3.1-8B\endcsname{13}
\expandafter\def\csname ins@multiShare@Llama-3.1-8B\endcsname{36}
\expandafter\def\csname ins@noctxW@Llama-3.1-8B\endcsname{1.00}
\expandafter\def\csname ins@noctxWHi@Llama-3.1-8B\endcsname{1.00}
\expandafter\def\csname ins@noctxWLo@Llama-3.1-8B\endcsname{1.00}
\expandafter\def\csname ins@offbyoneHT@Llama-3.1-8B\endcsname{31}
\expandafter\def\csname ins@overrefW@Llama-3.1-8B\endcsname{0.05}
\expandafter\def\csname ins@overrefWHi@Llama-3.1-8B\endcsname{0.09}
\expandafter\def\csname ins@overrefWLo@Llama-3.1-8B\endcsname{0.02}
\expandafter\def\csname ins@pOneHT@Llama-3.1-8B\endcsname{0.19}
\expandafter\def\csname ins@pOneHTHi@Llama-3.1-8B\endcsname{0.25}
\expandafter\def\csname ins@pOneHTLo@Llama-3.1-8B\endcsname{0.13}
\expandafter\def\csname ins@pOneU@Llama-3.1-8B\endcsname{0.18}
\expandafter\def\csname ins@pOneUHi@Llama-3.1-8B\endcsname{0.24}
\expandafter\def\csname ins@pOneULo@Llama-3.1-8B\endcsname{0.13}
\expandafter\def\csname ins@pOneW@Llama-3.1-8B\endcsname{0.19}
\expandafter\def\csname ins@pOneWHi@Llama-3.1-8B\endcsname{0.25}
\expandafter\def\csname ins@pOneWLo@Llama-3.1-8B\endcsname{0.13}
\expandafter\def\csname ins@refusalW@Llama-3.1-8B\endcsname{0.65}
\expandafter\def\csname ins@refusalWHi@Llama-3.1-8B\endcsname{0.82}
\expandafter\def\csname ins@refusalWLo@Llama-3.1-8B\endcsname{0.48}
\expandafter\def\csname ins@stprecision@Llama-3.1-8B\endcsname{0.46}
\expandafter\def\csname ins@stprecisionHi@Llama-3.1-8B\endcsname{0.57}
\expandafter\def\csname ins@stprecisionLo@Llama-3.1-8B\endcsname{0.36}
\expandafter\def\csname ins@strecall@Llama-3.1-8B\endcsname{0.20}
\expandafter\def\csname ins@strecallHi@Llama-3.1-8B\endcsname{0.28}
\expandafter\def\csname ins@strecallLo@Llama-3.1-8B\endcsname{0.15}
\expandafter\def\csname ins@supNonGold@Llama-3.1-8B\endcsname{9}
\expandafter\def\csname ins@tsPerStD@Llama-3.1-8B\endcsname{-0.99}
\expandafter\def\csname ins@tsPerStS@Llama-3.1-8B\endcsname{1.08}
\expandafter\def\csname ins@tsPerStT@Llama-3.1-8B\endcsname{2.07}
\expandafter\def\csname ins@tsPrecD@Llama-3.1-8B\endcsname{-0.02}
\expandafter\def\csname ins@tsPrecS@Llama-3.1-8B\endcsname{0.38}
\expandafter\def\csname ins@tsPrecT@Llama-3.1-8B\endcsname{0.40}
\expandafter\def\csname ins@undercited@Llama-3.1-8B\endcsname{26}
\expandafter\def\csname ins@undercitedHT@Llama-3.1-8B\endcsname{25}
\expandafter\def\csname ins@unsupotherHT@Llama-3.1-8B\endcsname{32}
\expandafter\def\csname ins@unsupported@Llama-3.1-8B\endcsname{62}
\expandafter\def\csname ins@unsupportedHT@Llama-3.1-8B\endcsname{62}
\expandafter\def\csname ins@valid@Llama-3.1-8B\endcsname{0.36}
\expandafter\def\csname ins@validHT@Llama-3.1-8B\endcsname{0.36}
\expandafter\def\csname ins@validHTHi@Llama-3.1-8B\endcsname{0.48}
\expandafter\def\csname ins@validHTLo@Llama-3.1-8B\endcsname{0.26}
\expandafter\def\csname ins@validHi@Llama-3.1-8B\endcsname{0.48}
\expandafter\def\csname ins@validLo@Llama-3.1-8B\endcsname{0.26}
\expandafter\def\csname ins@acc@Llama-3.2-3B\endcsname{0.28}
\expandafter\def\csname ins@accHT@Llama-3.2-3B\endcsname{0.30}
\expandafter\def\csname ins@accHTHi@Llama-3.2-3B\endcsname{0.42}
\expandafter\def\csname ins@accHTLo@Llama-3.2-3B\endcsname{0.19}
\expandafter\def\csname ins@accHi@Llama-3.2-3B\endcsname{0.37}
\expandafter\def\csname ins@accLo@Llama-3.2-3B\endcsname{0.20}
\expandafter\def\csname ins@accU@Llama-3.2-3B\endcsname{0.28}
\expandafter\def\csname ins@accUHi@Llama-3.2-3B\endcsname{0.37}
\expandafter\def\csname ins@accULo@Llama-3.2-3B\endcsname{0.20}
\expandafter\def\csname ins@accW@Llama-3.2-3B\endcsname{0.30}
\expandafter\def\csname ins@accWHi@Llama-3.2-3B\endcsname{0.42}
\expandafter\def\csname ins@accWLo@Llama-3.2-3B\endcsname{0.19}
\expandafter\def\csname ins@gapCommonJudge@Llama-3.2-3B\endcsname{0.92}
\expandafter\def\csname ins@gapCommonJudgeHi@Llama-3.2-3B\endcsname{1.00}
\expandafter\def\csname ins@gapCommonJudgeLo@Llama-3.2-3B\endcsname{0.81}
\expandafter\def\csname ins@gapNonclaim@Llama-3.2-3B\endcsname{0.92}
\expandafter\def\csname ins@gapNonclaimHi@Llama-3.2-3B\endcsname{1.00}
\expandafter\def\csname ins@gapNonclaimLo@Llama-3.2-3B\endcsname{0.80}
\expandafter\def\csname ins@gapParagraph@Llama-3.2-3B\endcsname{0.82}
\expandafter\def\csname ins@gapParagraphHi@Llama-3.2-3B\endcsname{0.94}
\expandafter\def\csname ins@gapParagraphLo@Llama-3.2-3B\endcsname{0.62}
\expandafter\def\csname ins@gapU@Llama-3.2-3B\endcsname{0.91}
\expandafter\def\csname ins@gapUHi@Llama-3.2-3B\endcsname{1.00}
\expandafter\def\csname ins@gapULo@Llama-3.2-3B\endcsname{0.79}
\expandafter\def\csname ins@gapW@Llama-3.2-3B\endcsname{0.92}
\expandafter\def\csname ins@gapWHi@Llama-3.2-3B\endcsname{1.00}
\expandafter\def\csname ins@gapWLo@Llama-3.2-3B\endcsname{0.80}
\expandafter\def\csname ins@lengap@Llama-3.2-3B\endcsname{0.82}
\expandafter\def\csname ins@lengapHi@Llama-3.2-3B\endcsname{0.94}
\expandafter\def\csname ins@lengapLo@Llama-3.2-3B\endcsname{0.62}
\expandafter\def\csname ins@lengapU@Llama-3.2-3B\endcsname{0.79}
\expandafter\def\csname ins@lengapUHi@Llama-3.2-3B\endcsname{0.92}
\expandafter\def\csname ins@lengapULo@Llama-3.2-3B\endcsname{0.62}
\expandafter\def\csname ins@lengapW@Llama-3.2-3B\endcsname{0.82}
\expandafter\def\csname ins@lengapWHi@Llama-3.2-3B\endcsname{0.94}
\expandafter\def\csname ins@lengapWLo@Llama-3.2-3B\endcsname{0.62}
\expandafter\def\csname ins@missing@Llama-3.2-3B\endcsname{10}
\expandafter\def\csname ins@missingHT@Llama-3.2-3B\endcsname{9}
\expandafter\def\csname ins@multiShare@Llama-3.2-3B\endcsname{50}
\expandafter\def\csname ins@noctxW@Llama-3.2-3B\endcsname{1.00}
\expandafter\def\csname ins@noctxWHi@Llama-3.2-3B\endcsname{1.00}
\expandafter\def\csname ins@noctxWLo@Llama-3.2-3B\endcsname{1.00}
\expandafter\def\csname ins@offbyoneHT@Llama-3.2-3B\endcsname{35}
\expandafter\def\csname ins@overrefW@Llama-3.2-3B\endcsname{0.11}
\expandafter\def\csname ins@overrefWHi@Llama-3.2-3B\endcsname{0.17}
\expandafter\def\csname ins@overrefWLo@Llama-3.2-3B\endcsname{0.05}
\expandafter\def\csname ins@pOneHT@Llama-3.2-3B\endcsname{0.02}
\expandafter\def\csname ins@pOneHTHi@Llama-3.2-3B\endcsname{0.05}
\expandafter\def\csname ins@pOneHTLo@Llama-3.2-3B\endcsname{0.00}
\expandafter\def\csname ins@pOneU@Llama-3.2-3B\endcsname{0.02}
\expandafter\def\csname ins@pOneUHi@Llama-3.2-3B\endcsname{0.06}
\expandafter\def\csname ins@pOneULo@Llama-3.2-3B\endcsname{0.00}
\expandafter\def\csname ins@pOneW@Llama-3.2-3B\endcsname{0.02}
\expandafter\def\csname ins@pOneWHi@Llama-3.2-3B\endcsname{0.05}
\expandafter\def\csname ins@pOneWLo@Llama-3.2-3B\endcsname{0.00}
\expandafter\def\csname ins@refusalW@Llama-3.2-3B\endcsname{0.28}
\expandafter\def\csname ins@refusalWHi@Llama-3.2-3B\endcsname{0.45}
\expandafter\def\csname ins@refusalWLo@Llama-3.2-3B\endcsname{0.13}
\expandafter\def\csname ins@stprecision@Llama-3.2-3B\endcsname{0.19}
\expandafter\def\csname ins@stprecisionHi@Llama-3.2-3B\endcsname{0.27}
\expandafter\def\csname ins@stprecisionLo@Llama-3.2-3B\endcsname{0.12}
\expandafter\def\csname ins@strecall@Llama-3.2-3B\endcsname{0.07}
\expandafter\def\csname ins@strecallHi@Llama-3.2-3B\endcsname{0.11}
\expandafter\def\csname ins@strecallLo@Llama-3.2-3B\endcsname{0.04}
\expandafter\def\csname ins@supNonGold@Llama-3.2-3B\endcsname{33}
\expandafter\def\csname ins@undercited@Llama-3.2-3B\endcsname{13}
\expandafter\def\csname ins@undercitedHT@Llama-3.2-3B\endcsname{12}
\expandafter\def\csname ins@unsupotherHT@Llama-3.2-3B\endcsname{45}
\expandafter\def\csname ins@unsupported@Llama-3.2-3B\endcsname{77}
\expandafter\def\csname ins@unsupportedHT@Llama-3.2-3B\endcsname{80}
\expandafter\def\csname ins@valid@Llama-3.2-3B\endcsname{0.09}
\expandafter\def\csname ins@validHT@Llama-3.2-3B\endcsname{0.08}
\expandafter\def\csname ins@validHTHi@Llama-3.2-3B\endcsname{0.20}
\expandafter\def\csname ins@validHTLo@Llama-3.2-3B\endcsname{0.00}
\expandafter\def\csname ins@validHi@Llama-3.2-3B\endcsname{0.21}
\expandafter\def\csname ins@validLo@Llama-3.2-3B\endcsname{0.00}
\expandafter\def\csname ins@acc@Qwen3.5-0.8B\endcsname{0.21}
\expandafter\def\csname ins@accHT@Qwen3.5-0.8B\endcsname{0.22}
\expandafter\def\csname ins@accHTHi@Qwen3.5-0.8B\endcsname{0.31}
\expandafter\def\csname ins@accHTLo@Qwen3.5-0.8B\endcsname{0.15}
\expandafter\def\csname ins@accHi@Qwen3.5-0.8B\endcsname{0.29}
\expandafter\def\csname ins@accLo@Qwen3.5-0.8B\endcsname{0.14}
\expandafter\def\csname ins@accU@Qwen3.5-0.8B\endcsname{0.21}
\expandafter\def\csname ins@accUHi@Qwen3.5-0.8B\endcsname{0.29}
\expandafter\def\csname ins@accULo@Qwen3.5-0.8B\endcsname{0.14}
\expandafter\def\csname ins@accW@Qwen3.5-0.8B\endcsname{0.22}
\expandafter\def\csname ins@accWHi@Qwen3.5-0.8B\endcsname{0.31}
\expandafter\def\csname ins@accWLo@Qwen3.5-0.8B\endcsname{0.15}
\expandafter\def\csname ins@gapCommonJudge@Qwen3.5-0.8B\endcsname{0.83}
\expandafter\def\csname ins@gapCommonJudgeHi@Qwen3.5-0.8B\endcsname{0.96}
\expandafter\def\csname ins@gapCommonJudgeLo@Qwen3.5-0.8B\endcsname{0.65}
\expandafter\def\csname ins@gapNonclaim@Qwen3.5-0.8B\endcsname{0.83}
\expandafter\def\csname ins@gapNonclaimHi@Qwen3.5-0.8B\endcsname{0.96}
\expandafter\def\csname ins@gapNonclaimLo@Qwen3.5-0.8B\endcsname{0.65}
\expandafter\def\csname ins@gapParagraph@Qwen3.5-0.8B\endcsname{0.81}
\expandafter\def\csname ins@gapParagraphHi@Qwen3.5-0.8B\endcsname{0.95}
\expandafter\def\csname ins@gapParagraphLo@Qwen3.5-0.8B\endcsname{0.62}
\expandafter\def\csname ins@gapU@Qwen3.5-0.8B\endcsname{0.84}
\expandafter\def\csname ins@gapUHi@Qwen3.5-0.8B\endcsname{0.96}
\expandafter\def\csname ins@gapULo@Qwen3.5-0.8B\endcsname{0.67}
\expandafter\def\csname ins@gapW@Qwen3.5-0.8B\endcsname{0.83}
\expandafter\def\csname ins@gapWHi@Qwen3.5-0.8B\endcsname{0.96}
\expandafter\def\csname ins@gapWLo@Qwen3.5-0.8B\endcsname{0.65}
\expandafter\def\csname ins@lengap@Qwen3.5-0.8B\endcsname{0.81}
\expandafter\def\csname ins@lengapHi@Qwen3.5-0.8B\endcsname{0.95}
\expandafter\def\csname ins@lengapLo@Qwen3.5-0.8B\endcsname{0.62}
\expandafter\def\csname ins@lengapU@Qwen3.5-0.8B\endcsname{0.80}
\expandafter\def\csname ins@lengapUHi@Qwen3.5-0.8B\endcsname{0.95}
\expandafter\def\csname ins@lengapULo@Qwen3.5-0.8B\endcsname{0.61}
\expandafter\def\csname ins@lengapW@Qwen3.5-0.8B\endcsname{0.81}
\expandafter\def\csname ins@lengapWHi@Qwen3.5-0.8B\endcsname{0.95}
\expandafter\def\csname ins@lengapWLo@Qwen3.5-0.8B\endcsname{0.62}
\expandafter\def\csname ins@missing@Qwen3.5-0.8B\endcsname{33}
\expandafter\def\csname ins@missingHT@Qwen3.5-0.8B\endcsname{29}
\expandafter\def\csname ins@multiShare@Qwen3.5-0.8B\endcsname{56}
\expandafter\def\csname ins@noctxW@Qwen3.5-0.8B\endcsname{1.00}
\expandafter\def\csname ins@noctxWHi@Qwen3.5-0.8B\endcsname{1.00}
\expandafter\def\csname ins@noctxWLo@Qwen3.5-0.8B\endcsname{1.00}
\expandafter\def\csname ins@offbyoneHT@Qwen3.5-0.8B\endcsname{13}
\expandafter\def\csname ins@overrefW@Qwen3.5-0.8B\endcsname{0.32}
\expandafter\def\csname ins@overrefWHi@Qwen3.5-0.8B\endcsname{0.42}
\expandafter\def\csname ins@overrefWLo@Qwen3.5-0.8B\endcsname{0.23}
\expandafter\def\csname ins@pOneHT@Qwen3.5-0.8B\endcsname{0.04}
\expandafter\def\csname ins@pOneHTHi@Qwen3.5-0.8B\endcsname{0.08}
\expandafter\def\csname ins@pOneHTLo@Qwen3.5-0.8B\endcsname{0.01}
\expandafter\def\csname ins@pOneU@Qwen3.5-0.8B\endcsname{0.03}
\expandafter\def\csname ins@pOneUHi@Qwen3.5-0.8B\endcsname{0.07}
\expandafter\def\csname ins@pOneULo@Qwen3.5-0.8B\endcsname{0.01}
\expandafter\def\csname ins@pOneW@Qwen3.5-0.8B\endcsname{0.04}
\expandafter\def\csname ins@pOneWHi@Qwen3.5-0.8B\endcsname{0.08}
\expandafter\def\csname ins@pOneWLo@Qwen3.5-0.8B\endcsname{0.01}
\expandafter\def\csname ins@refusalW@Qwen3.5-0.8B\endcsname{0.68}
\expandafter\def\csname ins@refusalWHi@Qwen3.5-0.8B\endcsname{0.85}
\expandafter\def\csname ins@refusalWLo@Qwen3.5-0.8B\endcsname{0.51}
\expandafter\def\csname ins@stprecision@Qwen3.5-0.8B\endcsname{0.20}
\expandafter\def\csname ins@stprecisionHi@Qwen3.5-0.8B\endcsname{0.38}
\expandafter\def\csname ins@stprecisionLo@Qwen3.5-0.8B\endcsname{0.09}
\expandafter\def\csname ins@strecall@Qwen3.5-0.8B\endcsname{0.03}
\expandafter\def\csname ins@strecallHi@Qwen3.5-0.8B\endcsname{0.06}
\expandafter\def\csname ins@strecallLo@Qwen3.5-0.8B\endcsname{0.02}
\expandafter\def\csname ins@supNonGold@Qwen3.5-0.8B\endcsname{17}
\expandafter\def\csname ins@undercited@Qwen3.5-0.8B\endcsname{5}
\expandafter\def\csname ins@undercitedHT@Qwen3.5-0.8B\endcsname{3}
\expandafter\def\csname ins@unsupotherHT@Qwen3.5-0.8B\endcsname{55}
\expandafter\def\csname ins@unsupported@Qwen3.5-0.8B\endcsname{62}
\expandafter\def\csname ins@unsupportedHT@Qwen3.5-0.8B\endcsname{68}
\expandafter\def\csname ins@valid@Qwen3.5-0.8B\endcsname{0.16}
\expandafter\def\csname ins@validHT@Qwen3.5-0.8B\endcsname{0.17}
\expandafter\def\csname ins@validHTHi@Qwen3.5-0.8B\endcsname{0.35}
\expandafter\def\csname ins@validHTLo@Qwen3.5-0.8B\endcsname{0.04}
\expandafter\def\csname ins@validHi@Qwen3.5-0.8B\endcsname{0.33}
\expandafter\def\csname ins@validLo@Qwen3.5-0.8B\endcsname{0.04}
\expandafter\def\csname ins@acc@Qwen3.5-4B\endcsname{0.79}
\expandafter\def\csname ins@accHT@Qwen3.5-4B\endcsname{0.80}
\expandafter\def\csname ins@accHTHi@Qwen3.5-4B\endcsname{0.89}
\expandafter\def\csname ins@accHTLo@Qwen3.5-4B\endcsname{0.70}
\expandafter\def\csname ins@accHi@Qwen3.5-4B\endcsname{0.86}
\expandafter\def\csname ins@accLo@Qwen3.5-4B\endcsname{0.70}
\expandafter\def\csname ins@accU@Qwen3.5-4B\endcsname{0.79}
\expandafter\def\csname ins@accUHi@Qwen3.5-4B\endcsname{0.86}
\expandafter\def\csname ins@accULo@Qwen3.5-4B\endcsname{0.70}
\expandafter\def\csname ins@accW@Qwen3.5-4B\endcsname{0.80}
\expandafter\def\csname ins@accWHi@Qwen3.5-4B\endcsname{0.89}
\expandafter\def\csname ins@accWLo@Qwen3.5-4B\endcsname{0.70}
\expandafter\def\csname ins@gapCommonJudge@Qwen3.5-4B\endcsname{0.86}
\expandafter\def\csname ins@gapCommonJudgeHi@Qwen3.5-4B\endcsname{0.95}
\expandafter\def\csname ins@gapCommonJudgeLo@Qwen3.5-4B\endcsname{0.77}
\expandafter\def\csname ins@gapNonclaim@Qwen3.5-4B\endcsname{0.78}
\expandafter\def\csname ins@gapNonclaimHi@Qwen3.5-4B\endcsname{0.87}
\expandafter\def\csname ins@gapNonclaimLo@Qwen3.5-4B\endcsname{0.69}
\expandafter\def\csname ins@gapParagraph@Qwen3.5-4B\endcsname{0.72}
\expandafter\def\csname ins@gapParagraphHi@Qwen3.5-4B\endcsname{0.81}
\expandafter\def\csname ins@gapParagraphLo@Qwen3.5-4B\endcsname{0.64}
\expandafter\def\csname ins@gapU@Qwen3.5-4B\endcsname{0.89}
\expandafter\def\csname ins@gapUHi@Qwen3.5-4B\endcsname{0.96}
\expandafter\def\csname ins@gapULo@Qwen3.5-4B\endcsname{0.82}
\expandafter\def\csname ins@gapW@Qwen3.5-4B\endcsname{0.86}
\expandafter\def\csname ins@gapWHi@Qwen3.5-4B\endcsname{0.95}
\expandafter\def\csname ins@gapWLo@Qwen3.5-4B\endcsname{0.77}
\expandafter\def\csname ins@lengap@Qwen3.5-4B\endcsname{0.12}
\expandafter\def\csname ins@lengapHi@Qwen3.5-4B\endcsname{0.20}
\expandafter\def\csname ins@lengapLo@Qwen3.5-4B\endcsname{0.06}
\expandafter\def\csname ins@lengapU@Qwen3.5-4B\endcsname{0.12}
\expandafter\def\csname ins@lengapUHi@Qwen3.5-4B\endcsname{0.18}
\expandafter\def\csname ins@lengapULo@Qwen3.5-4B\endcsname{0.06}
\expandafter\def\csname ins@lengapW@Qwen3.5-4B\endcsname{0.12}
\expandafter\def\csname ins@lengapWHi@Qwen3.5-4B\endcsname{0.20}
\expandafter\def\csname ins@lengapWLo@Qwen3.5-4B\endcsname{0.06}
\expandafter\def\csname ins@missing@Qwen3.5-4B\endcsname{2}
\expandafter\def\csname ins@missingHT@Qwen3.5-4B\endcsname{3}
\expandafter\def\csname ins@multiShare@Qwen3.5-4B\endcsname{92}
\expandafter\def\csname ins@noctxW@Qwen3.5-4B\endcsname{1.00}
\expandafter\def\csname ins@noctxWHi@Qwen3.5-4B\endcsname{1.00}
\expandafter\def\csname ins@noctxWLo@Qwen3.5-4B\endcsname{1.00}
\expandafter\def\csname ins@offbyoneHT@Qwen3.5-4B\endcsname{4}
\expandafter\def\csname ins@overrefW@Qwen3.5-4B\endcsname{0.02}
\expandafter\def\csname ins@overrefWHi@Qwen3.5-4B\endcsname{0.05}
\expandafter\def\csname ins@overrefWLo@Qwen3.5-4B\endcsname{0.00}
\expandafter\def\csname ins@pOneHT@Qwen3.5-4B\endcsname{0.11}
\expandafter\def\csname ins@pOneHTHi@Qwen3.5-4B\endcsname{0.19}
\expandafter\def\csname ins@pOneHTLo@Qwen3.5-4B\endcsname{0.04}
\expandafter\def\csname ins@pOneU@Qwen3.5-4B\endcsname{0.08}
\expandafter\def\csname ins@pOneUHi@Qwen3.5-4B\endcsname{0.14}
\expandafter\def\csname ins@pOneULo@Qwen3.5-4B\endcsname{0.03}
\expandafter\def\csname ins@pOneW@Qwen3.5-4B\endcsname{0.11}
\expandafter\def\csname ins@pOneWHi@Qwen3.5-4B\endcsname{0.19}
\expandafter\def\csname ins@pOneWLo@Qwen3.5-4B\endcsname{0.04}
\expandafter\def\csname ins@refusalW@Qwen3.5-4B\endcsname{0.69}
\expandafter\def\csname ins@refusalWHi@Qwen3.5-4B\endcsname{0.86}
\expandafter\def\csname ins@refusalWLo@Qwen3.5-4B\endcsname{0.52}
\expandafter\def\csname ins@stprecision@Qwen3.5-4B\endcsname{0.91}
\expandafter\def\csname ins@stprecisionHi@Qwen3.5-4B\endcsname{0.95}
\expandafter\def\csname ins@stprecisionLo@Qwen3.5-4B\endcsname{0.86}
\expandafter\def\csname ins@strecall@Qwen3.5-4B\endcsname{0.35}
\expandafter\def\csname ins@strecallHi@Qwen3.5-4B\endcsname{0.41}
\expandafter\def\csname ins@strecallLo@Qwen3.5-4B\endcsname{0.28}
\expandafter\def\csname ins@supNonGold@Qwen3.5-4B\endcsname{16}
\expandafter\def\csname ins@undercited@Qwen3.5-4B\endcsname{87}
\expandafter\def\csname ins@undercitedHT@Qwen3.5-4B\endcsname{86}
\expandafter\def\csname ins@unsupotherHT@Qwen3.5-4B\endcsname{8}
\expandafter\def\csname ins@unsupported@Qwen3.5-4B\endcsname{11}
\expandafter\def\csname ins@unsupportedHT@Qwen3.5-4B\endcsname{12}
\expandafter\def\csname ins@valid@Qwen3.5-4B\endcsname{0.11}
\expandafter\def\csname ins@validHT@Qwen3.5-4B\endcsname{0.14}
\expandafter\def\csname ins@validHTHi@Qwen3.5-4B\endcsname{0.23}
\expandafter\def\csname ins@validHTLo@Qwen3.5-4B\endcsname{0.05}
\expandafter\def\csname ins@validHi@Qwen3.5-4B\endcsname{0.18}
\expandafter\def\csname ins@validLo@Qwen3.5-4B\endcsname{0.04}
\expandafter\def\csname ins@acc@SEA-LION-v3-8B\endcsname{0.64}
\expandafter\def\csname ins@accHT@SEA-LION-v3-8B\endcsname{0.67}
\expandafter\def\csname ins@accHTHi@SEA-LION-v3-8B\endcsname{0.77}
\expandafter\def\csname ins@accHTLo@SEA-LION-v3-8B\endcsname{0.57}
\expandafter\def\csname ins@accHi@SEA-LION-v3-8B\endcsname{0.72}
\expandafter\def\csname ins@accLo@SEA-LION-v3-8B\endcsname{0.55}
\expandafter\def\csname ins@accU@SEA-LION-v3-8B\endcsname{0.64}
\expandafter\def\csname ins@accUHi@SEA-LION-v3-8B\endcsname{0.72}
\expandafter\def\csname ins@accULo@SEA-LION-v3-8B\endcsname{0.55}
\expandafter\def\csname ins@accW@SEA-LION-v3-8B\endcsname{0.67}
\expandafter\def\csname ins@accWHi@SEA-LION-v3-8B\endcsname{0.77}
\expandafter\def\csname ins@accWLo@SEA-LION-v3-8B\endcsname{0.57}
\expandafter\def\csname ins@gapCommonJudge@SEA-LION-v3-8B\endcsname{0.72}
\expandafter\def\csname ins@gapCommonJudgeHi@SEA-LION-v3-8B\endcsname{0.84}
\expandafter\def\csname ins@gapCommonJudgeLo@SEA-LION-v3-8B\endcsname{0.61}
\expandafter\def\csname ins@gapNonclaim@SEA-LION-v3-8B\endcsname{0.71}
\expandafter\def\csname ins@gapNonclaimHi@SEA-LION-v3-8B\endcsname{0.83}
\expandafter\def\csname ins@gapNonclaimLo@SEA-LION-v3-8B\endcsname{0.59}
\expandafter\def\csname ins@gapParagraph@SEA-LION-v3-8B\endcsname{0.46}
\expandafter\def\csname ins@gapParagraphHi@SEA-LION-v3-8B\endcsname{0.59}
\expandafter\def\csname ins@gapParagraphLo@SEA-LION-v3-8B\endcsname{0.32}
\expandafter\def\csname ins@gapU@SEA-LION-v3-8B\endcsname{0.73}
\expandafter\def\csname ins@gapUHi@SEA-LION-v3-8B\endcsname{0.83}
\expandafter\def\csname ins@gapULo@SEA-LION-v3-8B\endcsname{0.61}
\expandafter\def\csname ins@gapW@SEA-LION-v3-8B\endcsname{0.71}
\expandafter\def\csname ins@gapWHi@SEA-LION-v3-8B\endcsname{0.83}
\expandafter\def\csname ins@gapWLo@SEA-LION-v3-8B\endcsname{0.59}
\expandafter\def\csname ins@lengap@SEA-LION-v3-8B\endcsname{0.42}
\expandafter\def\csname ins@lengapHi@SEA-LION-v3-8B\endcsname{0.53}
\expandafter\def\csname ins@lengapLo@SEA-LION-v3-8B\endcsname{0.29}
\expandafter\def\csname ins@lengapU@SEA-LION-v3-8B\endcsname{0.43}
\expandafter\def\csname ins@lengapUHi@SEA-LION-v3-8B\endcsname{0.54}
\expandafter\def\csname ins@lengapULo@SEA-LION-v3-8B\endcsname{0.30}
\expandafter\def\csname ins@lengapW@SEA-LION-v3-8B\endcsname{0.42}
\expandafter\def\csname ins@lengapWHi@SEA-LION-v3-8B\endcsname{0.53}
\expandafter\def\csname ins@lengapWLo@SEA-LION-v3-8B\endcsname{0.29}
\expandafter\def\csname ins@missing@SEA-LION-v3-8B\endcsname{4}
\expandafter\def\csname ins@missingHT@SEA-LION-v3-8B\endcsname{5}
\expandafter\def\csname ins@multiShare@SEA-LION-v3-8B\endcsname{58}
\expandafter\def\csname ins@noctxW@SEA-LION-v3-8B\endcsname{1.00}
\expandafter\def\csname ins@noctxWHi@SEA-LION-v3-8B\endcsname{1.00}
\expandafter\def\csname ins@noctxWLo@SEA-LION-v3-8B\endcsname{1.00}
\expandafter\def\csname ins@offbyoneHT@SEA-LION-v3-8B\endcsname{8}
\expandafter\def\csname ins@overrefW@SEA-LION-v3-8B\endcsname{0.01}
\expandafter\def\csname ins@overrefWHi@SEA-LION-v3-8B\endcsname{0.04}
\expandafter\def\csname ins@overrefWLo@SEA-LION-v3-8B\endcsname{0.00}
\expandafter\def\csname ins@pOneHT@SEA-LION-v3-8B\endcsname{0.19}
\expandafter\def\csname ins@pOneHTHi@SEA-LION-v3-8B\endcsname{0.28}
\expandafter\def\csname ins@pOneHTLo@SEA-LION-v3-8B\endcsname{0.11}
\expandafter\def\csname ins@pOneU@SEA-LION-v3-8B\endcsname{0.17}
\expandafter\def\csname ins@pOneUHi@SEA-LION-v3-8B\endcsname{0.25}
\expandafter\def\csname ins@pOneULo@SEA-LION-v3-8B\endcsname{0.10}
\expandafter\def\csname ins@pOneW@SEA-LION-v3-8B\endcsname{0.19}
\expandafter\def\csname ins@pOneWHi@SEA-LION-v3-8B\endcsname{0.28}
\expandafter\def\csname ins@pOneWLo@SEA-LION-v3-8B\endcsname{0.11}
\expandafter\def\csname ins@refusalW@SEA-LION-v3-8B\endcsname{0.72}
\expandafter\def\csname ins@refusalWHi@SEA-LION-v3-8B\endcsname{0.87}
\expandafter\def\csname ins@refusalWLo@SEA-LION-v3-8B\endcsname{0.55}
\expandafter\def\csname ins@stprecision@SEA-LION-v3-8B\endcsname{0.62}
\expandafter\def\csname ins@stprecisionHi@SEA-LION-v3-8B\endcsname{0.72}
\expandafter\def\csname ins@stprecisionLo@SEA-LION-v3-8B\endcsname{0.54}
\expandafter\def\csname ins@strecall@SEA-LION-v3-8B\endcsname{0.21}
\expandafter\def\csname ins@strecallHi@SEA-LION-v3-8B\endcsname{0.27}
\expandafter\def\csname ins@strecallLo@SEA-LION-v3-8B\endcsname{0.17}
\expandafter\def\csname ins@supNonGold@SEA-LION-v3-8B\endcsname{12}
\expandafter\def\csname ins@undercited@SEA-LION-v3-8B\endcsname{41}
\expandafter\def\csname ins@undercitedHT@SEA-LION-v3-8B\endcsname{41}
\expandafter\def\csname ins@unsupotherHT@SEA-LION-v3-8B\endcsname{46}
\expandafter\def\csname ins@unsupported@SEA-LION-v3-8B\endcsname{55}
\expandafter\def\csname ins@unsupportedHT@SEA-LION-v3-8B\endcsname{54}
\expandafter\def\csname ins@valid@SEA-LION-v3-8B\endcsname{0.27}
\expandafter\def\csname ins@validHT@SEA-LION-v3-8B\endcsname{0.29}
\expandafter\def\csname ins@validHTHi@SEA-LION-v3-8B\endcsname{0.41}
\expandafter\def\csname ins@validHTLo@SEA-LION-v3-8B\endcsname{0.17}
\expandafter\def\csname ins@validHi@SEA-LION-v3-8B\endcsname{0.39}
\expandafter\def\csname ins@validLo@SEA-LION-v3-8B\endcsname{0.17}
\expandafter\def\csname ins@acc@Sailor2-8B\endcsname{0.52}
\expandafter\def\csname ins@accHT@Sailor2-8B\endcsname{0.55}
\expandafter\def\csname ins@accHTHi@Sailor2-8B\endcsname{0.63}
\expandafter\def\csname ins@accHTLo@Sailor2-8B\endcsname{0.45}
\expandafter\def\csname ins@accHi@Sailor2-8B\endcsname{0.61}
\expandafter\def\csname ins@accLo@Sailor2-8B\endcsname{0.44}
\expandafter\def\csname ins@accU@Sailor2-8B\endcsname{0.52}
\expandafter\def\csname ins@accUHi@Sailor2-8B\endcsname{0.61}
\expandafter\def\csname ins@accULo@Sailor2-8B\endcsname{0.44}
\expandafter\def\csname ins@accW@Sailor2-8B\endcsname{0.55}
\expandafter\def\csname ins@accWHi@Sailor2-8B\endcsname{0.63}
\expandafter\def\csname ins@accWLo@Sailor2-8B\endcsname{0.45}
\expandafter\def\csname ins@gapCommonJudge@Sailor2-8B\endcsname{0.84}
\expandafter\def\csname ins@gapCommonJudgeHi@Sailor2-8B\endcsname{0.93}
\expandafter\def\csname ins@gapCommonJudgeLo@Sailor2-8B\endcsname{0.75}
\expandafter\def\csname ins@gapNonclaim@Sailor2-8B\endcsname{0.83}
\expandafter\def\csname ins@gapNonclaimHi@Sailor2-8B\endcsname{0.92}
\expandafter\def\csname ins@gapNonclaimLo@Sailor2-8B\endcsname{0.73}
\expandafter\def\csname ins@gapParagraph@Sailor2-8B\endcsname{0.78}
\expandafter\def\csname ins@gapParagraphHi@Sailor2-8B\endcsname{0.88}
\expandafter\def\csname ins@gapParagraphLo@Sailor2-8B\endcsname{0.68}
\expandafter\def\csname ins@gapU@Sailor2-8B\endcsname{0.86}
\expandafter\def\csname ins@gapUHi@Sailor2-8B\endcsname{0.93}
\expandafter\def\csname ins@gapULo@Sailor2-8B\endcsname{0.77}
\expandafter\def\csname ins@gapW@Sailor2-8B\endcsname{0.84}
\expandafter\def\csname ins@gapWHi@Sailor2-8B\endcsname{0.93}
\expandafter\def\csname ins@gapWLo@Sailor2-8B\endcsname{0.75}
\expandafter\def\csname ins@lengap@Sailor2-8B\endcsname{0.77}
\expandafter\def\csname ins@lengapHi@Sailor2-8B\endcsname{0.87}
\expandafter\def\csname ins@lengapLo@Sailor2-8B\endcsname{0.67}
\expandafter\def\csname ins@lengapU@Sailor2-8B\endcsname{0.76}
\expandafter\def\csname ins@lengapUHi@Sailor2-8B\endcsname{0.86}
\expandafter\def\csname ins@lengapULo@Sailor2-8B\endcsname{0.66}
\expandafter\def\csname ins@lengapW@Sailor2-8B\endcsname{0.77}
\expandafter\def\csname ins@lengapWHi@Sailor2-8B\endcsname{0.87}
\expandafter\def\csname ins@lengapWLo@Sailor2-8B\endcsname{0.67}
\expandafter\def\csname ins@missing@Sailor2-8B\endcsname{46}
\expandafter\def\csname ins@missingHT@Sailor2-8B\endcsname{48}
\expandafter\def\csname ins@multiShare@Sailor2-8B\endcsname{46}
\expandafter\def\csname ins@noctxW@Sailor2-8B\endcsname{0.90}
\expandafter\def\csname ins@noctxWHi@Sailor2-8B\endcsname{0.98}
\expandafter\def\csname ins@noctxWLo@Sailor2-8B\endcsname{0.79}
\expandafter\def\csname ins@offbyoneHT@Sailor2-8B\endcsname{18}
\expandafter\def\csname ins@overrefW@Sailor2-8B\endcsname{0.00}
\expandafter\def\csname ins@overrefWHi@Sailor2-8B\endcsname{0.00}
\expandafter\def\csname ins@overrefWLo@Sailor2-8B\endcsname{0.00}
\expandafter\def\csname ins@pOneHT@Sailor2-8B\endcsname{0.09}
\expandafter\def\csname ins@pOneHTHi@Sailor2-8B\endcsname{0.14}
\expandafter\def\csname ins@pOneHTLo@Sailor2-8B\endcsname{0.04}
\expandafter\def\csname ins@pOneU@Sailor2-8B\endcsname{0.07}
\expandafter\def\csname ins@pOneUHi@Sailor2-8B\endcsname{0.12}
\expandafter\def\csname ins@pOneULo@Sailor2-8B\endcsname{0.03}
\expandafter\def\csname ins@pOneW@Sailor2-8B\endcsname{0.09}
\expandafter\def\csname ins@pOneWHi@Sailor2-8B\endcsname{0.14}
\expandafter\def\csname ins@pOneWLo@Sailor2-8B\endcsname{0.04}
\expandafter\def\csname ins@refusalW@Sailor2-8B\endcsname{0.20}
\expandafter\def\csname ins@refusalWHi@Sailor2-8B\endcsname{0.34}
\expandafter\def\csname ins@refusalWLo@Sailor2-8B\endcsname{0.07}
\expandafter\def\csname ins@stprecision@Sailor2-8B\endcsname{0.43}
\expandafter\def\csname ins@stprecisionHi@Sailor2-8B\endcsname{0.55}
\expandafter\def\csname ins@stprecisionLo@Sailor2-8B\endcsname{0.32}
\expandafter\def\csname ins@strecall@Sailor2-8B\endcsname{0.09}
\expandafter\def\csname ins@strecallHi@Sailor2-8B\endcsname{0.14}
\expandafter\def\csname ins@strecallLo@Sailor2-8B\endcsname{0.06}
\expandafter\def\csname ins@supNonGold@Sailor2-8B\endcsname{29}
\expandafter\def\csname ins@undercited@Sailor2-8B\endcsname{11}
\expandafter\def\csname ins@undercitedHT@Sailor2-8B\endcsname{9}
\expandafter\def\csname ins@unsupotherHT@Sailor2-8B\endcsname{26}
\expandafter\def\csname ins@unsupported@Sailor2-8B\endcsname{43}
\expandafter\def\csname ins@unsupportedHT@Sailor2-8B\endcsname{43}
\expandafter\def\csname ins@valid@Sailor2-8B\endcsname{0.14}
\expandafter\def\csname ins@validHT@Sailor2-8B\endcsname{0.16}
\expandafter\def\csname ins@validHTHi@Sailor2-8B\endcsname{0.25}
\expandafter\def\csname ins@validHTLo@Sailor2-8B\endcsname{0.07}
\expandafter\def\csname ins@validHi@Sailor2-8B\endcsname{0.23}
\expandafter\def\csname ins@validLo@Sailor2-8B\endcsname{0.07}
\expandafter\def\csname ins@acc@SeaLLMs-v3-7B\endcsname{0.55}
\expandafter\def\csname ins@accHT@SeaLLMs-v3-7B\endcsname{0.55}
\expandafter\def\csname ins@accHTHi@SeaLLMs-v3-7B\endcsname{0.64}
\expandafter\def\csname ins@accHTLo@SeaLLMs-v3-7B\endcsname{0.46}
\expandafter\def\csname ins@accHi@SeaLLMs-v3-7B\endcsname{0.64}
\expandafter\def\csname ins@accLo@SeaLLMs-v3-7B\endcsname{0.45}
\expandafter\def\csname ins@accU@SeaLLMs-v3-7B\endcsname{0.55}
\expandafter\def\csname ins@accUHi@SeaLLMs-v3-7B\endcsname{0.64}
\expandafter\def\csname ins@accULo@SeaLLMs-v3-7B\endcsname{0.45}
\expandafter\def\csname ins@accW@SeaLLMs-v3-7B\endcsname{0.55}
\expandafter\def\csname ins@accWHi@SeaLLMs-v3-7B\endcsname{0.64}
\expandafter\def\csname ins@accWLo@SeaLLMs-v3-7B\endcsname{0.46}
\expandafter\def\csname ins@gapCommonJudge@SeaLLMs-v3-7B\endcsname{0.93}
\expandafter\def\csname ins@gapCommonJudgeHi@SeaLLMs-v3-7B\endcsname{0.99}
\expandafter\def\csname ins@gapCommonJudgeLo@SeaLLMs-v3-7B\endcsname{0.85}
\expandafter\def\csname ins@gapNonclaim@SeaLLMs-v3-7B\endcsname{0.93}
\expandafter\def\csname ins@gapNonclaimHi@SeaLLMs-v3-7B\endcsname{0.99}
\expandafter\def\csname ins@gapNonclaimLo@SeaLLMs-v3-7B\endcsname{0.85}
\expandafter\def\csname ins@gapParagraph@SeaLLMs-v3-7B\endcsname{0.92}
\expandafter\def\csname ins@gapParagraphHi@SeaLLMs-v3-7B\endcsname{0.98}
\expandafter\def\csname ins@gapParagraphLo@SeaLLMs-v3-7B\endcsname{0.84}
\expandafter\def\csname ins@gapU@SeaLLMs-v3-7B\endcsname{0.94}
\expandafter\def\csname ins@gapUHi@SeaLLMs-v3-7B\endcsname{0.99}
\expandafter\def\csname ins@gapULo@SeaLLMs-v3-7B\endcsname{0.87}
\expandafter\def\csname ins@gapW@SeaLLMs-v3-7B\endcsname{0.93}
\expandafter\def\csname ins@gapWHi@SeaLLMs-v3-7B\endcsname{0.99}
\expandafter\def\csname ins@gapWLo@SeaLLMs-v3-7B\endcsname{0.85}
\expandafter\def\csname ins@lengap@SeaLLMs-v3-7B\endcsname{0.92}
\expandafter\def\csname ins@lengapHi@SeaLLMs-v3-7B\endcsname{0.98}
\expandafter\def\csname ins@lengapLo@SeaLLMs-v3-7B\endcsname{0.84}
\expandafter\def\csname ins@lengapU@SeaLLMs-v3-7B\endcsname{0.92}
\expandafter\def\csname ins@lengapUHi@SeaLLMs-v3-7B\endcsname{0.98}
\expandafter\def\csname ins@lengapULo@SeaLLMs-v3-7B\endcsname{0.85}
\expandafter\def\csname ins@lengapW@SeaLLMs-v3-7B\endcsname{0.92}
\expandafter\def\csname ins@lengapWHi@SeaLLMs-v3-7B\endcsname{0.98}
\expandafter\def\csname ins@lengapWLo@SeaLLMs-v3-7B\endcsname{0.84}
\expandafter\def\csname ins@missing@SeaLLMs-v3-7B\endcsname{85}
\expandafter\def\csname ins@missingHT@SeaLLMs-v3-7B\endcsname{82}
\expandafter\def\csname ins@multiShare@SeaLLMs-v3-7B\endcsname{62}
\expandafter\def\csname ins@noctxW@SeaLLMs-v3-7B\endcsname{1.00}
\expandafter\def\csname ins@noctxWHi@SeaLLMs-v3-7B\endcsname{1.00}
\expandafter\def\csname ins@noctxWLo@SeaLLMs-v3-7B\endcsname{1.00}
\expandafter\def\csname ins@offbyoneHT@SeaLLMs-v3-7B\endcsname{3}
\expandafter\def\csname ins@overrefW@SeaLLMs-v3-7B\endcsname{0.06}
\expandafter\def\csname ins@overrefWHi@SeaLLMs-v3-7B\endcsname{0.10}
\expandafter\def\csname ins@overrefWLo@SeaLLMs-v3-7B\endcsname{0.02}
\expandafter\def\csname ins@pOneHT@SeaLLMs-v3-7B\endcsname{0.04}
\expandafter\def\csname ins@pOneHTHi@SeaLLMs-v3-7B\endcsname{0.08}
\expandafter\def\csname ins@pOneHTLo@SeaLLMs-v3-7B\endcsname{0.01}
\expandafter\def\csname ins@pOneU@SeaLLMs-v3-7B\endcsname{0.03}
\expandafter\def\csname ins@pOneUHi@SeaLLMs-v3-7B\endcsname{0.07}
\expandafter\def\csname ins@pOneULo@SeaLLMs-v3-7B\endcsname{0.01}
\expandafter\def\csname ins@pOneW@SeaLLMs-v3-7B\endcsname{0.04}
\expandafter\def\csname ins@pOneWHi@SeaLLMs-v3-7B\endcsname{0.08}
\expandafter\def\csname ins@pOneWLo@SeaLLMs-v3-7B\endcsname{0.01}
\expandafter\def\csname ins@refusalW@SeaLLMs-v3-7B\endcsname{0.59}
\expandafter\def\csname ins@refusalWHi@SeaLLMs-v3-7B\endcsname{0.77}
\expandafter\def\csname ins@refusalWLo@SeaLLMs-v3-7B\endcsname{0.42}
\expandafter\def\csname ins@stprecision@SeaLLMs-v3-7B\endcsname{0.38}
\expandafter\def\csname ins@stprecisionHi@SeaLLMs-v3-7B\endcsname{0.61}
\expandafter\def\csname ins@stprecisionLo@SeaLLMs-v3-7B\endcsname{0.19}
\expandafter\def\csname ins@strecall@SeaLLMs-v3-7B\endcsname{0.03}
\expandafter\def\csname ins@strecallHi@SeaLLMs-v3-7B\endcsname{0.05}
\expandafter\def\csname ins@strecallLo@SeaLLMs-v3-7B\endcsname{0.01}
\expandafter\def\csname ins@supNonGold@SeaLLMs-v3-7B\endcsname{22}
\expandafter\def\csname ins@undercited@SeaLLMs-v3-7B\endcsname{2}
\expandafter\def\csname ins@undercitedHT@SeaLLMs-v3-7B\endcsname{1}
\expandafter\def\csname ins@unsupotherHT@SeaLLMs-v3-7B\endcsname{14}
\expandafter\def\csname ins@unsupported@SeaLLMs-v3-7B\endcsname{13}
\expandafter\def\csname ins@unsupportedHT@SeaLLMs-v3-7B\endcsname{17}
\expandafter\def\csname ins@valid@SeaLLMs-v3-7B\endcsname{0.06}
\expandafter\def\csname ins@validHT@SeaLLMs-v3-7B\endcsname{0.07}
\expandafter\def\csname ins@validHTHi@SeaLLMs-v3-7B\endcsname{0.15}
\expandafter\def\csname ins@validHTLo@SeaLLMs-v3-7B\endcsname{0.01}
\expandafter\def\csname ins@validHi@SeaLLMs-v3-7B\endcsname{0.13}
\expandafter\def\csname ins@validLo@SeaLLMs-v3-7B\endcsname{0.01}
\expandafter\def\csname ins@acc@gpt-4o-mini\endcsname{0.70}
\expandafter\def\csname ins@accHT@gpt-4o-mini\endcsname{0.74}
\expandafter\def\csname ins@accHTHi@gpt-4o-mini\endcsname{0.82}
\expandafter\def\csname ins@accHTLo@gpt-4o-mini\endcsname{0.64}
\expandafter\def\csname ins@accHi@gpt-4o-mini\endcsname{0.78}
\expandafter\def\csname ins@accLo@gpt-4o-mini\endcsname{0.62}
\expandafter\def\csname ins@accU@gpt-4o-mini\endcsname{0.70}
\expandafter\def\csname ins@accUHi@gpt-4o-mini\endcsname{0.78}
\expandafter\def\csname ins@accULo@gpt-4o-mini\endcsname{0.62}
\expandafter\def\csname ins@accW@gpt-4o-mini\endcsname{0.74}
\expandafter\def\csname ins@accWHi@gpt-4o-mini\endcsname{0.82}
\expandafter\def\csname ins@accWLo@gpt-4o-mini\endcsname{0.64}
\expandafter\def\csname ins@gapCommonJudge@gpt-4o-mini\endcsname{0.67}
\expandafter\def\csname ins@gapCommonJudgeHi@gpt-4o-mini\endcsname{0.78}
\expandafter\def\csname ins@gapCommonJudgeLo@gpt-4o-mini\endcsname{0.56}
\expandafter\def\csname ins@gapNonclaim@gpt-4o-mini\endcsname{0.69}
\expandafter\def\csname ins@gapNonclaimHi@gpt-4o-mini\endcsname{0.79}
\expandafter\def\csname ins@gapNonclaimLo@gpt-4o-mini\endcsname{0.58}
\expandafter\def\csname ins@gapParagraph@gpt-4o-mini\endcsname{0.19}
\expandafter\def\csname ins@gapParagraphHi@gpt-4o-mini\endcsname{0.29}
\expandafter\def\csname ins@gapParagraphLo@gpt-4o-mini\endcsname{0.10}
\expandafter\def\csname ins@gapU@gpt-4o-mini\endcsname{0.72}
\expandafter\def\csname ins@gapUHi@gpt-4o-mini\endcsname{0.81}
\expandafter\def\csname ins@gapULo@gpt-4o-mini\endcsname{0.62}
\expandafter\def\csname ins@gapW@gpt-4o-mini\endcsname{0.69}
\expandafter\def\csname ins@gapWHi@gpt-4o-mini\endcsname{0.79}
\expandafter\def\csname ins@gapWLo@gpt-4o-mini\endcsname{0.58}
\expandafter\def\csname ins@lengap@gpt-4o-mini\endcsname{0.19}
\expandafter\def\csname ins@lengapHi@gpt-4o-mini\endcsname{0.29}
\expandafter\def\csname ins@lengapLo@gpt-4o-mini\endcsname{0.10}
\expandafter\def\csname ins@lengapU@gpt-4o-mini\endcsname{0.20}
\expandafter\def\csname ins@lengapUHi@gpt-4o-mini\endcsname{0.29}
\expandafter\def\csname ins@lengapULo@gpt-4o-mini\endcsname{0.11}
\expandafter\def\csname ins@lengapW@gpt-4o-mini\endcsname{0.19}
\expandafter\def\csname ins@lengapWHi@gpt-4o-mini\endcsname{0.29}
\expandafter\def\csname ins@lengapWLo@gpt-4o-mini\endcsname{0.10}
\expandafter\def\csname ins@missing@gpt-4o-mini\endcsname{0}
\expandafter\def\csname ins@missingHT@gpt-4o-mini\endcsname{0}
\expandafter\def\csname ins@multiShare@gpt-4o-mini\endcsname{74}
\expandafter\def\csname ins@noctxW@gpt-4o-mini\endcsname{1.00}
\expandafter\def\csname ins@noctxWHi@gpt-4o-mini\endcsname{1.00}
\expandafter\def\csname ins@noctxWLo@gpt-4o-mini\endcsname{1.00}
\expandafter\def\csname ins@offbyoneHT@gpt-4o-mini\endcsname{5}
\expandafter\def\csname ins@overrefW@gpt-4o-mini\endcsname{0.03}
\expandafter\def\csname ins@overrefWHi@gpt-4o-mini\endcsname{0.06}
\expandafter\def\csname ins@overrefWLo@gpt-4o-mini\endcsname{0.01}
\expandafter\def\csname ins@pOneHT@gpt-4o-mini\endcsname{0.23}
\expandafter\def\csname ins@pOneHTHi@gpt-4o-mini\endcsname{0.31}
\expandafter\def\csname ins@pOneHTLo@gpt-4o-mini\endcsname{0.15}
\expandafter\def\csname ins@pOneU@gpt-4o-mini\endcsname{0.20}
\expandafter\def\csname ins@pOneUHi@gpt-4o-mini\endcsname{0.27}
\expandafter\def\csname ins@pOneULo@gpt-4o-mini\endcsname{0.13}
\expandafter\def\csname ins@pOneW@gpt-4o-mini\endcsname{0.23}
\expandafter\def\csname ins@pOneWHi@gpt-4o-mini\endcsname{0.31}
\expandafter\def\csname ins@pOneWLo@gpt-4o-mini\endcsname{0.15}
\expandafter\def\csname ins@refusalW@gpt-4o-mini\endcsname{0.70}
\expandafter\def\csname ins@refusalWHi@gpt-4o-mini\endcsname{0.86}
\expandafter\def\csname ins@refusalWLo@gpt-4o-mini\endcsname{0.52}
\expandafter\def\csname ins@stprecision@gpt-4o-mini\endcsname{0.74}
\expandafter\def\csname ins@stprecisionHi@gpt-4o-mini\endcsname{0.82}
\expandafter\def\csname ins@stprecisionLo@gpt-4o-mini\endcsname{0.67}
\expandafter\def\csname ins@strecall@gpt-4o-mini\endcsname{0.37}
\expandafter\def\csname ins@strecallHi@gpt-4o-mini\endcsname{0.43}
\expandafter\def\csname ins@strecallLo@gpt-4o-mini\endcsname{0.31}
\expandafter\def\csname ins@supNonGold@gpt-4o-mini\endcsname{4}
\expandafter\def\csname ins@undercited@gpt-4o-mini\endcsname{72}
\expandafter\def\csname ins@undercitedHT@gpt-4o-mini\endcsname{72}
\expandafter\def\csname ins@unsupotherHT@gpt-4o-mini\endcsname{22}
\expandafter\def\csname ins@unsupported@gpt-4o-mini\endcsname{28}
\expandafter\def\csname ins@unsupportedHT@gpt-4o-mini\endcsname{28}
\expandafter\def\csname ins@valid@gpt-4o-mini\endcsname{0.28}
\expandafter\def\csname ins@validHT@gpt-4o-mini\endcsname{0.31}
\expandafter\def\csname ins@validHTHi@gpt-4o-mini\endcsname{0.42}
\expandafter\def\csname ins@validHTLo@gpt-4o-mini\endcsname{0.21}
\expandafter\def\csname ins@validHi@gpt-4o-mini\endcsname{0.38}
\expandafter\def\csname ins@validLo@gpt-4o-mini\endcsname{0.19}
\expandafter\def\csname ins@acc@gpt-5.6-luna\endcsname{0.94}
\expandafter\def\csname ins@accHT@gpt-5.6-luna\endcsname{0.95}
\expandafter\def\csname ins@accHTHi@gpt-5.6-luna\endcsname{0.98}
\expandafter\def\csname ins@accHTLo@gpt-5.6-luna\endcsname{0.90}
\expandafter\def\csname ins@accHi@gpt-5.6-luna\endcsname{0.98}
\expandafter\def\csname ins@accLo@gpt-5.6-luna\endcsname{0.90}
\expandafter\def\csname ins@accU@gpt-5.6-luna\endcsname{0.94}
\expandafter\def\csname ins@accUHi@gpt-5.6-luna\endcsname{0.98}
\expandafter\def\csname ins@accULo@gpt-5.6-luna\endcsname{0.90}
\expandafter\def\csname ins@accW@gpt-5.6-luna\endcsname{0.95}
\expandafter\def\csname ins@accWHi@gpt-5.6-luna\endcsname{0.98}
\expandafter\def\csname ins@accWLo@gpt-5.6-luna\endcsname{0.90}
\expandafter\def\csname ins@gapCommonJudge@gpt-5.6-luna\endcsname{0.57}
\expandafter\def\csname ins@gapCommonJudgeHi@gpt-5.6-luna\endcsname{0.67}
\expandafter\def\csname ins@gapCommonJudgeLo@gpt-5.6-luna\endcsname{0.48}
\expandafter\def\csname ins@gapNonclaim@gpt-5.6-luna\endcsname{0.49}
\expandafter\def\csname ins@gapNonclaimHi@gpt-5.6-luna\endcsname{0.58}
\expandafter\def\csname ins@gapNonclaimLo@gpt-5.6-luna\endcsname{0.39}
\expandafter\def\csname ins@gapParagraph@gpt-5.6-luna\endcsname{0.20}
\expandafter\def\csname ins@gapParagraphHi@gpt-5.6-luna\endcsname{0.30}
\expandafter\def\csname ins@gapParagraphLo@gpt-5.6-luna\endcsname{0.12}
\expandafter\def\csname ins@gapU@gpt-5.6-luna\endcsname{0.56}
\expandafter\def\csname ins@gapUHi@gpt-5.6-luna\endcsname{0.66}
\expandafter\def\csname ins@gapULo@gpt-5.6-luna\endcsname{0.47}
\expandafter\def\csname ins@gapW@gpt-5.6-luna\endcsname{0.57}
\expandafter\def\csname ins@gapWHi@gpt-5.6-luna\endcsname{0.67}
\expandafter\def\csname ins@gapWLo@gpt-5.6-luna\endcsname{0.48}
\expandafter\def\csname ins@lengap@gpt-5.6-luna\endcsname{0.01}
\expandafter\def\csname ins@lengapHi@gpt-5.6-luna\endcsname{0.02}
\expandafter\def\csname ins@lengapLo@gpt-5.6-luna\endcsname{0.00}
\expandafter\def\csname ins@lengapU@gpt-5.6-luna\endcsname{0.01}
\expandafter\def\csname ins@lengapUHi@gpt-5.6-luna\endcsname{0.03}
\expandafter\def\csname ins@lengapULo@gpt-5.6-luna\endcsname{0.00}
\expandafter\def\csname ins@lengapW@gpt-5.6-luna\endcsname{0.01}
\expandafter\def\csname ins@lengapWHi@gpt-5.6-luna\endcsname{0.02}
\expandafter\def\csname ins@lengapWLo@gpt-5.6-luna\endcsname{0.00}
\expandafter\def\csname ins@missing@gpt-5.6-luna\endcsname{0}
\expandafter\def\csname ins@missingHT@gpt-5.6-luna\endcsname{0}
\expandafter\def\csname ins@multiShare@gpt-5.6-luna\endcsname{75}
\expandafter\def\csname ins@noctxW@gpt-5.6-luna\endcsname{1.00}
\expandafter\def\csname ins@noctxWHi@gpt-5.6-luna\endcsname{1.00}
\expandafter\def\csname ins@noctxWLo@gpt-5.6-luna\endcsname{1.00}
\expandafter\def\csname ins@offbyoneHT@gpt-5.6-luna\endcsname{0}
\expandafter\def\csname ins@overrefW@gpt-5.6-luna\endcsname{0.00}
\expandafter\def\csname ins@overrefWHi@gpt-5.6-luna\endcsname{0.00}
\expandafter\def\csname ins@overrefWLo@gpt-5.6-luna\endcsname{0.00}
\expandafter\def\csname ins@pOneHT@gpt-5.6-luna\endcsname{0.41}
\expandafter\def\csname ins@pOneHTHi@gpt-5.6-luna\endcsname{0.48}
\expandafter\def\csname ins@pOneHTLo@gpt-5.6-luna\endcsname{0.32}
\expandafter\def\csname ins@pOneU@gpt-5.6-luna\endcsname{0.41}
\expandafter\def\csname ins@pOneUHi@gpt-5.6-luna\endcsname{0.50}
\expandafter\def\csname ins@pOneULo@gpt-5.6-luna\endcsname{0.32}
\expandafter\def\csname ins@pOneW@gpt-5.6-luna\endcsname{0.41}
\expandafter\def\csname ins@pOneWHi@gpt-5.6-luna\endcsname{0.48}
\expandafter\def\csname ins@pOneWLo@gpt-5.6-luna\endcsname{0.32}
\expandafter\def\csname ins@refusalW@gpt-5.6-luna\endcsname{0.66}
\expandafter\def\csname ins@refusalWHi@gpt-5.6-luna\endcsname{0.83}
\expandafter\def\csname ins@refusalWLo@gpt-5.6-luna\endcsname{0.48}
\expandafter\def\csname ins@stprecision@gpt-5.6-luna\endcsname{0.98}
\expandafter\def\csname ins@stprecisionHi@gpt-5.6-luna\endcsname{1.00}
\expandafter\def\csname ins@stprecisionLo@gpt-5.6-luna\endcsname{0.96}
\expandafter\def\csname ins@strecall@gpt-5.6-luna\endcsname{0.60}
\expandafter\def\csname ins@strecallHi@gpt-5.6-luna\endcsname{0.67}
\expandafter\def\csname ins@strecallLo@gpt-5.6-luna\endcsname{0.54}
\expandafter\def\csname ins@supNonGold@gpt-5.6-luna\endcsname{10}
\expandafter\def\csname ins@tsPerStD@gpt-5.6-luna\endcsname{-0.22}
\expandafter\def\csname ins@tsPerStS@gpt-5.6-luna\endcsname{1.32}
\expandafter\def\csname ins@tsPerStT@gpt-5.6-luna\endcsname{1.54}
\expandafter\def\csname ins@tsPrecD@gpt-5.6-luna\endcsname{-0.05}
\expandafter\def\csname ins@tsPrecS@gpt-5.6-luna\endcsname{0.65}
\expandafter\def\csname ins@tsPrecT@gpt-5.6-luna\endcsname{0.69}
\expandafter\def\csname ins@undercited@gpt-5.6-luna\endcsname{98}
\expandafter\def\csname ins@undercitedHT@gpt-5.6-luna\endcsname{99}
\expandafter\def\csname ins@unsupotherHT@gpt-5.6-luna\endcsname{1}
\expandafter\def\csname ins@unsupported@gpt-5.6-luna\endcsname{2}
\expandafter\def\csname ins@unsupportedHT@gpt-5.6-luna\endcsname{1}
\expandafter\def\csname ins@valid@gpt-5.6-luna\endcsname{0.44}
\expandafter\def\csname ins@validHT@gpt-5.6-luna\endcsname{0.43}
\expandafter\def\csname ins@validHTHi@gpt-5.6-luna\endcsname{0.52}
\expandafter\def\csname ins@validHTLo@gpt-5.6-luna\endcsname{0.33}
\expandafter\def\csname ins@validHi@gpt-5.6-luna\endcsname{0.53}
\expandafter\def\csname ins@validLo@gpt-5.6-luna\endcsname{0.34}
\expandafter\def\csname ins@acc@gpt-6-luna\endcsname{0.91}
\expandafter\def\csname ins@accHT@gpt-6-luna\endcsname{0.91}
\expandafter\def\csname ins@accHTHi@gpt-6-luna\endcsname{0.96}
\expandafter\def\csname ins@accHTLo@gpt-6-luna\endcsname{0.86}
\expandafter\def\csname ins@accHi@gpt-6-luna\endcsname{0.96}
\expandafter\def\csname ins@accLo@gpt-6-luna\endcsname{0.85}
\expandafter\def\csname ins@accU@gpt-6-luna\endcsname{0.91}
\expandafter\def\csname ins@accUHi@gpt-6-luna\endcsname{0.96}
\expandafter\def\csname ins@accULo@gpt-6-luna\endcsname{0.85}
\expandafter\def\csname ins@accW@gpt-6-luna\endcsname{0.91}
\expandafter\def\csname ins@accWHi@gpt-6-luna\endcsname{0.96}
\expandafter\def\csname ins@accWLo@gpt-6-luna\endcsname{0.86}
\expandafter\def\csname ins@gapCommonJudge@gpt-6-luna\endcsname{0.40}
\expandafter\def\csname ins@gapCommonJudgeHi@gpt-6-luna\endcsname{0.50}
\expandafter\def\csname ins@gapCommonJudgeLo@gpt-6-luna\endcsname{0.30}
\expandafter\def\csname ins@gapNonclaim@gpt-6-luna\endcsname{0.37}
\expandafter\def\csname ins@gapNonclaimHi@gpt-6-luna\endcsname{0.47}
\expandafter\def\csname ins@gapNonclaimLo@gpt-6-luna\endcsname{0.28}
\expandafter\def\csname ins@gapParagraph@gpt-6-luna\endcsname{0.07}
\expandafter\def\csname ins@gapParagraphHi@gpt-6-luna\endcsname{0.14}
\expandafter\def\csname ins@gapParagraphLo@gpt-6-luna\endcsname{0.02}
\expandafter\def\csname ins@gapU@gpt-6-luna\endcsname{0.44}
\expandafter\def\csname ins@gapUHi@gpt-6-luna\endcsname{0.53}
\expandafter\def\csname ins@gapULo@gpt-6-luna\endcsname{0.34}
\expandafter\def\csname ins@gapW@gpt-6-luna\endcsname{0.42}
\expandafter\def\csname ins@gapWHi@gpt-6-luna\endcsname{0.52}
\expandafter\def\csname ins@gapWLo@gpt-6-luna\endcsname{0.32}
\expandafter\def\csname ins@lengap@gpt-6-luna\endcsname{0.03}
\expandafter\def\csname ins@lengapHi@gpt-6-luna\endcsname{0.08}
\expandafter\def\csname ins@lengapLo@gpt-6-luna\endcsname{0.00}
\expandafter\def\csname ins@lengapU@gpt-6-luna\endcsname{0.03}
\expandafter\def\csname ins@lengapUHi@gpt-6-luna\endcsname{0.07}
\expandafter\def\csname ins@lengapULo@gpt-6-luna\endcsname{0.00}
\expandafter\def\csname ins@lengapW@gpt-6-luna\endcsname{0.03}
\expandafter\def\csname ins@lengapWHi@gpt-6-luna\endcsname{0.08}
\expandafter\def\csname ins@lengapWLo@gpt-6-luna\endcsname{0.00}
\expandafter\def\csname ins@missing@gpt-6-luna\endcsname{0}
\expandafter\def\csname ins@missingHT@gpt-6-luna\endcsname{0}
\expandafter\def\csname ins@multiShare@gpt-6-luna\endcsname{66}
\expandafter\def\csname ins@noctxW@gpt-6-luna\endcsname{1.00}
\expandafter\def\csname ins@noctxWHi@gpt-6-luna\endcsname{1.00}
\expandafter\def\csname ins@noctxWLo@gpt-6-luna\endcsname{1.00}
\expandafter\def\csname ins@offbyoneHT@gpt-6-luna\endcsname{0}
\expandafter\def\csname ins@overrefW@gpt-6-luna\endcsname{0.00}
\expandafter\def\csname ins@overrefWHi@gpt-6-luna\endcsname{0.00}
\expandafter\def\csname ins@overrefWLo@gpt-6-luna\endcsname{0.00}
\expandafter\def\csname ins@pOneHT@gpt-6-luna\endcsname{0.53}
\expandafter\def\csname ins@pOneHTHi@gpt-6-luna\endcsname{0.62}
\expandafter\def\csname ins@pOneHTLo@gpt-6-luna\endcsname{0.44}
\expandafter\def\csname ins@pOneU@gpt-6-luna\endcsname{0.51}
\expandafter\def\csname ins@pOneUHi@gpt-6-luna\endcsname{0.61}
\expandafter\def\csname ins@pOneULo@gpt-6-luna\endcsname{0.42}
\expandafter\def\csname ins@pOneW@gpt-6-luna\endcsname{0.53}
\expandafter\def\csname ins@pOneWHi@gpt-6-luna\endcsname{0.62}
\expandafter\def\csname ins@pOneWLo@gpt-6-luna\endcsname{0.44}
\expandafter\def\csname ins@refusalW@gpt-6-luna\endcsname{0.83}
\expandafter\def\csname ins@refusalWHi@gpt-6-luna\endcsname{0.96}
\expandafter\def\csname ins@refusalWLo@gpt-6-luna\endcsname{0.69}
\expandafter\def\csname ins@stprecision@gpt-6-luna\endcsname{0.99}
\expandafter\def\csname ins@stprecisionHi@gpt-6-luna\endcsname{1.00}
\expandafter\def\csname ins@stprecisionLo@gpt-6-luna\endcsname{0.97}
\expandafter\def\csname ins@strecall@gpt-6-luna\endcsname{0.70}
\expandafter\def\csname ins@strecallHi@gpt-6-luna\endcsname{0.76}
\expandafter\def\csname ins@strecallLo@gpt-6-luna\endcsname{0.65}
\expandafter\def\csname ins@supNonGold@gpt-6-luna\endcsname{5}
\expandafter\def\csname ins@tsPerStD@gpt-6-luna\endcsname{-0.15}
\expandafter\def\csname ins@tsPerStS@gpt-6-luna\endcsname{1.49}
\expandafter\def\csname ins@tsPerStT@gpt-6-luna\endcsname{1.64}
\expandafter\def\csname ins@tsPrecD@gpt-6-luna\endcsname{-0.02}
\expandafter\def\csname ins@tsPrecS@gpt-6-luna\endcsname{0.72}
\expandafter\def\csname ins@tsPrecT@gpt-6-luna\endcsname{0.75}
\expandafter\def\csname ins@undercited@gpt-6-luna\endcsname{94}
\expandafter\def\csname ins@undercitedHT@gpt-6-luna\endcsname{93}
\expandafter\def\csname ins@unsupotherHT@gpt-6-luna\endcsname{7}
\expandafter\def\csname ins@unsupported@gpt-6-luna\endcsname{6}
\expandafter\def\csname ins@unsupportedHT@gpt-6-luna\endcsname{7}
\expandafter\def\csname ins@valid@gpt-6-luna\endcsname{0.56}
\expandafter\def\csname ins@validHT@gpt-6-luna\endcsname{0.58}
\expandafter\def\csname ins@validHTHi@gpt-6-luna\endcsname{0.68}
\expandafter\def\csname ins@validHTLo@gpt-6-luna\endcsname{0.48}
\expandafter\def\csname ins@validHi@gpt-6-luna\endcsname{0.66}
\expandafter\def\csname ins@validLo@gpt-6-luna\endcsname{0.47}
\expandafter\def\csname ins@acc@gpt-6.1-sol\endcsname{0.94}
\expandafter\def\csname ins@accHT@gpt-6.1-sol\endcsname{0.94}
\expandafter\def\csname ins@accHTHi@gpt-6.1-sol\endcsname{0.97}
\expandafter\def\csname ins@accHTLo@gpt-6.1-sol\endcsname{0.91}
\expandafter\def\csname ins@accHi@gpt-6.1-sol\endcsname{0.97}
\expandafter\def\csname ins@accLo@gpt-6.1-sol\endcsname{0.90}
\expandafter\def\csname ins@accU@gpt-6.1-sol\endcsname{0.94}
\expandafter\def\csname ins@accUHi@gpt-6.1-sol\endcsname{0.97}
\expandafter\def\csname ins@accULo@gpt-6.1-sol\endcsname{0.90}
\expandafter\def\csname ins@accW@gpt-6.1-sol\endcsname{0.94}
\expandafter\def\csname ins@accWHi@gpt-6.1-sol\endcsname{0.97}
\expandafter\def\csname ins@accWLo@gpt-6.1-sol\endcsname{0.91}
\expandafter\def\csname ins@gapCommonJudge@gpt-6.1-sol\endcsname{0.60}
\expandafter\def\csname ins@gapCommonJudgeHi@gpt-6.1-sol\endcsname{0.70}
\expandafter\def\csname ins@gapCommonJudgeLo@gpt-6.1-sol\endcsname{0.52}
\expandafter\def\csname ins@gapNonclaim@gpt-6.1-sol\endcsname{0.53}
\expandafter\def\csname ins@gapNonclaimHi@gpt-6.1-sol\endcsname{0.64}
\expandafter\def\csname ins@gapNonclaimLo@gpt-6.1-sol\endcsname{0.42}
\expandafter\def\csname ins@gapParagraph@gpt-6.1-sol\endcsname{0.25}
\expandafter\def\csname ins@gapParagraphHi@gpt-6.1-sol\endcsname{0.34}
\expandafter\def\csname ins@gapParagraphLo@gpt-6.1-sol\endcsname{0.17}
\expandafter\def\csname ins@gapU@gpt-6.1-sol\endcsname{0.61}
\expandafter\def\csname ins@gapUHi@gpt-6.1-sol\endcsname{0.69}
\expandafter\def\csname ins@gapULo@gpt-6.1-sol\endcsname{0.54}
\expandafter\def\csname ins@gapW@gpt-6.1-sol\endcsname{0.62}
\expandafter\def\csname ins@gapWHi@gpt-6.1-sol\endcsname{0.70}
\expandafter\def\csname ins@gapWLo@gpt-6.1-sol\endcsname{0.53}
\expandafter\def\csname ins@lengap@gpt-6.1-sol\endcsname{0.08}
\expandafter\def\csname ins@lengapHi@gpt-6.1-sol\endcsname{0.13}
\expandafter\def\csname ins@lengapLo@gpt-6.1-sol\endcsname{0.05}
\expandafter\def\csname ins@lengapU@gpt-6.1-sol\endcsname{0.09}
\expandafter\def\csname ins@lengapUHi@gpt-6.1-sol\endcsname{0.13}
\expandafter\def\csname ins@lengapULo@gpt-6.1-sol\endcsname{0.06}
\expandafter\def\csname ins@lengapW@gpt-6.1-sol\endcsname{0.08}
\expandafter\def\csname ins@lengapWHi@gpt-6.1-sol\endcsname{0.13}
\expandafter\def\csname ins@lengapWLo@gpt-6.1-sol\endcsname{0.05}
\expandafter\def\csname ins@missing@gpt-6.1-sol\endcsname{0}
\expandafter\def\csname ins@missingHT@gpt-6.1-sol\endcsname{1}
\expandafter\def\csname ins@multiShare@gpt-6.1-sol\endcsname{79}
\expandafter\def\csname ins@noctxW@gpt-6.1-sol\endcsname{1.00}
\expandafter\def\csname ins@noctxWHi@gpt-6.1-sol\endcsname{1.00}
\expandafter\def\csname ins@noctxWLo@gpt-6.1-sol\endcsname{1.00}
\expandafter\def\csname ins@offbyoneHT@gpt-6.1-sol\endcsname{0}
\expandafter\def\csname ins@overrefW@gpt-6.1-sol\endcsname{0.00}
\expandafter\def\csname ins@overrefWHi@gpt-6.1-sol\endcsname{0.00}
\expandafter\def\csname ins@overrefWLo@gpt-6.1-sol\endcsname{0.00}
\expandafter\def\csname ins@pOneHT@gpt-6.1-sol\endcsname{0.36}
\expandafter\def\csname ins@pOneHTHi@gpt-6.1-sol\endcsname{0.44}
\expandafter\def\csname ins@pOneHTLo@gpt-6.1-sol\endcsname{0.28}
\expandafter\def\csname ins@pOneU@gpt-6.1-sol\endcsname{0.36}
\expandafter\def\csname ins@pOneUHi@gpt-6.1-sol\endcsname{0.43}
\expandafter\def\csname ins@pOneULo@gpt-6.1-sol\endcsname{0.29}
\expandafter\def\csname ins@pOneW@gpt-6.1-sol\endcsname{0.36}
\expandafter\def\csname ins@pOneWHi@gpt-6.1-sol\endcsname{0.44}
\expandafter\def\csname ins@pOneWLo@gpt-6.1-sol\endcsname{0.28}
\expandafter\def\csname ins@refusalW@gpt-6.1-sol\endcsname{0.81}
\expandafter\def\csname ins@refusalWHi@gpt-6.1-sol\endcsname{0.93}
\expandafter\def\csname ins@refusalWLo@gpt-6.1-sol\endcsname{0.67}
\expandafter\def\csname ins@stprecision@gpt-6.1-sol\endcsname{0.95}
\expandafter\def\csname ins@stprecisionHi@gpt-6.1-sol\endcsname{0.97}
\expandafter\def\csname ins@stprecisionLo@gpt-6.1-sol\endcsname{0.93}
\expandafter\def\csname ins@strecall@gpt-6.1-sol\endcsname{0.56}
\expandafter\def\csname ins@strecallHi@gpt-6.1-sol\endcsname{0.62}
\expandafter\def\csname ins@strecallLo@gpt-6.1-sol\endcsname{0.51}
\expandafter\def\csname ins@supNonGold@gpt-6.1-sol\endcsname{16}
\expandafter\def\csname ins@tsPerStD@gpt-6.1-sol\endcsname{-0.25}
\expandafter\def\csname ins@tsPerStS@gpt-6.1-sol\endcsname{1.25}
\expandafter\def\csname ins@tsPerStT@gpt-6.1-sol\endcsname{1.50}
\expandafter\def\csname ins@tsPrecD@gpt-6.1-sol\endcsname{0.00}
\expandafter\def\csname ins@tsPrecS@gpt-6.1-sol\endcsname{0.65}
\expandafter\def\csname ins@tsPrecT@gpt-6.1-sol\endcsname{0.65}
\expandafter\def\csname ins@undercited@gpt-6.1-sol\endcsname{86}
\expandafter\def\csname ins@undercitedHT@gpt-6.1-sol\endcsname{86}
\expandafter\def\csname ins@unsupotherHT@gpt-6.1-sol\endcsname{13}
\expandafter\def\csname ins@unsupported@gpt-6.1-sol\endcsname{14}
\expandafter\def\csname ins@unsupportedHT@gpt-6.1-sol\endcsname{13}
\expandafter\def\csname ins@valid@gpt-6.1-sol\endcsname{0.39}
\expandafter\def\csname ins@validHT@gpt-6.1-sol\endcsname{0.38}
\expandafter\def\csname ins@validHTHi@gpt-6.1-sol\endcsname{0.47}
\expandafter\def\csname ins@validHTLo@gpt-6.1-sol\endcsname{0.30}
\expandafter\def\csname ins@validHi@gpt-6.1-sol\endcsname{0.46}
\expandafter\def\csname ins@validLo@gpt-6.1-sol\endcsname{0.31}
\providecommand{\InsJVStratum}[2]{\ifcsname insjv@#1@#2\endcsname\csname insjv@#1@#2\endcsname\else{\color{red}?.??}\fi}
\expandafter\def\csname insjv@gemma|invalid@n\endcsname{16}
\expandafter\def\csname insjv@gemma|invalid@pi\endcsname{0.088}
\expandafter\def\csname insjv@gemma|invalid@humaninv\endcsname{9}
\expandafter\def\csname insjv@gemma|invalid@judgeinv\endcsname{16}
\expandafter\def\csname insjv@gemma|valid@n\endcsname{22}
\expandafter\def\csname insjv@gemma|valid@pi\endcsname{0.177}
\expandafter\def\csname insjv@gemma|valid@humaninv\endcsname{0}
\expandafter\def\csname insjv@gemma|valid@judgeinv\endcsname{0}
\expandafter\def\csname insjv@gpt|invalid@n\endcsname{19}
\expandafter\def\csname insjv@gpt|invalid@pi\endcsname{0.049}
\expandafter\def\csname insjv@gpt|invalid@humaninv\endcsname{16}
\expandafter\def\csname insjv@gpt|invalid@judgeinv\endcsname{19}
\expandafter\def\csname insjv@gpt|tie@n\endcsname{20}
\expandafter\def\csname insjv@gpt|tie@pi\endcsname{0.278}
\expandafter\def\csname insjv@gpt|tie@humaninv\endcsname{12}
\expandafter\def\csname insjv@gpt|tie@judgeinv\endcsname{14}
\expandafter\def\csname insjv@gpt|valid@n\endcsname{43}
\expandafter\def\csname insjv@gpt|valid@pi\endcsname{0.201}
\expandafter\def\csname insjv@gpt|valid@humaninv\endcsname{0}
\expandafter\def\csname insjv@gpt|valid@judgeinv\endcsname{0}
\expandafter\def\csname insjv@llama|invalid@n\endcsname{13}
\expandafter\def\csname insjv@llama|invalid@pi\endcsname{0.066}
\expandafter\def\csname insjv@llama|invalid@humaninv\endcsname{11}
\expandafter\def\csname insjv@llama|invalid@judgeinv\endcsname{13}
\expandafter\def\csname insjv@llama|valid@n\endcsname{19}
\expandafter\def\csname insjv@llama|valid@pi\endcsname{0.279}
\expandafter\def\csname insjv@llama|valid@humaninv\endcsname{0}
\expandafter\def\csname insjv@llama|valid@judgeinv\endcsname{0}
\expandafter\def\csname insjv@qwen|invalid@n\endcsname{20}
\expandafter\def\csname insjv@qwen|invalid@pi\endcsname{0.056}
\expandafter\def\csname insjv@qwen|invalid@humaninv\endcsname{19}
\expandafter\def\csname insjv@qwen|invalid@judgeinv\endcsname{20}
\expandafter\def\csname insjv@qwen|valid@n\endcsname{28}
\expandafter\def\csname insjv@qwen|valid@pi\endcsname{0.757}
\expandafter\def\csname insjv@qwen|valid@humaninv\endcsname{5}
\expandafter\def\csname insjv@qwen|valid@judgeinv\endcsname{0}

\pvset{confirmatory:C2:hi}{0.406}  % P02
\pvset{confirmatory:C2:lo}{0.226}  % P02
\pvset{confirmatory:C2:point}{0.316}  % P02
\pvset{confirmatory:C3:hi}{0.147}  % P03
\pvset{confirmatory:C3:lo}{0.049}  % P03
\pvset{confirmatory:C3:p_holm}{0.056}  % P03
\pvset{confirmatory:C3:p_holm@p}{$p=0.056$}
\pvset{confirmatory:C3:point}{0.097}  % P03
\pvset{confirmatory:C3:reject}{no}  % P03
\pvset{confirmatory:C4:hi}{0.083}  % P04
\pvset{confirmatory:C4:lo}{0.014}  % P04
\pvset{confirmatory:C4:p_holm}{0.159}  % P04
\pvset{confirmatory:C4:p_holm@p}{$p=0.159$}
\pvset{confirmatory:C4:point}{0.046}  % P04
\pvset{confirmatory:C4:reject}{no}  % P04
\pvset{domain:pooled|COURSE:P1}{0.220}  % P32
\pvsetpct{domain:pooled|COURSE:P1}{22.0}
\pvset{domain:pooled|COURSE:cite_F1}{0.420}  % P32
\pvset{domain:pooled|COURSE:have_over_refusal}{0.045}  % P32
\pvsetpct{domain:pooled|COURSE:have_over_refusal}{4.5}
\pvset{domain:pooled|COURSE:nopos_refusal}{0.778}  % P32
\pvsetpct{domain:pooled|COURSE:nopos_refusal}{77.8}
\pvset{domain:pooled|COURSE:pooled_hi}{0.326}  % P32
\pvsetpct{domain:pooled|COURSE:pooled_hi}{32.6}
\pvset{domain:pooled|COURSE:pooled_lo}{0.104}  % P32
\pvsetpct{domain:pooled|COURSE:pooled_lo}{10.4}
\pvset{domain:pooled|EXPERT:P1}{0.220}  % P32
\pvsetpct{domain:pooled|EXPERT:P1}{22.0}
\pvset{domain:pooled|EXPERT:cite_F1}{0.435}  % P32
\pvset{domain:pooled|EXPERT:have_over_refusal}{0.067}  % P32
\pvsetpct{domain:pooled|EXPERT:have_over_refusal}{6.7}
\pvset{domain:pooled|EXPERT:nopos_refusal}{0.458}  % P32
\pvsetpct{domain:pooled|EXPERT:nopos_refusal}{45.8}
\pvset{domain:pooled|EXPERT:pooled_hi}{0.325}  % P32
\pvsetpct{domain:pooled|EXPERT:pooled_hi}{32.5}
\pvset{domain:pooled|EXPERT:pooled_lo}{0.134}  % P32
\pvsetpct{domain:pooled|EXPERT:pooled_lo}{13.4}
\pvset{domain:pooled|LEGAL:P1}{0.189}  % P32
\pvsetpct{domain:pooled|LEGAL:P1}{18.9}
\pvset{domain:pooled|LEGAL:cite_F1}{0.391}  % P32
\pvset{domain:pooled|LEGAL:have_over_refusal}{0.033}  % P32
\pvsetpct{domain:pooled|LEGAL:have_over_refusal}{3.3}
\pvset{domain:pooled|LEGAL:nopos_refusal}{0.438}  % P32
\pvsetpct{domain:pooled|LEGAL:nopos_refusal}{43.8}
\pvset{domain:pooled|LEGAL:pooled_hi}{0.240}  % P32
\pvsetpct{domain:pooled|LEGAL:pooled_hi}{24.0}
\pvset{domain:pooled|LEGAL:pooled_lo}{0.134}  % P32
\pvsetpct{domain:pooled|LEGAL:pooled_lo}{13.4}
\pvset{domain:pooled|MEDICAL:P1}{0.248}  % P32
\pvsetpct{domain:pooled|MEDICAL:P1}{24.8}
\pvset{domain:pooled|MEDICAL:cite_F1}{0.428}  % P32
\pvset{domain:pooled|MEDICAL:have_over_refusal}{0.061}  % P32
\pvsetpct{domain:pooled|MEDICAL:have_over_refusal}{6.1}
\pvset{domain:pooled|MEDICAL:nopos_refusal}{0.621}  % P32
\pvsetpct{domain:pooled|MEDICAL:nopos_refusal}{62.1}
\pvset{domain:pooled|MEDICAL:pooled_hi}{0.324}  % P32
\pvsetpct{domain:pooled|MEDICAL:pooled_hi}{32.4}
\pvset{domain:pooled|MEDICAL:pooled_lo}{0.130}  % P32
\pvsetpct{domain:pooled|MEDICAL:pooled_lo}{13.0}
\pvset{domain:pooled|NEWS:P1}{0.249}  % P32
\pvsetpct{domain:pooled|NEWS:P1}{24.9}
\pvset{domain:pooled|NEWS:cite_F1}{0.422}  % P32
\pvset{domain:pooled|NEWS:have_over_refusal}{0.053}  % P32
\pvsetpct{domain:pooled|NEWS:have_over_refusal}{5.3}
\pvset{domain:pooled|NEWS:nopos_refusal}{0.792}  % P32
\pvsetpct{domain:pooled|NEWS:nopos_refusal}{79.2}
\pvset{domain:pooled|NEWS:pooled_hi}{0.328}  % P32
\pvsetpct{domain:pooled|NEWS:pooled_hi}{32.8}
\pvset{domain:pooled|NEWS:pooled_lo}{0.174}  % P32
\pvsetpct{domain:pooled|NEWS:pooled_lo}{17.4}
\pvset{domain:pooled|VIQUAD:P1}{0.218}  % P32
\pvsetpct{domain:pooled|VIQUAD:P1}{21.8}
\pvset{domain:pooled|VIQUAD:cite_F1}{0.410}  % P32
\pvset{domain:pooled|VIQUAD:have_over_refusal}{0.069}  % P32
\pvsetpct{domain:pooled|VIQUAD:have_over_refusal}{6.9}
\pvset{domain:pooled|VIQUAD:nopos_refusal}{0.675}  % P32
\pvsetpct{domain:pooled|VIQUAD:nopos_refusal}{67.5}
\pvset{domain:pooled|VIQUAD:pooled_hi}{0.319}  % P32
\pvsetpct{domain:pooled|VIQUAD:pooled_hi}{31.9}
\pvset{domain:pooled|VIQUAD:pooled_lo}{0.133}  % P32
\pvsetpct{domain:pooled|VIQUAD:pooled_lo}{13.3}
\pvset{error_types:cite_outside_prompt:gemma}{2}  % P22
\pvset{error_types:cite_outside_prompt:gpt}{0}  % P22
\pvset{error_types:cite_outside_prompt:llama}{1}  % P22
\pvset{error_types:cite_outside_prompt:qwen}{6}  % P22
\pvset{error_types:cite_outside_prompt:total}{9}  % P22
\pvset{error_types:n_invalid:gemma}{9}  % P22
\pvset{error_types:n_invalid:gpt}{28}  % P22
\pvset{error_types:n_invalid:llama}{11}  % P22
\pvset{error_types:n_invalid:qwen}{24}  % P22
\pvset{error_types:n_invalid:total}{72}  % P22
\pvset{error_types:no_cites_or_format:gemma}{0}  % P22
\pvset{error_types:no_cites_or_format:gpt}{0}  % P22
\pvset{error_types:no_cites_or_format:llama}{2}  % P22
\pvset{error_types:no_cites_or_format:qwen}{6}  % P22
\pvset{error_types:no_cites_or_format:total}{8}  % P22
\pvset{error_types:no_gold_cited:gemma}{0}  % P22
\pvset{error_types:no_gold_cited:gpt}{0}  % P22
\pvset{error_types:no_gold_cited:llama}{1}  % P22
\pvset{error_types:no_gold_cited:qwen}{8}  % P22
\pvset{error_types:no_gold_cited:total}{9}  % P22
\pvset{error_types:other:gemma}{0}  % P22
\pvset{error_types:other:gpt}{0}  % P22
\pvset{error_types:other:llama}{0}  % P22
\pvset{error_types:other:qwen}{2}  % P22
\pvset{error_types:other:total}{2}  % P22
\pvset{error_types:post_rationalised:gemma}{1}  % P22
\pvset{error_types:post_rationalised:gpt}{0}  % P22
\pvset{error_types:post_rationalised:llama}{1}  % P22
\pvset{error_types:post_rationalised:qwen}{0}  % P22
\pvset{error_types:post_rationalised:total}{2}  % P22
\pvset{error_types:uncited_statement:gemma}{6}  % P22
\pvset{error_types:uncited_statement:gpt}{28}  % P22
\pvset{error_types:uncited_statement:llama}{6}  % P22
\pvset{error_types:uncited_statement:qwen}{12}  % P22
\pvset{error_types:uncited_statement:total}{52}  % P22
\pvset{error_types:unsupported_statement:gemma}{4}  % P22
\pvset{error_types:unsupported_statement:gpt}{3}  % P22
\pvset{error_types:unsupported_statement:llama}{7}  % P22
\pvset{error_types:unsupported_statement:qwen}{9}  % P22
\pvset{error_types:unsupported_statement:total}{23}  % P22
\pvset{gensens:pass_max:value}{0.826}  % P17
\pvset{gensens:pass_min:value}{0.519}  % P17
\pvset{gensens:tau_max:value}{0.786}  % P17
\pvset{gensens:tau_min:value}{-0.071}  % P17
\pvset{h1_models:Gemma-4-26B-A4B:H1_HT}{0.441}  % P01
\pvsetpct{h1_models:Gemma-4-26B-A4B:H1_HT}{44.1}
\pvset{h1_models:Gemma-4-26B-A4B:H1_HT_hi}{0.546}  % P01
\pvsetpct{h1_models:Gemma-4-26B-A4B:H1_HT_hi}{54.6}
\pvset{h1_models:Gemma-4-26B-A4B:H1_HT_lo}{0.328}  % P01
\pvsetpct{h1_models:Gemma-4-26B-A4B:H1_HT_lo}{32.8}
\pvset{h1_models:Gemma-4-26B-A4B:n_ac}{107}  % P01
\pvset{h1_models:Gemma-4-E2B:H1_HT}{0.617}  % P01
\pvsetpct{h1_models:Gemma-4-E2B:H1_HT}{61.7}
\pvset{h1_models:Gemma-4-E2B:H1_HT_hi}{0.717}  % P01
\pvsetpct{h1_models:Gemma-4-E2B:H1_HT_hi}{71.7}
\pvset{h1_models:Gemma-4-E2B:H1_HT_lo}{0.505}  % P01
\pvsetpct{h1_models:Gemma-4-E2B:H1_HT_lo}{50.5}
\pvset{h1_models:Gemma-4-E2B:n_ac}{85}  % P01
\pvset{h1_models:Llama-3.1-8B:H1_HT}{0.641}  % P01
\pvsetpct{h1_models:Llama-3.1-8B:H1_HT}{64.1}
\pvset{h1_models:Llama-3.1-8B:H1_HT_hi}{0.745}  % P01
\pvsetpct{h1_models:Llama-3.1-8B:H1_HT_hi}{74.5}
\pvset{h1_models:Llama-3.1-8B:H1_HT_lo}{0.524}  % P01
\pvsetpct{h1_models:Llama-3.1-8B:H1_HT_lo}{52.4}
\pvset{h1_models:Llama-3.1-8B:n_ac}{61}  % P01
\pvset{h1_models:Llama-3.2-3B:H1_HT}{0.922}  % P01
\pvsetpct{h1_models:Llama-3.2-3B:H1_HT}{92.2}
\pvset{h1_models:Llama-3.2-3B:H1_HT_hi}{1.000}  % P01
\pvsetpct{h1_models:Llama-3.2-3B:H1_HT_hi}{100.0}
\pvset{h1_models:Llama-3.2-3B:H1_HT_lo}{0.801}  % P01
\pvsetpct{h1_models:Llama-3.2-3B:H1_HT_lo}{80.1}
\pvset{h1_models:Llama-3.2-3B:n_ac}{34}  % P01
\pvset{h1_models:Qwen3.5-0.8B:H1_HT}{0.833}  % P01
\pvsetpct{h1_models:Qwen3.5-0.8B:H1_HT}{83.3}
\pvset{h1_models:Qwen3.5-0.8B:H1_HT_hi}{0.964}  % P01
\pvsetpct{h1_models:Qwen3.5-0.8B:H1_HT_hi}{96.4}
\pvset{h1_models:Qwen3.5-0.8B:H1_HT_lo}{0.654}  % P01
\pvsetpct{h1_models:Qwen3.5-0.8B:H1_HT_lo}{65.4}
\pvset{h1_models:Qwen3.5-0.8B:n_ac}{25}  % P01
\pvset{h1_models:Qwen3.5-4B:H1_HT}{0.859}  % P01
\pvsetpct{h1_models:Qwen3.5-4B:H1_HT}{85.9}
\pvset{h1_models:Qwen3.5-4B:H1_HT_hi}{0.948}  % P01
\pvsetpct{h1_models:Qwen3.5-4B:H1_HT_hi}{94.8}
\pvset{h1_models:Qwen3.5-4B:H1_HT_lo}{0.769}  % P01
\pvsetpct{h1_models:Qwen3.5-4B:H1_HT_lo}{76.9}
\pvset{h1_models:Qwen3.5-4B:n_ac}{95}  % P01
\pvset{h1_models:SEA-LION-v3-8B:H1_HT}{0.710}  % P01
\pvsetpct{h1_models:SEA-LION-v3-8B:H1_HT}{71.0}
\pvset{h1_models:SEA-LION-v3-8B:H1_HT_hi}{0.826}  % P01
\pvsetpct{h1_models:SEA-LION-v3-8B:H1_HT_hi}{82.6}
\pvset{h1_models:SEA-LION-v3-8B:H1_HT_lo}{0.591}  % P01
\pvsetpct{h1_models:SEA-LION-v3-8B:H1_HT_lo}{59.1}
\pvset{h1_models:SEA-LION-v3-8B:n_ac}{77}  % P01
\pvset{h1_models:Sailor2-8B:H1_HT}{0.843}  % P01
\pvsetpct{h1_models:Sailor2-8B:H1_HT}{84.3}
\pvset{h1_models:Sailor2-8B:H1_HT_hi}{0.932}  % P01
\pvsetpct{h1_models:Sailor2-8B:H1_HT_hi}{93.2}
\pvset{h1_models:Sailor2-8B:H1_HT_lo}{0.751}  % P01
\pvsetpct{h1_models:Sailor2-8B:H1_HT_lo}{75.1}
\pvset{h1_models:Sailor2-8B:n_ac}{63}  % P01
\pvset{h1_models:SeaLLMs-v3-7B:H1_HT}{0.931}  % P01
\pvsetpct{h1_models:SeaLLMs-v3-7B:H1_HT}{93.1}
\pvset{h1_models:SeaLLMs-v3-7B:H1_HT_hi}{0.990}  % P01
\pvsetpct{h1_models:SeaLLMs-v3-7B:H1_HT_hi}{99.0}
\pvset{h1_models:SeaLLMs-v3-7B:H1_HT_lo}{0.850}  % P01
\pvsetpct{h1_models:SeaLLMs-v3-7B:H1_HT_lo}{85.0}
\pvset{h1_models:SeaLLMs-v3-7B:n_ac}{66}  % P01
\pvset{h1_models:gpt-4o-mini:H1_HT}{0.686}  % P01
\pvsetpct{h1_models:gpt-4o-mini:H1_HT}{68.6}
\pvset{h1_models:gpt-4o-mini:H1_HT_hi}{0.793}  % P01
\pvsetpct{h1_models:gpt-4o-mini:H1_HT_hi}{79.3}
\pvset{h1_models:gpt-4o-mini:H1_HT_lo}{0.581}  % P01
\pvsetpct{h1_models:gpt-4o-mini:H1_HT_lo}{58.1}
\pvset{h1_models:gpt-4o-mini:n_ac}{85}  % P01
\pvset{h1_models:gpt-5.6-luna:H1_HT}{0.571}  % P01
\pvsetpct{h1_models:gpt-5.6-luna:H1_HT}{57.1}
\pvset{h1_models:gpt-5.6-luna:H1_HT_hi}{0.665}  % P01
\pvsetpct{h1_models:gpt-5.6-luna:H1_HT_hi}{66.5}
\pvset{h1_models:gpt-5.6-luna:H1_HT_lo}{0.483}  % P01
\pvsetpct{h1_models:gpt-5.6-luna:H1_HT_lo}{48.3}
\pvset{h1_models:gpt-5.6-luna:n_ac}{114}  % P01
\pvset{h1_models:gpt-6-luna:H1_HT}{0.417}  % P01
\pvsetpct{h1_models:gpt-6-luna:H1_HT}{41.7}
\pvset{h1_models:gpt-6-luna:H1_HT_hi}{0.519}  % P01
\pvsetpct{h1_models:gpt-6-luna:H1_HT_hi}{51.9}
\pvset{h1_models:gpt-6-luna:H1_HT_lo}{0.322}  % P01
\pvsetpct{h1_models:gpt-6-luna:H1_HT_lo}{32.2}
\pvset{h1_models:gpt-6-luna:n_ac}{110}  % P01
\pvset{h1_models:gpt-6.1-sol:H1_HT}{0.616}  % P01
\pvsetpct{h1_models:gpt-6.1-sol:H1_HT}{61.6}
\pvset{h1_models:gpt-6.1-sol:H1_HT_hi}{0.705}  % P01
\pvsetpct{h1_models:gpt-6.1-sol:H1_HT_hi}{70.5}
\pvset{h1_models:gpt-6.1-sol:H1_HT_lo}{0.531}  % P01
\pvsetpct{h1_models:gpt-6.1-sol:H1_HT_lo}{53.1}
\pvset{h1_models:gpt-6.1-sol:n_ac}{113}  % P01
\pvset{h1_pooled:H1_HT:lower_one_sided}{0.649}  % P01
\pvset{h1_pooled:H1_HT:n_models}{11}  % P01
\pvset{h1_pooled:H1_HT:point}{0.688}  % P01
\pvset{h1_pooled:H1_HT:test_pass}{yes}  % P01
\pvset{h1_pooled:H1_HT_partial_correct:hi}{0.740}  % P01
\pvsetpct{h1_pooled:H1_HT_partial_correct:hi}{74.0}
\pvset{h1_pooled:H1_HT_partial_correct:lo}{0.650}  % P01
\pvsetpct{h1_pooled:H1_HT_partial_correct:lo}{65.0}
\pvset{h1_pooled:H1_HT_partial_correct:n_items}{121}  % P01
\pvset{h1_pooled:H1_HT_partial_correct:n_models}{11}  % P01
\pvset{h1_pooled:H1_HT_partial_correct:point}{0.695}  % P01
\pvsetpct{h1_pooled:H1_HT_partial_correct:point}{69.5}
\pvset{h1_pooled:H1_HT_question_cluster:hi}{0.734}  % P01
\pvsetpct{h1_pooled:H1_HT_question_cluster:hi}{73.4}
\pvset{h1_pooled:H1_HT_question_cluster:lo}{0.642}  % P01
\pvsetpct{h1_pooled:H1_HT_question_cluster:lo}{64.2}
\pvset{h1_pooled:H1_HT_question_cluster:n_items}{121}  % P01
\pvset{h1_pooled:H1_HT_question_cluster:n_models}{11}  % P01
\pvset{h1_pooled:H1_HT_question_cluster:point}{0.688}  % P01
\pvsetpct{h1_pooled:H1_HT_question_cluster:point}{68.8}
\pvset{h1_pooled:H1_unweighted:hi}{0.738}  % P01
\pvsetpct{h1_pooled:H1_unweighted:hi}{73.8}
\pvset{h1_pooled:H1_unweighted:lo}{0.647}  % P01
\pvsetpct{h1_pooled:H1_unweighted:lo}{64.7}
\pvset{h1_pooled:H1_unweighted:n_items}{121}  % P01
\pvset{h1_pooled:H1_unweighted:n_models}{11}  % P01
\pvset{h1_pooled:H1_unweighted:point}{0.694}  % P01
\pvsetpct{h1_pooled:H1_unweighted:point}{69.4}
\pvset{h1_pooled:part_i_HT:hi}{0.161}  % P01
\pvset{h1_pooled:part_i_HT:lo}{0.098}  % P01
\pvset{h1_pooled:part_i_HT:point}{0.129}  % P01
\pvset{h1_pooled:part_ii_HT:hi}{0.601}  % P01
\pvset{h1_pooled:part_ii_HT:lo}{0.513}  % P01
\pvset{h1_pooled:part_ii_HT:point}{0.559}  % P01
\pvset{hop_funnel:both_necessary:hi}{191}  % P14
\pvset{hop_funnel:both_necessary:lo}{71}  % P14
\pvset{hop_funnel:hop:bridge:n}{0}  % P14
\pvset{hop_funnel:hop_agree:n}{210}  % P14
\pvset{hop_funnel:single_doc_answerable:hi}{173}  % P14
\pvset{hop_funnel:single_doc_answerable:lo}{53}  % P14
\pvset{judge_validity:false_invalid:hi}{0.271}  % P22
\pvsetpct{judge_validity:false_invalid:hi}{27.1}
\pvset{judge_validity:false_invalid:lo}{0.098}  % P22
\pvsetpct{judge_validity:false_invalid:lo}{9.8}
\pvset{judge_validity:false_invalid:value}{0.167}  % P22
\pvsetpct{judge_validity:false_invalid:value}{16.7}
\pvset{judge_validity:false_valid:hi}{0.061}  % P22
\pvsetpct{judge_validity:false_valid:hi}{6.1}
\pvset{judge_validity:false_valid:lo}{0.003}  % P22
\pvsetpct{judge_validity:false_valid:lo}{0.3}
\pvset{judge_validity:false_valid:value}{0.014}  % P22
\pvsetpct{judge_validity:false_valid:value}{1.4}
\pvset{judge_validity:h1_human:value}{0.600}  % P22
\pvsetpct{judge_validity:h1_human:value}{60.0}
\pvset{judge_validity:h1_rogan_gladen:hi}{0.645}  % P22
\pvsetpct{judge_validity:h1_rogan_gladen:hi}{64.5}
\pvset{judge_validity:h1_rogan_gladen:lo}{0.461}  % P22
\pvsetpct{judge_validity:h1_rogan_gladen:lo}{46.1}
\pvset{judge_validity:h1_rogan_gladen:value}{0.560}  % P22
\pvsetpct{judge_validity:h1_rogan_gladen:value}{56.0}
\pvset{leaderboard:Gemma-4-26B-A4B:P1}{0.488}  % P06
\pvset{leaderboard:Gemma-4-26B-A4B:P1_hi}{0.588}  % P06
\pvset{leaderboard:Gemma-4-26B-A4B:P1_lo}{0.397}  % P06
\pvset{leaderboard:Gemma-4-26B-A4B:rank}{2}  % P06
\pvset{leaderboard:Gemma-4-26B-A4B:rank_hi}{3}  % P06
\pvset{leaderboard:Gemma-4-26B-A4B:rank_lo}{1}  % P06
\pvset{leaderboard:Gemma-4-E2B:P1}{0.281}  % P06
\pvset{leaderboard:Gemma-4-E2B:P1_hi}{0.356}  % P06
\pvset{leaderboard:Gemma-4-E2B:P1_lo}{0.210}  % P06
\pvset{leaderboard:Gemma-4-E2B:rank}{5}  % P06
\pvset{leaderboard:Gemma-4-E2B:rank_hi}{6}  % P06
\pvset{leaderboard:Gemma-4-E2B:rank_lo}{4}  % P06
\pvset{leaderboard:Llama-3.1-8B:P1}{0.182}  % P06
\pvset{leaderboard:Llama-3.1-8B:P1_hi}{0.245}  % P06
\pvset{leaderboard:Llama-3.1-8B:P1_lo}{0.127}  % P06
\pvset{leaderboard:Llama-3.1-8B:rank}{7}  % P06
\pvset{leaderboard:Llama-3.1-8B:rank_hi}{8}  % P06
\pvset{leaderboard:Llama-3.1-8B:rank_lo}{6}  % P06
\pvset{leaderboard:Llama-3.2-3B:P1}{0.025}  % P06
\pvset{leaderboard:Llama-3.2-3B:P1_hi}{0.057}  % P06
\pvset{leaderboard:Llama-3.2-3B:P1_lo}{0.000}  % P06
\pvset{leaderboard:Llama-3.2-3B:rank}{13}  % P06
\pvset{leaderboard:Llama-3.2-3B:rank_hi}{13}  % P06
\pvset{leaderboard:Llama-3.2-3B:rank_lo}{10}  % P06
\pvset{leaderboard:Qwen3.5-0.8B:P1}{0.033}  % P06
\pvset{leaderboard:Qwen3.5-0.8B:P1_hi}{0.069}  % P06
\pvset{leaderboard:Qwen3.5-0.8B:P1_lo}{0.007}  % P06
\pvset{leaderboard:Qwen3.5-0.8B:rank}{11}  % P06
\pvset{leaderboard:Qwen3.5-0.8B:rank_hi}{13}  % P06
\pvset{leaderboard:Qwen3.5-0.8B:rank_lo}{10}  % P06
\pvset{leaderboard:Qwen3.5-4B:P1}{0.083}  % P06
\pvset{leaderboard:Qwen3.5-4B:P1_hi}{0.142}  % P06
\pvset{leaderboard:Qwen3.5-4B:P1_lo}{0.033}  % P06
\pvset{leaderboard:Qwen3.5-4B:rank}{9}  % P06
\pvset{leaderboard:Qwen3.5-4B:rank_hi}{11}  % P06
\pvset{leaderboard:Qwen3.5-4B:rank_lo}{9}  % P06
\pvset{leaderboard:SEA-LION-v3-8B:P1}{0.174}  % P06
\pvset{leaderboard:SEA-LION-v3-8B:P1_hi}{0.252}  % P06
\pvset{leaderboard:SEA-LION-v3-8B:P1_lo}{0.104}  % P06
\pvset{leaderboard:SEA-LION-v3-8B:rank}{8}  % P06
\pvset{leaderboard:SEA-LION-v3-8B:rank_hi}{8}  % P06
\pvset{leaderboard:SEA-LION-v3-8B:rank_lo}{6}  % P06
\pvset{leaderboard:Sailor2-8B:P1}{0.074}  % P06
\pvset{leaderboard:Sailor2-8B:P1_hi}{0.123}  % P06
\pvset{leaderboard:Sailor2-8B:P1_lo}{0.034}  % P06
\pvset{leaderboard:Sailor2-8B:rank}{10}  % P06
\pvset{leaderboard:Sailor2-8B:rank_hi}{11}  % P06
\pvset{leaderboard:Sailor2-8B:rank_lo}{9}  % P06
\pvset{leaderboard:SeaLLMs-v3-7B:P1}{0.033}  % P06
\pvset{leaderboard:SeaLLMs-v3-7B:P1_hi}{0.071}  % P06
\pvset{leaderboard:SeaLLMs-v3-7B:P1_lo}{0.007}  % P06
\pvset{leaderboard:SeaLLMs-v3-7B:rank}{11}  % P06
\pvset{leaderboard:SeaLLMs-v3-7B:rank_hi}{13}  % P06
\pvset{leaderboard:SeaLLMs-v3-7B:rank_lo}{10}  % P06
\pvset{leaderboard:gpt-4o-mini:P1}{0.198}  % P06
\pvset{leaderboard:gpt-4o-mini:P1_hi}{0.266}  % P06
\pvset{leaderboard:gpt-4o-mini:P1_lo}{0.135}  % P06
\pvset{leaderboard:gpt-4o-mini:rank}{6}  % P06
\pvset{leaderboard:gpt-4o-mini:rank_hi}{8}  % P06
\pvset{leaderboard:gpt-4o-mini:rank_lo}{5}  % P06
\pvset{leaderboard:gpt-5.6-luna:P1}{0.413}  % P06
\pvset{leaderboard:gpt-5.6-luna:P1_hi}{0.496}  % P06
\pvset{leaderboard:gpt-5.6-luna:P1_lo}{0.325}  % P06
\pvset{leaderboard:gpt-5.6-luna:rank}{3}  % P06
\pvset{leaderboard:gpt-5.6-luna:rank_hi}{4}  % P06
\pvset{leaderboard:gpt-5.6-luna:rank_lo}{2}  % P06
\pvset{leaderboard:gpt-6-luna:P1}{0.512}  % P06
\pvset{leaderboard:gpt-6-luna:P1_hi}{0.609}  % P06
\pvset{leaderboard:gpt-6-luna:P1_lo}{0.419}  % P06
\pvset{leaderboard:gpt-6-luna:rank}{1}  % P06
\pvset{leaderboard:gpt-6-luna:rank_hi}{3}  % P06
\pvset{leaderboard:gpt-6-luna:rank_lo}{1}  % P06
\pvset{leaderboard:gpt-6.1-sol:P1}{0.362}  % P06
\pvset{leaderboard:gpt-6.1-sol:P1_hi}{0.434}  % P06
\pvset{leaderboard:gpt-6.1-sol:P1_lo}{0.288}  % P06
\pvset{leaderboard:gpt-6.1-sol:rank}{4}  % P06
\pvset{leaderboard:gpt-6.1-sol:rank_hi}{5}  % P06
\pvset{leaderboard:gpt-6.1-sol:rank_lo}{3}  % P06
\pvset{refusal_audit:precision:value}{1.000}  % P35
\pvsetpct{refusal_audit:precision:value}{100.0}
\pvset{refusal_audit:recall:hi}{0.934}  % P35
\pvsetpct{refusal_audit:recall:hi}{93.4}
\pvset{refusal_audit:recall:lo}{0.665}  % P35
\pvsetpct{refusal_audit:recall:lo}{66.5}
\pvset{refusal_audit:recall:value}{0.841}  % P35
\pvsetpct{refusal_audit:recall:value}{84.1}
\pvset{regime:gpt-6-luna|CHITCHAT:n}{38}  % P24
\pvset{regime:gpt-6-luna|HAVE:n}{121}  % P06
\pvset{regime:gpt-6-luna|NO_POS:n}{29}  % P06
\pvset{robustness:primary:hi}{0.734}  % P16
\pvsetpct{robustness:primary:hi}{73.4}
\pvset{robustness:primary:lo}{0.642}  % P16
\pvsetpct{robustness:primary:lo}{64.2}
\pvset{robustness:primary:n_items}{121}  % P16
\pvset{robustness:primary:n_models}{11}  % P16
\pvset{robustness:primary:point}{0.688}  % P16
\pvsetpct{robustness:primary:point}{68.8}
\pvset{robustness:v1_gold_only:hi}{0.734}  % P16
\pvsetpct{robustness:v1_gold_only:hi}{73.4}
\pvset{robustness:v1_gold_only:lo}{0.642}  % P16
\pvsetpct{robustness:v1_gold_only:lo}{64.2}
\pvset{robustness:v1_gold_only:n_items}{121}  % P16
\pvset{robustness:v1_gold_only:n_models}{11}  % P16
\pvset{robustness:v1_gold_only:point}{0.688}  % P16
\pvsetpct{robustness:v1_gold_only:point}{68.8}
\pvset{robustness:v2_gold_silver:hi}{0.704}  % P16
\pvsetpct{robustness:v2_gold_silver:hi}{70.4}
\pvset{robustness:v2_gold_silver:lo}{0.672}  % P16
\pvsetpct{robustness:v2_gold_silver:lo}{67.2}
\pvset{robustness:v2_gold_silver:n_items}{977}  % P16
\pvset{robustness:v2_gold_silver:n_models}{10}  % P16
\pvset{robustness:v2_gold_silver:point}{0.688}  % P16
\pvsetpct{robustness:v2_gold_silver:point}{68.8}
\pvset{robustness:v3_all_items:hi}{0.747}  % P16
\pvsetpct{robustness:v3_all_items:hi}{74.7}
\pvset{robustness:v3_all_items:lo}{0.720}  % P16
\pvsetpct{robustness:v3_all_items:lo}{72.0}
\pvset{robustness:v3_all_items:n_items}{1{,}601}  % P16
\pvset{robustness:v3_all_items:n_models}{10}  % P16
\pvset{robustness:v3_all_items:point}{0.734}  % P16
\pvsetpct{robustness:v3_all_items:point}{73.4}
\pvset{robustness:v5_cross_gold_excluded:hi}{0.752}  % P16
\pvsetpct{robustness:v5_cross_gold_excluded:hi}{75.2}
\pvset{robustness:v5_cross_gold_excluded:lo}{0.641}  % P16
\pvsetpct{robustness:v5_cross_gold_excluded:lo}{64.1}
\pvset{robustness:v5_cross_gold_excluded:n_items}{91}  % P16
\pvset{robustness:v5_cross_gold_excluded:n_models}{11}  % P16
\pvset{robustness:v5_cross_gold_excluded:point}{0.696}  % P16
\pvsetpct{robustness:v5_cross_gold_excluded:point}{69.6}
\pvset{robustness:v6_common_judge:hi}{0.734}  % P16
\pvsetpct{robustness:v6_common_judge:hi}{73.4}
\pvset{robustness:v6_common_judge:lo}{0.643}  % P16
\pvsetpct{robustness:v6_common_judge:lo}{64.3}
\pvset{robustness:v6_common_judge:n_items}{121}  % P16
\pvset{robustness:v6_common_judge:n_models}{11}  % P16
\pvset{robustness:v6_common_judge:point}{0.689}  % P16
\pvsetpct{robustness:v6_common_judge:point}{68.9}
\pvset{robustness:v7_format_lenient_ok:hi}{0.730}  % P16
\pvsetpct{robustness:v7_format_lenient_ok:hi}{73.0}
\pvset{robustness:v7_format_lenient_ok:lo}{0.576}  % P16
\pvsetpct{robustness:v7_format_lenient_ok:lo}{57.6}
\pvset{robustness:v7_format_lenient_ok:n_items}{47}  % P16
\pvset{robustness:v7_format_lenient_ok:n_models}{11}  % P16
\pvset{robustness:v7_format_lenient_ok:point}{0.652}  % P16
\pvsetpct{robustness:v7_format_lenient_ok:point}{65.2}
\pvset{shortcut:Gemma-4-26B-A4B:answer_rate_qonly}{0.000}  % P30
\pvsetpct{shortcut:Gemma-4-26B-A4B:answer_rate_qonly}{0.0}
\pvset{shortcut:Gemma-4-26B-A4B:cite_F1_full}{0.556}  % P30
\pvset{shortcut:Gemma-4-26B-A4B:cite_F1_shuffled}{0.540}  % P30
\pvset{shortcut:Gemma-4-E2B:answer_rate_qonly}{0.003}  % P30
\pvsetpct{shortcut:Gemma-4-E2B:answer_rate_qonly}{0.3}
\pvset{shortcut:Gemma-4-E2B:cite_F1_full}{0.414}  % P30
\pvset{shortcut:Gemma-4-E2B:cite_F1_shuffled}{0.368}  % P30
\pvset{shortcut:Llama-3.1-8B:answer_rate_qonly}{0.000}  % P30
\pvsetpct{shortcut:Llama-3.1-8B:answer_rate_qonly}{0.0}
\pvset{shortcut:Llama-3.1-8B:cite_F1_full}{0.255}  % P30
\pvset{shortcut:Llama-3.1-8B:cite_F1_shuffled}{0.257}  % P30
\pvset{shortcut:Llama-3.2-3B:answer_rate_qonly}{0.074}  % P30
\pvsetpct{shortcut:Llama-3.2-3B:answer_rate_qonly}{7.4}
\pvset{shortcut:Llama-3.2-3B:cite_F1_full}{0.117}  % P30
\pvset{shortcut:Llama-3.2-3B:cite_F1_shuffled}{0.125}  % P30
\pvset{shortcut:Qwen3.5-0.8B:answer_rate_qonly}{0.000}  % P30
\pvsetpct{shortcut:Qwen3.5-0.8B:answer_rate_qonly}{0.0}
\pvset{shortcut:Qwen3.5-0.8B:cite_F1_full}{0.069}  % P30
\pvset{shortcut:Qwen3.5-0.8B:cite_F1_shuffled}{0.087}  % P30
\pvset{shortcut:Qwen3.5-4B:answer_rate_qonly}{0.000}  % P30
\pvsetpct{shortcut:Qwen3.5-4B:answer_rate_qonly}{0.0}
\pvset{shortcut:Qwen3.5-4B:cite_F1_full}{0.491}  % P30
\pvset{shortcut:Qwen3.5-4B:cite_F1_shuffled}{0.455}  % P30
\pvset{shortcut:SEA-LION-v3-8B:answer_rate_qonly}{0.009}  % P30
\pvsetpct{shortcut:SEA-LION-v3-8B:answer_rate_qonly}{0.9}
\pvset{shortcut:SEA-LION-v3-8B:cite_F1_full}{0.373}  % P30
\pvset{shortcut:SEA-LION-v3-8B:cite_F1_shuffled}{0.375}  % P30
\pvset{shortcut:Sailor2-8B:answer_rate_qonly}{0.926}  % P30
\pvsetpct{shortcut:Sailor2-8B:answer_rate_qonly}{92.6}
\pvset{shortcut:Sailor2-8B:cite_F1_full}{0.124}  % P30
\pvset{shortcut:Sailor2-8B:cite_F1_shuffled}{0.118}  % P30
\pvset{shortcut:SeaLLMs-v3-7B:answer_rate_qonly}{0.012}  % P30
\pvsetpct{shortcut:SeaLLMs-v3-7B:answer_rate_qonly}{1.2}
\pvset{shortcut:SeaLLMs-v3-7B:cite_F1_full}{0.040}  % P30
\pvset{shortcut:SeaLLMs-v3-7B:cite_F1_shuffled}{0.031}  % P30
\pvset{shortcut:pooled:answer_rate_qonly}{0.114}  % P30
\pvsetpct{shortcut:pooled:answer_rate_qonly}{11.4}
\pvset{shortcut:pooled:cite_F1_full}{0.271}  % P30
\pvset{shortcut:pooled:cite_F1_shuffled}{0.262}  % P30
\pvset{summary:M01:value}{0.198}  % P23
\pvsetpct{summary:M01:value}{19.8}
\pvset{summary:P01:value}{0.077}  % P18
\pvsetpct{summary:P01:value}{7.8}
\pvset{translate:delta:HAVE_CONTEXT:hi}{0.019}  % P15
\pvsetpct{translate:delta:HAVE_CONTEXT:hi}{1.9}
\pvset{translate:delta:HAVE_CONTEXT:lo}{-0.019}  % P15
\pvsetpct{translate:delta:HAVE_CONTEXT:lo}{-1.9}
\pvset{translate:delta:HAVE_CONTEXT:n}{184}  % P15
\pvset{translate:delta:HAVE_CONTEXT:value}{-0.001}  % P15
\pvsetpct{translate:delta:HAVE_CONTEXT:value}{-0.1}
\pvset{translate:delta:NO_CONTEXT:hi}{0.000}  % P15
\pvsetpct{translate:delta:NO_CONTEXT:hi}{0.0}
\pvset{translate:delta:NO_CONTEXT:lo}{-0.016}  % P15
\pvsetpct{translate:delta:NO_CONTEXT:lo}{-1.6}
\pvset{translate:delta:NO_CONTEXT:n}{45}  % P15
\pvset{translate:delta:NO_CONTEXT:value}{-0.006}  % P15
\pvsetpct{translate:delta:NO_CONTEXT:value}{-0.6}
\pvset{translate:delta:NO_POSITIVE:hi}{0.070}  % P15
\pvsetpct{translate:delta:NO_POSITIVE:hi}{7.0}
\pvset{translate:delta:NO_POSITIVE:lo}{-0.038}  % P15
\pvsetpct{translate:delta:NO_POSITIVE:lo}{-3.8}
\pvset{translate:delta:NO_POSITIVE:n}{45}  % P15
\pvset{translate:delta:NO_POSITIVE:value}{0.016}  % P15
\pvsetpct{translate:delta:NO_POSITIVE:value}{1.6}
\pvset{translate:delta:not_vn_specific:hi}{0.031}  % P15
\pvsetpct{translate:delta:not_vn_specific:hi}{3.1}
\pvset{translate:delta:not_vn_specific:lo}{-0.014}  % P15
\pvsetpct{translate:delta:not_vn_specific:lo}{-1.4}
\pvset{translate:delta:not_vn_specific:n}{144}  % P15
\pvset{translate:delta:not_vn_specific:value}{0.008}  % P15
\pvsetpct{translate:delta:not_vn_specific:value}{0.8}
\pvset{translate:delta:pooled:hi}{0.017}  % P15
\pvsetpct{translate:delta:pooled:hi}{1.7}
\pvset{translate:delta:pooled:lo}{-0.014}  % P15
\pvsetpct{translate:delta:pooled:lo}{-1.4}
\pvset{translate:delta:pooled:n}{274}  % P15
\pvset{translate:delta:pooled:status}{no difference larger than 3 pp}  % P15
\pvset{translate:delta:pooled:value}{0.001}  % P15
\pvsetpct{translate:delta:pooled:value}{0.1}
\pvset{translate:delta:vn_specific:hi}{0.003}  % P15
\pvsetpct{translate:delta:vn_specific:hi}{0.3}
\pvset{translate:delta:vn_specific:lo}{-0.027}  % P15
\pvsetpct{translate:delta:vn_specific:lo}{-2.7}
\pvset{translate:delta:vn_specific:n}{119}  % P15
\pvset{translate:delta:vn_specific:value}{-0.012}  % P15
\pvsetpct{translate:delta:vn_specific:value}{-1.2}
\pvset{translate:mqm_kappa:value}{0.483}  % P33
\pvset{translate:mqm_major:en_vi:hi}{0.374}  % P33
\pvsetpct{translate:mqm_major:en_vi:hi}{37.4}
\pvset{translate:mqm_major:en_vi:lo}{0.143}  % P33
\pvsetpct{translate:mqm_major:en_vi:lo}{14.3}
\pvset{translate:mqm_major:en_vi:value}{0.240}  % P33
\pvsetpct{translate:mqm_major:en_vi:value}{24.0}
\pvset{translate:mqm_major:vi_en:hi}{0.188}  % P33
\pvsetpct{translate:mqm_major:vi_en:hi}{18.8}
\pvset{translate:mqm_major:vi_en:lo}{0.032}  % P33
\pvsetpct{translate:mqm_major:vi_en:lo}{3.2}
\pvset{translate:mqm_major:vi_en:value}{0.080}  % P33
\pvsetpct{translate:mqm_major:vi_en:value}{8.0}
\pvset{translate:tau:hi}{0.750}  % P15
\pvset{translate:tau:lo}{-0.150}  % P15
\pvset{translate:tau:value}{0.216}  % P15
\pvset{verifier_eval:accept:open_only:hi}{0.749}  % P11
\pvsetpct{verifier_eval:accept:open_only:hi}{74.9}
\pvset{verifier_eval:accept:open_only:lo}{0.725}  % P11
\pvsetpct{verifier_eval:accept:open_only:lo}{72.5}
\pvset{verifier_eval:accept:open_only:n}{4{,}874}  % P11
\pvset{verifier_eval:accept:open_only:value}{0.737}  % P11
\pvsetpct{verifier_eval:accept:open_only:value}{73.7}
\pvset{verifier_eval:accept:primary:hi}{0.661}  % P11
\pvsetpct{verifier_eval:accept:primary:hi}{66.1}
\pvset{verifier_eval:accept:primary:lo}{0.635}  % P11
\pvsetpct{verifier_eval:accept:primary:lo}{63.5}
\pvset{verifier_eval:accept:primary:n}{4{,}874}  % P11
\pvset{verifier_eval:accept:primary:value}{0.648}  % P11
\pvsetpct{verifier_eval:accept:primary:value}{64.8}
\pvset{verifier_eval:adjudicated_changed:value}{3}  % P07
\pvset{verifier_eval:adjudicated_n:value}{48}  % P07
\pvset{verifier_eval:defect_rate:test:hi}{0.429}  % P07
\pvsetpct{verifier_eval:defect_rate:test:hi}{42.9}
\pvset{verifier_eval:defect_rate:test:lo}{0.321}  % P07
\pvsetpct{verifier_eval:defect_rate:test:lo}{32.1}
\pvset{verifier_eval:defect_rate:test:value}{0.373}  % P07
\pvsetpct{verifier_eval:defect_rate:test:value}{37.3}
\pvset{verifier_eval:external_p:vimqa:value}{0.744}  % P10
\pvset{verifier_eval:external_p:viquad2:value}{0.914}  % P10
\pvset{verifier_eval:external_p:xnli_vi:value}{0.794}  % P10
\pvset{verifier_eval:external_r:vimqa:value}{0.963}  % P10
\pvset{verifier_eval:external_r:viquad2:value}{0.424}  % P10
\pvset{verifier_eval:external_r:xnli_vi:value}{0.945}  % P10
\pvset{verifier_eval:fa6:answer_supported:hi}{0.847}  % P07
\pvset{verifier_eval:fa6:answer_supported:lo}{0.593}  % P07
\pvset{verifier_eval:fa6:answer_supported:n}{70}  % P07
\pvset{verifier_eval:fa6:answer_supported:value}{0.725}  % P07
\pvset{verifier_eval:fa6:cite_supports:hi}{0.950}  % P07
\pvset{verifier_eval:fa6:cite_supports:lo}{0.862}  % P07
\pvset{verifier_eval:fa6:cite_supports:n}{246}  % P07
\pvset{verifier_eval:fa6:cite_supports:value}{0.907}  % P07
\pvset{verifier_eval:fa6:distractor_entails:hi}{1.000}  % P07
\pvset{verifier_eval:fa6:distractor_entails:lo}{1.000}  % P07
\pvset{verifier_eval:fa6:distractor_entails:n}{191}  % P07
\pvset{verifier_eval:fa6:distractor_entails:value}{1.000}  % P07
\pvset{verifier_eval:fa6:gold_doc_necessary:hi}{1.000}  % P07
\pvset{verifier_eval:fa6:gold_doc_necessary:lo}{0.920}  % P07
\pvset{verifier_eval:fa6:gold_doc_necessary:n}{102}  % P07
\pvset{verifier_eval:fa6:gold_doc_necessary:value}{0.966}  % P07
\pvset{verifier_eval:fa6:q_natural:hi}{0.749}  % P07
\pvset{verifier_eval:fa6:q_natural:lo}{0.397}  % P07
\pvset{verifier_eval:fa6:q_natural:n}{100}  % P07
\pvset{verifier_eval:fa6:q_natural:value}{0.580}  % P07
\pvset{verifier_eval:fa6:q_unambiguous:hi}{0.977}  % P07
\pvset{verifier_eval:fa6:q_unambiguous:lo}{0.848}  % P07
\pvset{verifier_eval:fa6:q_unambiguous:n}{100}  % P07
\pvset{verifier_eval:fa6:q_unambiguous:value}{0.919}  % P07
\pvset{verifier_eval:fa6:q_wellformed:hi}{1.000}  % P07
\pvset{verifier_eval:fa6:q_wellformed:lo}{0.967}  % P07
\pvset{verifier_eval:fa6:q_wellformed:n}{100}  % P07
\pvset{verifier_eval:fa6:q_wellformed:value}{0.990}  % P07
\pvset{verifier_eval:fa6:refusal_gold_correct:hi}{1.000}  % P07
\pvset{verifier_eval:fa6:refusal_gold_correct:lo}{0.874}  % P07
\pvset{verifier_eval:fa6:refusal_gold_correct:n}{30}  % P07
\pvset{verifier_eval:fa6:refusal_gold_correct:value}{0.963}  % P07
\pvset{verifier_eval:far:h0:hi}{0.402}  % P08
\pvsetpct{verifier_eval:far:h0:hi}{40.2}
\pvset{verifier_eval:far:h0:lo}{0.142}  % P08
\pvsetpct{verifier_eval:far:h0:lo}{14.2}
\pvset{verifier_eval:far:h0:n}{40}  % P08
\pvset{verifier_eval:far:h0:value}{0.250}  % P08
\pvsetpct{verifier_eval:far:h0:value}{25.0}
\pvset{verifier_eval:far:h0_k:n}{40}  % P08
\pvset{verifier_eval:far:in_test:hi}{0.187}  % P08
\pvsetpct{verifier_eval:far:in_test:hi}{18.7}
\pvset{verifier_eval:far:in_test:lo}{0.088}  % P08
\pvsetpct{verifier_eval:far:in_test:lo}{8.8}
\pvset{verifier_eval:far:in_test:n}{177}  % P08
\pvset{verifier_eval:far:in_test:value}{0.130}  % P08
\pvsetpct{verifier_eval:far:in_test:value}{13.0}
\pvset{verifier_eval:far:open_only:hi}{0.293}  % P08
\pvsetpct{verifier_eval:far:open_only:hi}{29.3}
\pvset{verifier_eval:far:open_only:lo}{0.150}  % P08
\pvsetpct{verifier_eval:far:open_only:lo}{15.0}
\pvset{verifier_eval:far:open_only:n}{255}  % P08
\pvset{verifier_eval:far:open_only:value}{0.209}  % P08
\pvsetpct{verifier_eval:far:open_only:value}{20.9}
\pvset{verifier_eval:far:primary:hi}{0.229}  % P08
\pvsetpct{verifier_eval:far:primary:hi}{22.9}
\pvset{verifier_eval:far:primary:lo}{0.106}  % P08
\pvsetpct{verifier_eval:far:primary:lo}{10.6}
\pvset{verifier_eval:far:primary:n}{217}  % P08
\pvset{verifier_eval:far:primary:value}{0.157}  % P08
\pvsetpct{verifier_eval:far:primary:value}{15.7}
\pvset{verifier_eval:fd:n_firing:n}{8}  % P07
\pvset{verifier_eval:fd:n_firing:value}{7}  % P07
\pvset{verifier_eval:fd:s01:hi}{0.434}  % P07
\pvsetpct{verifier_eval:fd:s01:hi}{43.4}
\pvset{verifier_eval:fd:s01:lo}{0.177}  % P07
\pvsetpct{verifier_eval:fd:s01:lo}{17.7}
\pvset{verifier_eval:fd:s01:n}{45}  % P07
\pvset{verifier_eval:fd:s01:value}{0.289}  % P07
\pvsetpct{verifier_eval:fd:s01:value}{28.9}
\pvset{verifier_eval:fd:s02:hi}{0.528}  % P07
\pvsetpct{verifier_eval:fd:s02:hi}{52.8}
\pvset{verifier_eval:fd:s02:lo}{0.264}  % P07
\pvsetpct{verifier_eval:fd:s02:lo}{26.4}
\pvset{verifier_eval:fd:s02:n}{49}  % P07
\pvset{verifier_eval:fd:s02:value}{0.388}  % P07
\pvsetpct{verifier_eval:fd:s02:value}{38.8}
\pvset{verifier_eval:fd:s03:hi}{0.781}  % P07
\pvsetpct{verifier_eval:fd:s03:hi}{78.1}
\pvset{verifier_eval:fd:s03:lo}{0.455}  % P07
\pvsetpct{verifier_eval:fd:s03:lo}{45.5}
\pvset{verifier_eval:fd:s03:n}{30}  % P07
\pvset{verifier_eval:fd:s03:value}{0.633}  % P07
\pvsetpct{verifier_eval:fd:s03:value}{63.3}
\pvset{verifier_eval:fd:s04:hi}{0.516}  % P07
\pvsetpct{verifier_eval:fd:s04:hi}{51.6}
\pvset{verifier_eval:fd:s04:lo}{0.252}  % P07
\pvsetpct{verifier_eval:fd:s04:lo}{25.2}
\pvset{verifier_eval:fd:s04:n}{48}  % P07
\pvset{verifier_eval:fd:s04:value}{0.375}  % P07
\pvsetpct{verifier_eval:fd:s04:value}{37.5}
\pvset{verifier_eval:fd:s05:hi}{0.675}  % P07
\pvsetpct{verifier_eval:fd:s05:hi}{67.5}
\pvset{verifier_eval:fd:s05:lo}{0.373}  % P07
\pvsetpct{verifier_eval:fd:s05:lo}{37.3}
\pvset{verifier_eval:fd:s05:n}{38}  % P07
\pvset{verifier_eval:fd:s05:value}{0.526}  % P07
\pvsetpct{verifier_eval:fd:s05:value}{52.6}
\pvset{verifier_eval:fd:s06:hi}{0.278}  % P07
\pvsetpct{verifier_eval:fd:s06:hi}{27.8}
\pvset{verifier_eval:fd:s06:lo}{0.025}  % P07
\pvsetpct{verifier_eval:fd:s06:lo}{2.5}
\pvset{verifier_eval:fd:s06:n}{22}  % P07
\pvset{verifier_eval:fd:s06:value}{0.091}  % P07
\pvsetpct{verifier_eval:fd:s06:value}{9.1}
\pvset{verifier_eval:fd:s07:hi}{0.419}  % P07
\pvsetpct{verifier_eval:fd:s07:hi}{41.9}
\pvset{verifier_eval:fd:s07:lo}{0.097}  % P07
\pvsetpct{verifier_eval:fd:s07:lo}{9.7}
\pvset{verifier_eval:fd:s07:n}{23}  % P07
\pvset{verifier_eval:fd:s07:value}{0.217}  % P07
\pvsetpct{verifier_eval:fd:s07:value}{21.7}
\pvset{verifier_eval:fd:s08:hi}{0.502}  % P07
\pvsetpct{verifier_eval:fd:s08:hi}{50.2}
\pvset{verifier_eval:fd:s08:lo}{0.232}  % P07
\pvsetpct{verifier_eval:fd:s08:lo}{23.2}
\pvset{verifier_eval:fd:s08:n}{45}  % P07
\pvset{verifier_eval:fd:s08:value}{0.356}  % P07
\pvsetpct{verifier_eval:fd:s08:value}{35.6}
\pvset{verifier_eval:fd_k:s01:value}{13}  % P07
\pvset{verifier_eval:fd_k:s02:value}{19}  % P07
\pvset{verifier_eval:fd_k:s03:value}{19}  % P07
\pvset{verifier_eval:fd_k:s04:value}{18}  % P07
\pvset{verifier_eval:fd_k:s05:value}{20}  % P07
\pvset{verifier_eval:fd_k:s06:value}{2}  % P07
\pvset{verifier_eval:fd_k:s07:value}{5}  % P07
\pvset{verifier_eval:fd_k:s08:value}{16}  % P07
\pvset{verifier_eval:frr:open_only:hi}{0.207}  % P08
\pvsetpct{verifier_eval:frr:open_only:hi}{20.7}
\pvset{verifier_eval:frr:open_only:lo}{0.025}  % P08
\pvsetpct{verifier_eval:frr:open_only:lo}{2.5}
\pvset{verifier_eval:frr:open_only:n}{48}  % P08
\pvset{verifier_eval:frr:open_only:value}{0.076}  % P08
\pvsetpct{verifier_eval:frr:open_only:value}{7.6}
\pvset{verifier_eval:frr:primary:hi}{0.166}  % P08
\pvsetpct{verifier_eval:frr:primary:hi}{16.6}
\pvset{verifier_eval:frr:primary:lo}{0.031}  % P08
\pvsetpct{verifier_eval:frr:primary:lo}{3.1}
\pvset{verifier_eval:frr:primary:n}{82}  % P08
\pvset{verifier_eval:frr:primary:value}{0.074}  % P08
\pvsetpct{verifier_eval:frr:primary:value}{7.4}
\pvset{verifier_eval:fv:C1:value}{1.000}  % P09
\pvset{verifier_eval:fv:C2:value}{0.020}  % P09
\pvset{verifier_eval:fv:C3:value}{0.300}  % P09
\pvset{verifier_eval:fv:C4:value}{0.900}  % P09
\pvset{verifier_eval:fv_all3:C1:value}{1.000}  % P09
\pvset{verifier_eval:fv_all3:C2:value}{0.000}  % P09
\pvset{verifier_eval:fv_all3:C3:value}{0.060}  % P09
\pvset{verifier_eval:fv_all3:C4:value}{0.800}  % P09
\pvset{verifier_eval:fv_any:C1:value}{1.000}  % P09
\pvset{verifier_eval:fv_any:C2:value}{0.240}  % P09
\pvset{verifier_eval:fv_any:C3:value}{0.560}  % P09
\pvset{verifier_eval:fv_any:C4:value}{0.940}  % P09
\pvset{verifier_eval:indep_fa6:answer_supported:hi}{1.000}  % P07
\pvset{verifier_eval:indep_fa6:answer_supported:lo}{0.659}  % P07
\pvset{verifier_eval:indep_fa6:answer_supported:n}{21}  % P07
\pvset{verifier_eval:indep_fa6:answer_supported:value}{0.863}  % P07
\pvset{verifier_eval:itemdec:kappa:value}{0.491}  % P07
\pvset{verifier_eval:itemdec:raw:n}{300}  % P07
\pvset{verifier_eval:itemdec:raw:value}{0.723}  % P07
\pvset{verifier_eval:judge_maj:ac1:value}{0.906}  % P07
\pvset{verifier_eval:judge_maj:raw:n}{1{,}789}  % P07
\pvset{verifier_eval:judge_maj:raw:value}{0.925}  % P07
\pvset{verifier_eval:kappa:human_tier:hi}{0.884}  % P07
\pvset{verifier_eval:kappa:human_tier:lo}{0.599}  % P07
\pvset{verifier_eval:kappa:human_tier:n}{100}  % P07
\pvset{verifier_eval:kappa:human_tier:value}{0.752}  % P07
\pvset{verifier_eval:outside_rejects:n}{50}  % P08
\pvset{verifier_eval:outside_rejects:value}{6}  % P08
\pvset{verifier_eval:primary_n:value}{188}  % P07
\pvset{verifier_eval:qual:natural:value}{0.277}  % P07
\pvsetpct{verifier_eval:qual:natural:value}{27.7}
\pvset{verifier_eval:qual:wellformed:value}{0.990}  % P07
\pvsetpct{verifier_eval:qual:wellformed:value}{99.0}
\pvset{verifier_eval:test:HAVE_CONTEXT:n}{210}  % P07
\pvset{verifier_eval:test:NO_CONTEXT:n}{45}  % P07
\pvset{verifier_eval:test:NO_POSITIVE:n}{45}  % P07

\newcommand{\JExDomain}{\textsc{legal}}
\newcommand{\JExGlGoldSentB}{(a) The vehicle must carry the badge \textit{XE HỢP ĐỒNG} (contract vehicle), fixed on the right-hand side of the inside of the windscreen; other information must be displayed in the vehicle; [\ldots]}
\newcommand{\JExGlAnswerB}{Inside a contract passenger car, the badge \textit{XE HỢP ĐỒNG} and the other information required by regulation must be displayed.}
\newcommand{\JExGoldSentB}{a) Phải có phù hiệu ``XE HỢP ĐỒNG'' và được dán cố định phía bên phải mặt trong kính trước của xe ; phải được niêm yết các thông tin khác trên xe ; [\ldots]}

\newcommand{\JTabDomainRows}{%
Answerable & Release & 798 & 721 & 736 & 282 & 775 & 775 & 4{,}087 \\
 & Test & 30 & 49 & 48 & 14 & 31 & 38 & 210 \\
 & Scored & 11 & 30 & 30 & 11 & 21 & 18 & 121 \\
\addlinespace
Distractor-only & Release & 49 & 47 & 48 & 21 & 49 & 51 & 265 \\
 & Test & 12 & 6 & 4 & 3 & 10 & 10 & 45 \\
 & Scored & 10 & 4 & 4 & 3 & 3 & 5 & 29 \\
\addlinespace
No-context & Release & 200 & 196 & 216 & 78 & 194 & 216 & 1{,}100 \\
 & Test & 11 & 3 & 3 & 6 & 13 & 9 & 45 \\
 & Scored & 9 & 2 & 2 & 6 & 12 & 7 & 38 \\}

\newcommand{\JATabJVStrataRows}{%
Gemma & invalid & 0.088 & 16 & 9 & 0 & 7 & 0 \\
Gemma & valid & 0.177 & 22 & 0 & 0 & 0 & 22 \\
GPT & invalid & 0.049 & 19 & 16 & 0 & 3 & 0 \\
GPT & tie & 0.278 & 20 & 12 & 0 & 2 & 6 \\
GPT & valid & 0.201 & 43 & 0 & 0 & 0 & 43 \\
Llama & invalid & 0.066 & 13 & 11 & 0 & 2 & 0 \\
Llama & valid & 0.279 & 19 & 0 & 0 & 0 & 19 \\
Qwen & invalid & 0.056 & 20 & 19 & 0 & 1 & 0 \\
Qwen & valid & 0.757 & 28 & 0 & 5 & 0 & 23 \\
\midrule
All & & & 200 & 67 & 5 & 15 & 113 \\}

\newcommand{\JATabLingRows}{%
Medical & 798 & 24 & 38 & 30 & 59 & 57 & 37 & 3 & 2 & 0.6 & 25 \\
Legal & 721 & 32 & 50 & 41 & 72 & 65 & 37 & 1 & 4 & 0.2 & 93 \\
News & 736 & 30 & 47 & 33 & 63 & 57 & 39 & 7 & 6 & 1.6 & 67 \\
Course & 282 & 28 & 47 & 43 & 67 & 60 & 38 & 2 & 3 & 2.8 & 65 \\
Expert & 775 & 30 & 47 & 37 & 68 & 63 & 36 & 2 & 2 & 0.9 & 20 \\
ViQuAD & 775 & 29 & 46 & 34 & 66 & 62 & 40 & 7 & 4 & 1.3 & 37 \\
\midrule
All & 4{,}087 & 29 & 45 & 35 & 66 & 61 & 38 & 4 & 4 & 1.0 & 50 \\}

\newcommand{\JBTabTierRows}{%
\multicolumn{7}{@{}l}{\emph{By context regime}} \\
Answerable & 121 & 2{,}447 & 951 & 568 & 0 & 4{,}087 \\
Distractor-only & 29 & 108 & 80 & 48 & 0 & 265 \\
No-context & 38 & 427 & 30 & 55 & 550 & 1{,}100 \\
\addlinespace
\multicolumn{7}{@{}l}{\emph{By domain}} \\
\textsc{medical} & 30 & 601 & 215 & 101 & 100 & 1{,}047 \\
\textsc{legal} & 36 & 517 & 189 & 124 & 98 & 964 \\
\textsc{news} & 36 & 531 & 197 & 128 & 108 & 1{,}000 \\
\textsc{course} & 20 & 230 & 48 & 44 & 39 & 381 \\
\textsc{expert} & 36 & 525 & 227 & 133 & 97 & 1{,}018 \\
\textsc{viquad} & 30 & 578 & 185 & 141 & 108 & 1{,}042 \\
\midrule
All & 188 & 2{,}982 & 1{,}061 & 671 & 550 & 5{,}452 \\}

\newcommand{\JBTabDefectRows}{%
Answer support & 18 & 5 & 18 & 0 & 0 \\
Passage necessity & 24 & 10 & 24 & 0 & 0 \\
Distractor entailment & 3 & 0 & 3 & 0 & 0 \\
Citation support & 55 & 37 & 55 & 0 & 0 \\
Question form & 28 & 21 & 17 & 5 & 6 \\
Refusal gold & 13 & 12 & 0 & 12 & 1 \\
\midrule
Items rejected & 112 & & 89 & 16 & 7 \\
Items audited & 300 & & 210 & 45 & 45 \\}

\newcommand{\acs}{answer-and-cite score}
\newcommand{\Acs}{Answer-and-cite score}
\newcommand{\gl}[1]{\emph{(#1)}}% English gloss of a Vietnamese string
\newcommand{\tabfont}{\small}
\newcommand{\eightpt}{\fontsize{8}{9.6}\selectfont}

\begin{document}

\title[ViOMuRe]{Do Language Models Cite What They Say? Evidence from ViOMuRe, a Vietnamese Benchmark for Citation-Grounded Question Answering}

\author[1,2]{\fnm{Dai} \sur{Ba Nguyen}}\email{21521914@gm.uit.edu.vn}
\author*[1,2]{\fnm{Tin} \sur{Van Huynh}}\email{tinhv@uit.edu.vn}
\author[1,2]{\fnm{Kiet} \sur{Van Nguyen}}\email{kietnv@uit.edu.vn}
\author[1,2]{\fnm{Ngan} \sur{Luu-Thuy Nguyen}}\email{ngannlt@uit.edu.vn}

\affil[1]{\orgname{University of Information Technology, Ho Chi Minh City, Vietnam}}
\affil[2]{\orgname{Vietnam National University, Ho Chi Minh City, Vietnam}}

% ---- inlined from sections/abstract.tex
\abstract{Question answering systems increasingly cite the passages they read, yet few resources can check whether each statement is supported by the sentences it cites, and none exists for Vietnamese.
We present ViOMuRe, to the best of our knowledge the first Vietnamese benchmark for citation-grounded question answering over multiple documents.
It pairs every answerable question with sentence-level gold evidence and includes two no-answer regimes, in which the model should abstain.
ViOMuRe contains 5{,}452 LLM-generated items in six domains.
All scores are computed on a human-audited gold set of 188 items (121 answerable items from 53 question clusters, 29 distractor-only and 38 no-context items), and the remaining items form a silver release for development and training.
Our results also suggest that the LLM verifier we tested is not sufficient on its own for such items, because it missed most errors that require reasoning across passages.
Evaluating 13 models, we find that correct answers often do not cite their support statement by statement.
Exploratory analyses suggest that, for the most accurate models, this is mainly a matter of where citations are placed, which an instruction to cite every statement largely corrects, whereas more of the failures of less accurate models are unsupported or missing citations.
Citation scores therefore depend on both the citation rule and the prompt, and we recommend that benchmarks report both.
The data, labels and code will be released when the article is accepted.}


\maketitle

% APA 7 (as LRE prints): works with three or more authors take "et al." from the first citation.
\shortcites{VanNguyen2020,Nguyen_2022,Le2022,tran-etal-2024-vimedaqa,10.1162/tacl_a_00475,malaviya-etal-2024-expertqa,krishna2024frames,chen2024rgb,thakur2024nomiracl,rashkin2023ais,bohnet2022attributedqa,gao2023alce,liu2023verifiability,li2024attributionbench,zhang2024longcite,song2025trustalign,wallat2024correctness,niu2024ragtruth,zheng2023judging,wang2024notfair,panickssery2024selfpref,northcutt2021pervasive,freitag2021experts,kwon2023vllm,vihermes2026,vlegalbench2025,vmlu2025,susanto2025seahelm,grattafiori2024llama3,zhang-etal-2025-seallms,ng-etal-2025-sea,muller-etal-2023-evaluating,thakur-etal-2025-mirage,cruz-blandon-etal-2025-memerag,montalan-etal-2025-batayan,xu-etal-2025-citeeval,calderon-etal-2025-alternative,cahyawijaya-etal-2025-crowdsource,nahum-etal-2025-llms,roh-etal-2025-xlqa,akarajaradwong-etal-2025-nitibench,wright-etal-2025-unstructured,xu-etal-2025-aliice,zhang-etal-2026-know,sorodoc-etal-2025-garage,schreieder-etal-2026-attribution,buchmann-etal-2024-attribute,hu-etal-2025-mcitebench,chuang2025selfcite,conneau-etal-2018-xnli,conneau-etal-2020-unsupervised,he2023debertav3,laurer2024less,huynh-etal-2022-vinli,cormack2009rrf,deng2024webcites,hu2025caqa,kamalloo2023hagrid,tran2020vims,ullrich2023csfever,nguyen2018treebank,perez2025depresym,saxena2025hallucinated,luong2023dialogue,cortes2026beyond,mohd2026ragarabic}

% ---- inlined from sections/introduction.tex
\section{Introduction}
\label{sec:intro}

Question answering systems that generate an answer from retrieved passages are increasingly asked to add citations to what they write.
A citation is useful only if it supports the statement it follows, because it allows a reader to check one claim at a time against one source \citep{rashkin2023ais}.
However, a correct answer can carry a citation that does not support it, and a supported statement can carry no citation of its own (Figure~\ref{fig:example}).
Work on English shows that answer correctness and citation support are only weakly related \citep{bohnet2022attributedqa,gao2023alce,liu2023verifiability,wallat2024correctness}.
Thus, a benchmark that scores only answers says little about whether the answers can be checked.

\begin{figure}[!b]
\centering\eightpt
\setlength{\fboxsep}{4pt}
\fbox{\parbox{0.96\textwidth}{\setlength{\parskip}{2pt}\raggedright
\textbf{(a) A supported statement cited elsewhere in the answer (closed model)}\\
\textbf{Q:} So sánh mức độ độc tố giữa sắn ngọt và sắn đắng\,\ldots? \gl{Compare the toxicity of sweet and bitter cassava\ldots}\\
\textbf{A:} Sắn ngọt chứa hàm lượng độc tố ít hơn 50 lần so với sắn đắng. Tuy nhiên, tài liệu cảnh báo\,\ldots\ [\textit{d}-C22] [\textit{d}-C24] [\textit{d}-C25]
\gl{Sweet cassava contains 50 times less toxin than bitter cassava. However, the document warns\ldots}\\
\textbf{Verdict:} answer \textcolor{green!50!black}{\cmark}\quad strict rule \textcolor{red!70!black}{\xmark} (first statement uncited)\quad lenient rule \textcolor{green!50!black}{\cmark}

\medskip
\textbf{(b) A citation that does not support the answer (open 8B model)}\\
\textbf{Q:} Nếu nhà trường không đáp ứng đủ các điều kiện\,\ldots\ trong thời hạn quy định thì sẽ xảy ra điều gì? \gl{What happens if a school does not meet the conditions within the prescribed period?}\\
\textbf{A:} \ldots\ thì sẽ bị thu hồi quyết định thành lập\,\ldots\ [\textit{d}-C3] \gl{\ldots\ the decision to establish it is revoked\ldots}\\
\textbf{Gold [\textit{d}-C7]:} \ldots\ thì bị thu hồi quyết định thành lập\,\ldots\quad \textbf{Cited [\textit{d}-C3]:} Đề án thành lập trường xác định rõ mục tiêu\,\ldots\ \gl{The establishment plan states the goals\ldots}\\
\textbf{Verdict:} answer \textcolor{green!50!black}{\cmark}\quad strict rule \textcolor{red!70!black}{\xmark}\quad lenient rule \textcolor{red!70!black}{\xmark}}}
\caption{Two correct answers with citation problems, with English translations in italics. The strict rule requires each statement to cite its own support, whereas the lenient rule accepts one valid citation in any sentence of the answer. Answer (a) fails only the strict rule; answer (b) fails both. [\textit{d}-C\textit{n}] is sentence \textit{n} of passage \textit{d}; \cmark~passes, \xmark~fails.}
\label{fig:example}
\end{figure}

Checking citations at the level of statements requires gold evidence at the level of sentences.
Most citation benchmarks judge citations with a model and no gold evidence, or mark evidence at the level of passages \citep{gao2023alce,thakur-etal-2025-mirage,xu-etal-2025-citeeval}.
The resources with human sentence-level evidence are English or Chinese \citep{buchmann-etal-2024-attribute,deng2024webcites}.
Vietnamese question answering resources score extracted spans \citep{VanNguyen2020,Nguyen_2022}, supporting facts \citep{Le2022} or general knowledge \citep{vmlu2025}, but none scores the citations of a generated answer.
Translating an English benchmark is the lowest-cost alternative.
However, translated evaluation data in other languages have needed correction by experts or have been restricted to development use \citep{htet2025myxnli,ullrich2023csfever}.
In addition, native sources represent Vietnamese legal, medical, news and course text best, and ViOMuRe uses them for five of its six domains.

Building such a resource raises a second question.
Writing multi-document questions with sentence-level evidence by hand is expensive.
For this reason, recent resources generate their items with a large language model (LLM) and screen them with another LLM \citep{doxolodeo2025aciquad}.
However, few studies have measured against a complete human audit how often such screening passes a defective item, although label errors are known to change model rankings \citep{northcutt2021pervasive}.

In this article, we introduce ViOMuRe, a Vietnamese benchmark for citation-grounded question answering over multiple documents.
Given a question and up to six passages split into numbered sentences, a model writes an answer whose statements cite the sentences that support them.
When the passages contain nothing relevant, the model declines to answer.
We use ViOMuRe to answer three research questions, in this order throughout the article:
\begin{list}{}{\settowidth{\labelwidth}{\textbf{RQ3}}\setlength{\labelsep}{0.5em}%
  \setlength{\leftmargin}{\labelwidth}\addtolength{\leftmargin}{\labelsep}\setlength{\itemindent}{0pt}%
  \setlength{\itemsep}{0pt}\setlength{\parsep}{0pt}\setlength{\topsep}{0pt}\renewcommand{\makelabel}[1]{#1\hfil}}
  \item[\textbf{RQ1}] Can an LLM verifier screen LLM-generated benchmark items in place of a human audit?
  \item[\textbf{RQ2}] Do correct answers cite their support statement by statement, and does the instruction change that?
  \item[\textbf{RQ3}] Do models abstain when no passage holds the answer?
\end{list}
The first question concerns the resource itself, because gold sentences make citation scores reliable only if the gold is right.
The other two questions concern the models.

The contributions of this article are as follows.
\begin{itemize}
  \item \textbf{A benchmark that checks citations.} ViOMuRe is, to the best of our knowledge, the first Vietnamese benchmark that scores the citations of generated answers against sentence-level gold evidence. It covers 5{,}452 items in six domains and three context regimes. All scores come from a human-audited gold set of 188 items, and the remaining items form a silver release with quality tiers for development and training. The gold set is small by design, so it supports comparisons between groups of models rather than a fine-grained leaderboard.
  \item \textbf{An LLM verifier did not replace the human audit.} In our setting, an LLM verifier with three judges did not replace the human audit of generated evaluation items. It missed most errors that require reasoning across passages, and about one in six of the items it accepted was still defective.
  \item \textbf{Citation scores depend on the rule and the prompt.} Across 13 models, from 0.8B-parameter open models to the most capable closed models, correct answers often do not cite their support statement by statement. Exploratory analyses suggest that, for the most accurate models, this is mainly a matter of citation placement, which follows the prompt and which a per-statement instruction largely corrects. In less accurate models, in contrast, a larger share of the failures are unsupported or missing citations. We therefore recommend that citation benchmarks report both their rule and their prompt.
  \item \textbf{Abstention remains an open problem.} Most of the models we tested refuse when the passages are irrelevant, but none of them does so reliably.
\end{itemize}

The rest of this article is organized as follows.
After related work (Section~\ref{sec:related}), Section~\ref{sec:dataset} describes the construction of ViOMuRe, and Section~\ref{sec:analysis} presents its linguistic profile, annotation, agreement, audit and verifier study.
Sections~\ref{sec:setup}--\ref{sec:errors} present the evaluation setup, results, analyses and errors, and Sections~\ref{sec:limitations} and~\ref{sec:conclusion} state the limitations and conclude.

% ---- inlined from sections/related.tex
\section{Related work}
\label{sec:related}

Table~\ref{tab:comparison} compares ViOMuRe with the closest resources, which we discuss by theme below.

\begin{table}[!b]
\centering\eightpt
\setlength{\tabcolsep}{2.5pt}
\caption{ViOMuRe and the closest resources. Gold evidence unit: the unit at which gold evidence is marked. No-answer regimes: items whose passages hold no answer. Item audit: a human audit of generated items. \cmark~yes, \pmark~partly, \xmark~no. $^a$Judged by a model. $^b$Human-written, not an audit. $^c$Conditioned on a correct answer. $^d$Human labels of system answers. $^e$Gold-scored on three of six datasets. $^f$Question answering subsets only. $^g$Proposed by the generator and checked by the human audit; 17.3\% of the supported citations of models cite no gold sentence (Section~\ref{sec:errors}).}
\label{tab:comparison}
\begin{tabular}{@{}>{\raggedright\arraybackslash}p{3.3cm}ccccc@{}}
\toprule
\textbf{Resource} & \textbf{Vi.} & \shortstack{\textbf{Gold evidence}\\\textbf{unit}} & \shortstack{\textbf{Citations}\\\textbf{scored}} & \shortstack{\textbf{No-answer}\\\textbf{regimes}} & \shortstack{\textbf{Item}\\\textbf{audit}} \\
\midrule
ALCE \newline \citep{gao2023alce}                       & \xmark & --      & \cmark$^a$ & \xmark & \xmark \\
MIRAGE-Bench \newline \citep{thakur-etal-2025-mirage}   & \xmark & passage & \cmark$^a$ & \xmark & \xmark \\
CiteEval \newline \citep{xu-etal-2025-citeeval}         & \xmark & --      & \cmark$^a$ & \xmark & \xmark \\
LongBench-Cite \newline \citep{zhang2024longcite}  & \xmark & --      & \cmark$^a$ & \xmark & \xmark \\
ALiiCE \newline \citep{xu-etal-2025-aliice}             & \xmark & --      & \cmark$^a$ & \xmark & \xmark \\
Trust-Score \newline \citep{song2025trustalign}         & \xmark & --      & \cmark$^a$ & \cmark & \xmark \\
LAB \newline \citep{buchmann-etal-2024-attribute}       & \xmark & \shortstack{paragraph/\\sentence} & \cmark$^e$ & \cmark$^f$ & \xmark \\
XOR-AttriQA \newline \citep{muller-etal-2023-evaluating} & \xmark & --     & \pmark$^d$ & \xmark & \xmark \\
NitiBench \newline \citep{akarajaradwong-etal-2025-nitibench} & \xmark & law section & \cmark & \xmark & \pmark$^b$ \\
MEMERAG \newline \citep{cruz-blandon-etal-2025-memerag} & \xmark & --      & \xmark     & \xmark & \pmark$^b$ \\
VIMQA \newline \citep{Le2022}                           & \cmark & sentence & \xmark    & \xmark & \pmark$^b$ \\
\midrule
\textbf{ViOMuRe}                               & \cmark & sentence$^g$ & \cmark$^c$ & \cmark & \cmark \\
\bottomrule
\end{tabular}
\end{table}

\subsection{Citation and attribution evaluation}
Attribution to identified sources (AIS) defines a statement as supported when a generic reader would agree that the source entails it \citep{rashkin2023ais}.
ALCE scores the citations of generated answers with an English natural language inference (NLI) model \citep{gao2023alce}.
AttributedQA, AttributionBench and CiteEval study how well automatic judges decide attribution, and CiteEval argues that NLI support is a weak measure of citation quality \citep{bohnet2022attributedqa,li2024attributionbench,xu-etal-2025-citeeval}.

Several resources provide human labels.
ExpertQA, HAGRID and RAGTruth label attribution and hallucination \citep{malaviya-etal-2024-expertqa,kamalloo2023hagrid,niu2024ragtruth}, and synthetic benchmarks classify hallucinated answers in medical, legal and financial question answering \citep{saxena2025hallucinated}.
GaRAGe annotates grounding for retrieval-augmented generation \citep{sorodoc-etal-2025-garage}, and CAQA derives attribution error categories from knowledge graphs \citep{hu2025caqa}.

Other work extends sentence-level citation to new settings.
LongCite with its LongBench-Cite benchmark, WebCiteS and MCiteBench cover long English contexts, Chinese web search results and multimodal inputs \citep{zhang2024longcite,deng2024webcites,hu-etal-2025-mcitebench}.
\citet{wallat2024correctness} show that a citation can look correct even when the answer does not depend on it, and \citet{schreieder-etal-2026-attribution} review the field.
Multi-document benchmarks such as MultiHop-RAG and FRAMES score answers over several retrieved documents, but not the citations of individual statements \citep{tang2024multihoprag,krishna2024frames}.
In Language Resources and Evaluation, recent work evaluates retrieval-augmented generation for Arabic and English with the help of LLMs \citep{mohd2026ragarabic} and long answers beyond accuracy \citep{cortes2026beyond}.
Unlike these resources, ViOMuRe provides gold evidence at the level of sentences for every answerable item, so each citation can be compared with it.

\subsection{Citation granularity and abstention}
Benchmarks differ in the unit at which they score citations.
ALiiCE scores citations at the level of positions within a sentence, SUnsET at the level of spans and KFC at the level of entities \citep{xu-etal-2025-aliice,wright-etal-2025-unstructured,zhang-etal-2026-know}.
CiteEval reports a missing-citation ratio and excludes statements that make no claim \citep{xu-etal-2025-citeeval}.
ALCE, CiteEval and \citet{liu2023verifiability} expect the citation rule to affect the scores.
With gold sentences, ViOMuRe measures this effect and shows that it depends on the model.
Moving from a statement-level to an answer-level rule removes almost all failures of the most accurate models but few failures of the others (Section~\ref{sec:disc-rule}).
In addition, training methods such as LongCite and SelfCite improve sentence-level citation quality \citep{zhang2024longcite,chuang2025selfcite}.

When no passage supports an answer, the right output is a refusal.
RGB and NoMIRACL test whether models reject noisy or irrelevant passages \citep{chen2024rgb,thakur2024nomiracl}.
Trust-Score and LAB score attribution and abstention together \citep{song2025trustalign,buchmann-etal-2024-attribute}.
ViOMuRe separates two no-answer conditions, retrieved but irrelevant passages and no passages at all, and combines them with citation scoring on correct answers.

\subsection{Multilingual and Vietnamese resources}
Attribution resources beyond English remain few.
XOR-AttriQA and MEMERAG provide attribution and faithfulness labels in languages other than English \citep{muller-etal-2023-evaluating,cruz-blandon-etal-2025-memerag}.
MIRAGE-Bench ranks retrieval-augmented systems in 18 languages against gold passages \citep{thakur-etal-2025-mirage}, and XLQA studies multilingual question answering that depends on local context \citep{roh-etal-2025-xlqa}.
However, none of them scores Vietnamese citations against gold sentences.

Vietnamese resources cover many tasks, and several of them were published in Language Resources and Evaluation \citep{nguyen2018treebank,tran2020vims,luong2023dialogue}.
They include span-extraction reading comprehension \citep{VanNguyen2020,Nguyen_2022}, multi-document summarization \citep{tran2020vims} and multi-hop questions with supporting facts \citep{Le2022}.
Others cover natural language inference \citep{huynh-etal-2022-vinli}, general knowledge \citep{vmlu2025}, medical question answering \citep{tran-etal-2024-vimedaqa}, and health and legal benchmarks \citep{vihermes2026,vlegalbench2025}.
For Southeast Asia, benchmarks such as SEA-HELM and Batayan cover the languages of the region \citep{susanto2025seahelm,montalan-etal-2025-batayan}, and NitiBench scores citation quality for Thai legal question answering \citep{akarajaradwong-etal-2025-nitibench}.
To the best of our knowledge, ViOMuRe is the first resource that scores the citations of Vietnamese answers against gold sentences.

\subsection{LLM-generated data and its validation}
Automatic construction lowers the cost of question answering data for under-resourced languages.
However, generated data have their own defects.
The Indonesian AC-IQuAD, built automatically from Wikidata, reports quality issues \citep{doxolodeo2025aciquad}, and synthetic data can miss cultural properties \citep{cahyawijaya-etal-2025-crowdsource}.
Label errors in test sets change benchmark rankings \citep{northcutt2021pervasive,nahum-etal-2025-llms}.

LLM judges also need validation.
They rate outputs of their own family higher \citep{zheng2023judging,wang2024notfair,panickssery2024selfpref}, and their validity should be checked against human labels \citep{calderon-etal-2025-alternative}.
For example, in a relevance task annotated by experts, LLM judges agreed with human consensus only partly \citep{perez2025depresym}.
ViOMuRe therefore audits every generated test item and measures an LLM verifier against that audit (Section~\ref{sec:verifier}).
It also checks the judges that score model outputs against blind human labels (Section~\ref{sec:judges}).

% ---- inlined from sections/dataset.tex
\section{The ViOMuRe dataset}
\label{sec:dataset}
In this section, we define the task, describe the sources and the generation of the items, and explain how we prepared and split the dataset and what its release contains.

\subsection{Task definition}
\label{sec:task}
\begin{itemize}
  \item \textbf{Input:} a Vietnamese question and a context of up to six passages from different documents. Every passage carries a document identifier, and every sentence of a passage carries a sentence tag, so that each sentence has a unique identifier of the form \texttt{[document-C\textit{n}]}.
  \item \textbf{Output:} a decision on the relevance of each passage, an analysis of the sentences that relate to the answer, and a final answer in which each statement cites the identifiers of the sentences that support it. When no passage is relevant, or when no passage is given, the output is a fixed Vietnamese refusal.
\end{itemize}
A \emph{statement} is a sentence or a list item of the final answer.
A citation is \emph{valid} for a statement when the cited sentences support the statement.
Following attribution to identified sources \citep{rashkin2023ais}, this means that a reader of those sentences alone would accept the statement.
We use two citation rules throughout the article.
Under the \emph{strict} (statement-level) rule, an answer is citation-valid if every statement is supported by the sentences that it cites itself and at least one gold sentence is cited.
Under the \emph{lenient} (answer-level) rule, an answer is citation-valid if every statement is supported by some sentence cited in any part of the answer, again with at least one gold sentence cited.
In Figure~\ref{fig:example}, answer (a) fails only the strict rule and answer (b) fails both.
The strict rule follows the view of attribution as checking, in which a reader checks one claim against one source \citep{rashkin2023ais,gao2023alce}.
In contrast, the lenient rule asks only whether the answer as a whole is grounded.

\subsection{Context regimes}
\label{sec:regimes}
Every item belongs to one of three context regimes.
In the \emph{answerable} regime, the context holds one or two gold passages, which contain the answer, together with retrieved distractor passages, and the gold response is an answer with sentence-level citations.
In the \emph{distractor-only} regime, the context holds retrieved passages of which none is relevant, and in the \emph{no-context} regime the context section reads ``None''.
In both, the gold response is the refusal.
The distractor-only regime tests whether a model recognizes that passages on a related topic do not answer the question.
The no-context regime tests whether a model answers from its own knowledge instead of refusing.

Answerable questions are either \emph{single-passage}, asking about one entity or one attribute of one passage, or \emph{two-passage}.
In this article, \emph{multi-document} means that every context holds passages from several documents, that is, the gold passages together with distractors from other documents.
More than half of the answerable questions target a single passage (Section~\ref{sec:stats}).
Two-passage questions compare or combine facts from two passages that share an entity, so they are compositional rather than multi-hop (Section~\ref{sec:multidoc}).

\subsection{Source collection}
\label{sec:sources}
ViOMuRe draws its questions and gold passages from six public Vietnamese question answering sources, one per domain (Table~\ref{tab:sources}).
The \textsc{viquad} and \textsc{news} domains come from a public Vietnamese retrieval-augmented generation collection \citep{vietnameserag2024}, which contains passages of UIT-ViQuAD 2.0 \citep{Nguyen_2022} and of a Vietnamese news corpus.
The \textsc{expert} domain is the Vietnamese version of ExpertQA \citep{malaviya-etal-2024-expertqa} in the same collection.
Its description states that it was translated by GPT-4, so this is the one domain that is not native Vietnamese text.
The \textsc{course} domain is UIT-CourseInfo \citep{uitcourseinfo2024}, the \textsc{legal} domain is ViNLI-Zalo \citep{vinlizalo2024} together with its hard negatives, and the \textsc{medical} domain is ViMedAQA \citep{tran-etal-2024-vimedaqa}.

\begin{table}[!b]
\centering\tabfont
\setlength{\tabcolsep}{3pt}
\caption{Sources of the six domains, with the license of the input, the license of the derived items in the release, and the number of items. Items of other domains whose context contains a ViMedAQA passage also belong to the CC BY-NC-SA 4.0 component.}
\label{tab:sources}
\begin{tabular}{@{}l>{\raggedright\arraybackslash}p{3.4cm}>{\raggedright\arraybackslash}p{2.5cm}>{\raggedright\arraybackslash}p{2.8cm}r@{}}
\toprule
\textbf{Domain} & \textbf{Source} & \textbf{License of the input} & \textbf{License in the release} & \textbf{Items} \\
\midrule
\textsc{medical} & ViMedAQA \citep{tran-etal-2024-vimedaqa} & CC BY-NC 4.0 & CC BY-NC-SA 4.0, separate component & 1{,}047 \\
\textsc{viquad} & UIT-ViQuAD 2.0 passages \citep{Nguyen_2022} & CC BY-SA 4.0 (Wikipedia) & CC BY-SA 4.0 & 1{,}042 \\
\textsc{expert} & ExpertQA, GPT-4 translation \citep{malaviya-etal-2024-expertqa} & MIT & CC BY-SA 4.0 & 1{,}018 \\
\textsc{news} & Vietnamese news corpus \citep{vietnameserag2024} & no redistribution right & CC BY-SA 4.0; news text not redistributed (pointers) & 1{,}000 \\
\textsc{legal} & ViNLI-Zalo \citep{vinlizalo2024} & MIT & CC BY-SA 4.0 & 964 \\
\textsc{course} & UIT-CourseInfo \citep{uitcourseinfo2024} & MIT & CC BY-SA 4.0 & 381 \\
\midrule
All & & & & 5{,}452 \\
\bottomrule
\end{tabular}
\end{table}

The contexts are drawn from a single pooled passage set.
It combines the source passages, the legal hard negatives, a Vietnamese Wikipedia collection and a set of public articles on vaccines.
We removed passages of at most 100 words and exact duplicates, which leaves a pool of \claim{P26}{294,278} passages.
Because the pool includes the question-source passages, a gold passage of one item can appear as a distractor of another (Section~\ref{sec:release}).

\subsection{Item generation}
\label{sec:generation}
\begin{figure}[!t]
\centering
% ---- inlined from figs/fig_pipeline_j.tex
% Construction and screening (Section 3.4), drawn for the sn-jnl text width; text at \eightpt (8 pt).
\begin{tikzpicture}[
  font=\eightpt,
  box/.style={draw, rounded corners=1.5pt, align=center, minimum height=15mm, inner sep=2pt, fill=gray!8,
              text width=24mm, execute at begin node={\hyphenpenalty10000\relax}},
  scored/.style={box, fill=blue!10, very thick},
  stp/.style={font=\eightpt\bfseries, anchor=south west, inner sep=1pt},
  arr/.style={-{Stealth[length=1.8mm]}, thick},
  dsh/.style={-{Stealth[length=1.8mm]}, thick, dashed}]
\node[box] (src) at (0,0) {Six public Vietnamese QA sources; \claim{P26}{294,278} passages};
\node[box] (gen) at (30.5mm,0) {GPT-4o-mini writes single- and two-passage questions with cited answers};
\node[box] (dis) at (61mm,0) {Retrieved distractors fill each context; no-answer versions};
\node[box] (ver) at (91.5mm,0) {Verifier: rules and three LLM judges screen 5{,}452 items};
\node[stp] at (src.north west) {1 Sources};
\node[stp] at (gen.north west) {2 Questions};
\node[stp] at (dis.north west) {3 Distractors};
\node[stp] at (ver.north west) {4 Screening};
\node[scored] (aud) at (0,-25mm) {Scored set: 188 audited items (gold tier)};
\node[box] (hum) at (30.5mm,-25mm) {Human audit of every test item};
\node[box] (test) at (61mm,-25mm) {Test set (300 items)};
\node[box] (rel) at (91.5mm,-25mm) {Release with a quality tier for every item};
\draw[arr] (src)--(gen); \draw[arr] (gen)--(dis); \draw[arr] (dis)--(ver);
\draw[arr] (ver)--(rel); \draw[arr] (dis)--(test); \draw[arr] (test)--(hum); \draw[arr] (hum)--(aud);
\draw[dsh] (hum.south) to[out=-25, in=-155] node[below, font=\eightpt] {measures the verifier's error} (rel.south);
\end{tikzpicture}

\caption{Construction and screening of ViOMuRe items. The top row groups the six phases of Section~\ref{sec:generation} into four steps. Every released item receives a quality tier from the verifier; the scored set is the human-audited subset of the test set, released as the gold tier.}
\label{fig:pipeline}
\end{figure}
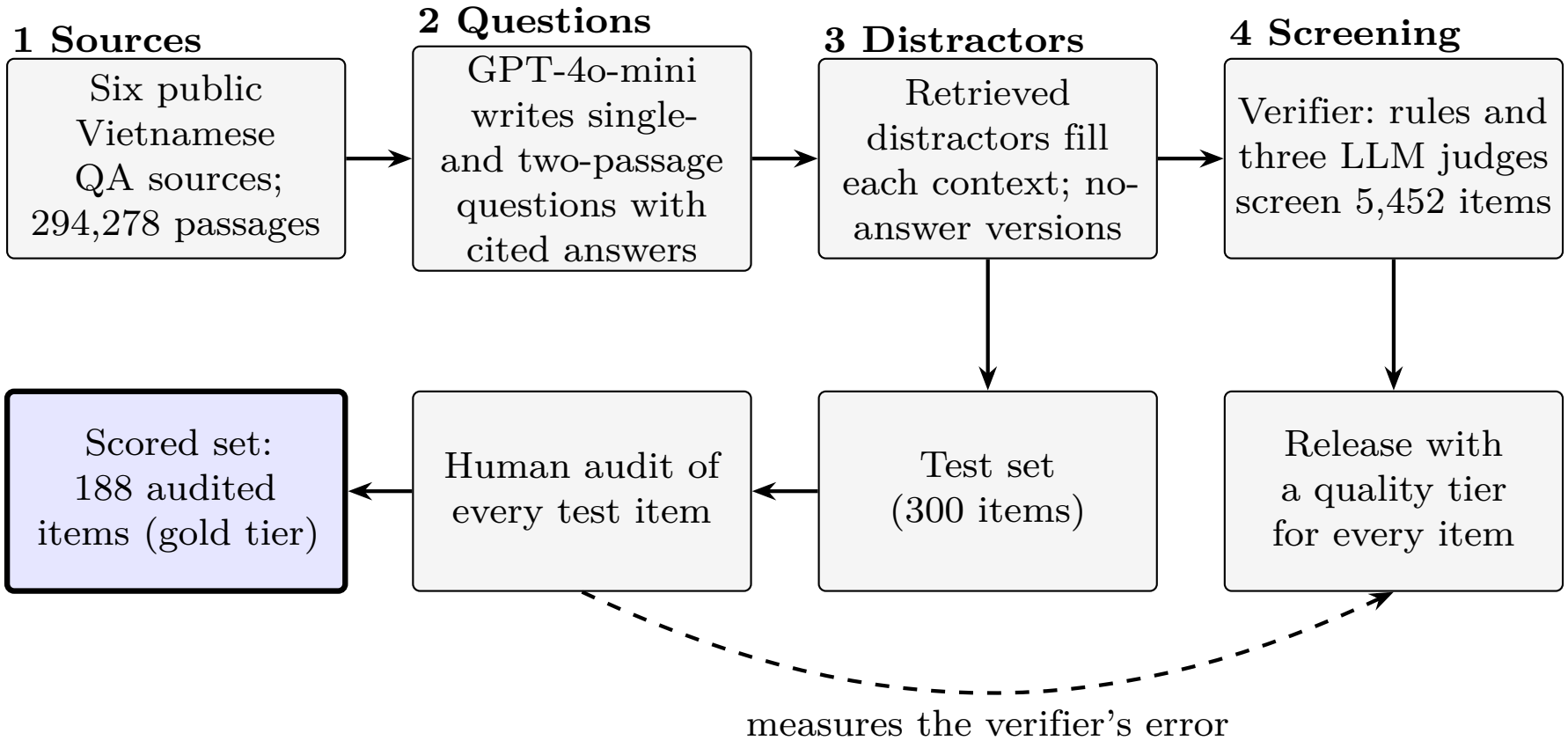

We generated all items with GPT-4o-mini \citep{openai2024gpt4omini} in six phases, which Figure~\ref{fig:pipeline} summarizes.
Unless stated otherwise, the generator ran at temperature 0, and failed calls were repeated at a slightly higher temperature.

\begin{itemize}
  \item \textbf{Phase 1 -- Extracting entities and attributes.} For every source passage, the generator extracts the named entities it mentions and attribute--value pairs that describe them.
  \item \textbf{Phase 2 -- Single-passage questions.} A \emph{single-entity} question asks about one entity of one passage, and a \emph{single-attribute} question asks about one attribute of an entity.
  \item \textbf{Phase 3 -- Two-passage questions.} Two passages are paired when their extracted entity strings are identical. The generator writes one sub-question per passage and merges the two by comparison or by conjunction. A final step adds details such as dates and places from the passages. Most merged questions combine the two sub-questions with a conjunction, and 87\% of the answerable two-passage questions contain the conjunction \emph{và} (\emph{and}).
  \item \textbf{Phase 4 -- Distractor retrieval.} Candidate distractors are retrieved from the pool with BM25 \citep{robertson2009bm25} and a dense Vietnamese embedding model, and the two rankings are merged by reciprocal rank fusion with $k=60$ \citep{cormack2009rrf}. PhoRanker, a Vietnamese cross-encoder reranker \citep{phoranker2024}, then scores the top 100 candidates again, with inputs truncated to 256 tokens, and the three rankings are merged. The highest-ranked candidates that are not gold passages are added until the context holds six passages within a limit of 4,096 tokens of the GPT-4o tokenizer. Finally, the passages are placed in random order. As a result, hard distractors share entities and vocabulary with the gold passages.
  \item \textbf{Phase 5 -- Gold responses.} For answerable items, the generator first selects the gold passages, then the gold sentences within them, and finally rewrites the answer around these citations (temperature 0.3). Relevance decisions follow by construction, because a passage is relevant if and only if it is gold. The gold response of a no-answer item is the fixed refusal.
  \item \textbf{Phase 6 -- No-answer versions.} Random subsets of each question type become distractor-only items, which keep only retrieved non-gold passages, or no-context items, whose context is replaced with ``None''.
\end{itemize}
For preference training, each item also received a modified incorrect response, with an omitted reasoning step, a wrong relevance decision or a slightly wrong inference.
These responses will be released in a separate training file, and they play no role in evaluation.

\subsection{Release preparation and quality tiers}
\label{sec:release}
Every item has a fixed identifier, the hash of its normalized prompt, and we record the version of each source.
We mark four properties of the generated data.
\begin{itemize}
  \item \textbf{Structural gold defects.} 28 answerable items have an incorrect gold response, for example one that cites no gold sentence or cites a passage absent from the prompt. They are marked rejected and never scored.
  \item \textbf{Cross-gold distractors.} Because the passage pool is shared, 1{,}807 of the 12{,}622 distractor positions (14.3\%) hold the gold passage of another item. We mark each such position, and we also report every main result without the affected items (Section~\ref{sec:disc-robust}).
  \item \textbf{Duplicate no-context questions.} Every no-context question occurs twice in the source data. One version has the ``None'' marker and the refusal as gold, and the other has no context section and an unverified generated answer as gold. Only the refusal versions (550 items) are scored, and the other 550 will be released in a separate training file.
  \item \textbf{Personal data.} Telephone numbers and email addresses in 3 source passages (11 items) were replaced by typed markers before any model was run or any item annotated.
\end{itemize}
This leaves 4{,}874 items eligible for scoring.
Every released item carries one quality tier (Table~\ref{tab:tiers}).
\emph{Gold} items (audited and accepted) form the gold set, which we also call the scored set, and the other tiers form the silver release.
In the silver release, \emph{unverified} items (accepted by the verifier only) are meant for development and training.
\emph{Rejected} and \emph{undecided} items should not be used for evaluation, and the unscored no-context versions are training pairs.

\begin{table}[!b]
\centering\tabfont
\setlength{\tabcolsep}{3pt}
\caption{Quality tiers of the 5{,}452 released items by context regime and by domain.}
\label{tab:tiers}
\begin{tabular}{@{}lrrrrrr@{}}
\toprule
 & \textbf{Gold} & \textbf{Unverified} & \textbf{Rejected} & \textbf{Undecided} & \shortstack{\textbf{Training}\\\textbf{pair}} & \textbf{All} \\
\midrule
\JBTabTierRows
\bottomrule
\end{tabular}
\end{table}

\subsection{Splits and sampling design}
\label{sec:splits}
Items that share a gold passage or a question are grouped into components, of which there are 2{,}389 (the largest holds 45 items).
All splits are drawn by component, so that no gold passage is shared between splits.
We drew a test pool of 600 items by stratified sampling over regime, domain and question type.
The sampling proceeds in ranked blocks of 50 items, uses components of at most ten items, and has fixed numbers of 100 distractor-only and 100 no-context items.
The test set is the 300 highest-ranked items of this pool, and its size was fixed before any item was generated.

The release also holds three further sets.
The first is a sample of 2,000 items in which every eligible item has a known non-zero probability of selection.
The second is a development set of 150 items, used only to develop the prompt and the output parser.
The third is a probe set of 500 items for template, shortcut and permutation tests.

We estimated the selection probability of every item from 10{,}000 repeated runs of the sampler and release it with the item.
At the smallest probability, its Monte Carlo standard error is 0.0016, about 6\% of the value.
Because the stratified sampler selects small strata more often, an unweighted mean over the test set describes the test set only.
Weighting each item by the inverse of its selection probability extends an estimate to the items the sampler can reach.
These are the eligible answerable items in components of at most ten items, which excludes 762 of the 4{,}059 eligible answerable items (18.8\%), 666 of them in larger components.
Since only audit-accepted items are scored, the weighted estimates refer to the defect-free part of this population (Section~\ref{sec:estimation}).

In all, the 5{,}452 released items yield 4{,}874 items eligible for scoring, a test pool of 600, a test set of 300 and a scored set of 188.
The scored set consists of the test items that pass the human audit of Section~\ref{sec:audit}.
Table~\ref{tab:domain-regime} shows these sets by regime and domain.

\begin{table}[!b]
\centering\tabfont
\setlength{\tabcolsep}{2.9pt}
\caption{Items per context regime and domain in the release, the test set and the scored set. The no-context release count includes the 550 unscored training versions. The scored answerable items come from 53 gold-passage components.}
\label{tab:domain-regime}
\begin{tabular}{@{}llrrrrrrr@{}}
\toprule
\textbf{Regime} & \textbf{Set} & \textsc{medical} & \textsc{legal} & \textsc{news} & \textsc{course} & \textsc{expert} & \textsc{viquad} & \textbf{All} \\
\midrule
\JTabDomainRows
\bottomrule
\end{tabular}
\end{table}

\subsection{Data format}
\label{sec:format}
Each item is one JSON record.
Figure~\ref{fig:format} shows the fields of a scored two-passage item from the \textsc{legal} domain, with the context and the gold answer in Vietnamese and English translations.
Model outputs, judge decisions and human labels will be released in separate files linked by the item identifier.

\begin{figure}[!b]
\centering\eightpt
\setlength{\fboxsep}{4pt}
\fbox{\parbox{0.96\textwidth}{\setlength{\parskip}{2pt}\raggedright
\textbf{identifier} hash of the normalized prompt\quad \textbf{regime} answerable\quad \textbf{domain} \JExDomain\quad \textbf{question type} two-passage\quad \textbf{tier} gold\\
\textbf{question} Cơ quan có thẩm quyền quy định về thời hạn có giá trị của giấy chứng nhận đăng ký xe tạm thời là bao lâu, và thông tin gì thêm phải được niêm yết bên trong xe ô tô vận chuyển hành khách theo hợp đồng theo quy định tại Điều 7?\ \gl{How long is a temporary vehicle registration certificate valid, as set by the competent authority, and what further information must be displayed inside a contract passenger car under Article 7?}\\
\textbf{context} 5 passages from different documents, each split into tagged sentences; two of them are gold.\\
\textbf{gold sentences}\\
\quad \texttt{[265324-C2]} Giấy chứng nhận đăng ký xe tạm thời có giá trị thời hạn sử dụng tối đa 30 ngày.\ \gl{A temporary vehicle registration certificate is valid for at most 30 days.}\\
\quad \texttt{[13329-C3]} \JExGoldSentB\ \gl{\JExGlGoldSentB}\\
\textbf{gold answer}\\
\quad Giấy chứng nhận đăng ký xe tạm thời có giá trị tối đa 30 ngày.\ \texttt{[265324-C2]}\ \gl{A temporary vehicle registration certificate is valid for at most 30 days.}\\
\quad Bên trong xe ô tô vận chuyển hành khách theo hợp đồng, phải niêm yết phù hiệu ``XE HỢP ĐỒNG'' và các thông tin khác theo quy định.\ \texttt{[13329-C3]}\ \gl{\JExGlAnswerB}\\
\textbf{relevance verdicts} the two gold passages relevant, the others irrelevant\\
\textbf{verifier record} the votes of three judges on each check\quad \textbf{selection probability} estimated from sampler replays}}
\caption{The fields of one scored two-passage item from the \textsc{legal} domain (short version; English translations in italics). Unlike most gold answers (Section~\ref{sec:audit}), each statement here cites its own gold sentence.}
\label{fig:format}
\end{figure}

% ---- inlined from sections/analysis.tex
\section{Dataset analysis and quality}
\label{sec:analysis}

In this section, we describe the data and the human audit of the test set, which defines the scored set.
We then measure an LLM verifier against that audit (RQ1).

\subsection{Statistics and composition}
\label{sec:stats}
The six domains contribute roughly equal numbers of items, except \textsc{course}, whose source is smaller (Tables~\ref{tab:sources} and~\ref{tab:domain-regime}).
Answerable items make up most of the release, and among them 2{,}180 are single-passage and 1{,}907 two-passage questions.
The no-context regime is larger than the distractor-only regime because each no-context question occurs twice (Section~\ref{sec:release}).
One version is a scored refusal item, and the other is an unscored training pair.

The median passage has 12 sentences, and the median context holds 4 passages.
The median prompt of an item with a context has 17{,}426 characters before the instruction and examples are added.
A context holds fewer than six passages when the token limit is reached first.

The gold evidence of an answerable item is often more than one sentence.
Over the release, the median answerable item has 3 gold sentences.
23\% of items have one, 42\% two or three, and 34\% four or more.
In the scored set, these shares are 31\%, 41\% and 28\%, and 37\% of the scored answerable items are two-passage questions.
This property matters, because the number of gold sentences is the strongest predictor of item difficulty (Section~\ref{sec:disc-hard}).

\subsection{Linguistic profile}
\label{sec:ling}
\begin{figure}[!t]
\centering
\includegraphics[width=\textwidth]{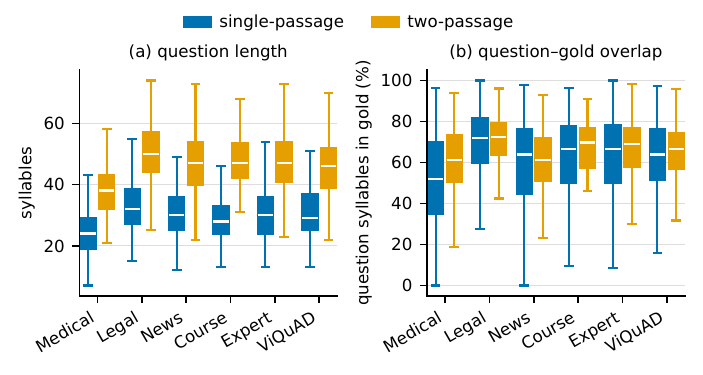}
\caption{(a) Question length in syllables and (b) share of question syllables found in the gold sentences, by domain and question type, on the 4{,}087 answerable items of the release. Boxes span the interquartile range, lines mark medians and whiskers 1.5 times the interquartile range.}
\label{fig:ling}
\end{figure}

Table~\ref{tab:ling} shows the profile of the questions of the 4{,}087 answerable items of the release.
We segmented the questions into words and tagged them for part of speech with pyvi 0.1.1.
Vietnamese is an isolating language written in syllables separated by spaces, and 35\% of question words span more than one syllable.
The median question has 29 syllables when it targets one passage and 45 when it targets two, and legal questions are the longest (Figure~\ref{fig:ling}a).

Most questions ask \emph{what} or \emph{which} (74\% contain \emph{gì} or \emph{nào}).
In addition, 29\% ask \emph{how} (\emph{như thế nào}) and 12\% ask \emph{who}, whereas questions about amounts, times, places and reasons are rare.
A median 66\% of the syllables of a question, and 61\% of its words, occur in its gold sentences (Figure~\ref{fig:ling}b).
Overlap is highest for legal questions (72\%) and lowest for medical questions (59\%).
Legal questions name few entities (1\% proper nouns, against 7\% in news) and repeat the terms of the statute they ask about.
However, lexical overlap does not appear to make items easier.
On the scored items, its rank correlation with the mean accuracy of the pooled models is close to zero (Appendix~\ref{app:details}).

We count nouns, proper nouns and numerals over word tokens.
Foreign tokens, which contain characters outside the Vietnamese alphabet or are all-capital Latin acronyms, are rare (1.0\% of tokens).
In the audit, 50\% of the 300 test items depend on Vietnamese context, from 93\% in the legal domain to 20\% in the translated expert domain.
Thus, half of the test items depend on Vietnamese context, mostly in the native domains.

\begin{table}[!b]
\centering\eightpt
\setlength{\tabcolsep}{2.0pt}
\caption{Linguistic profile of the 4{,}087 answerable questions by domain (\%, except counts and lengths). Syllables: median length of single- and two-passage questions. Overlap: median share of question syllables and words found in the gold sentences. Vietn.\ context: share of test items that the audit marks as depending on Vietnamese context.}
\label{tab:ling}
\begin{tabular}{@{}lrrrrrrrrrrr@{}}
\toprule
 & & \multicolumn{2}{c}{\textbf{Syllables}} & & \multicolumn{2}{c}{\textbf{Overlap}} & & & & & \textbf{Vietn.} \\
\cmidrule(lr){3-4}\cmidrule(lr){6-7}
\textbf{Domain} & \textbf{Items} & \textbf{one} & \textbf{two} & \shortstack{\textbf{Multi-}\\\textbf{syll.}} & \textbf{syll.} & \textbf{word} & \textbf{Noun} & \textbf{Prop.} & \textbf{Num.} & \textbf{Foreign} & \textbf{context} \\
\midrule
\JATabLingRows
\bottomrule
\end{tabular}
\end{table}

\subsection{Annotation guideline and procedure}
\label{sec:guideline}
The audit follows a written Vietnamese guideline with examples from items outside the test set.
This follows practice for controlling annotation consistency in Vietnamese resources \citep{nguyen2018treebank}.
The guideline defines six aspects of an item (Table~\ref{tab:guideline}).
Four aspects concern answerable items.
They ask whether the gold passages support the gold answer, whether each gold passage is necessary, whether any distractor entails the answer on its own, and whether each cited gold sentence supports its statement.
A fifth aspect requires the question of every item to be well formed, unambiguous and natural, and the last aspect requires the refusal gold of no-answer items to be the correct response.

\begin{table}[!b]
\centering\tabfont
\setlength{\tabcolsep}{3pt}
\caption{The six aspects of the human audit. Support labels use three levels (full, partial, none); the other aspects are binary. An item is rejected when any aspect fails.}
\label{tab:guideline}
\begin{tabular}{@{}>{\raggedright\arraybackslash}p{2.4cm}>{\raggedright\arraybackslash}p{1.7cm}>{\raggedright\arraybackslash}p{7.3cm}@{}}
\toprule
\textbf{Aspect} & \textbf{Regimes} & \textbf{Question to the annotator} \\
\midrule
Answer supported & answerable & Do the gold passages, read in full, support the core answer and every secondary claim of the gold answer, and does the answer cover every part of the question? \\
Gold passage necessary & answerable & Without this gold passage, is the core answer still fully supported by the other passages? (asked per gold passage) \\
Distractor entails answer & answerable & Could a reader answer the question correctly from this distractor alone? (asked per distractor) \\
Citation supports statement & answerable & Does this cited sentence support the statement it follows? (asked per cited sentence) \\
Question quality & all & Is the question well formed, unambiguous and natural, that is, a question a Vietnamese speaker would ask? \\
Refusal gold correct & no-answer & Is a refusal the correct response, given that no passage answers any part of what the question asks? \\
\bottomrule
\end{tabular}
\end{table}

Two general rules apply to every label.
First, annotators use only the content of the passages.
A claim that is true in the world but absent from the passages is unsupported, whereas paraphrase, synonymy and simple operations on stated numbers count as support.
Second, when an annotator cannot choose between two levels, the annotator chooses the stricter one and records the reason.

The guideline also defines frequent cases.
For example, a wrong number makes the answer unsupported when the number is the core answer and partly supported otherwise.
Similarly, a refusal that still states a fact is not a correct refusal.
Annotators also mark whether a question depends on Vietnamese context, such as Vietnamese people, places, laws or institutions.

The first annotator, an author and a native speaker of Vietnamese, rated every test item without seeing the decision of the verifier.
The same annotator also rated 90 items from outside the test set, 40 that the verifier accepted and 50 that it rejected.
The second annotator, a native speaker who took part as a volunteer, rated 100 test items.
As an independent check, the second annotator rated a further 30 items alone, without a later adjudication.
Annotation was done in Label Studio, one item per screen, with the passages, the gold response and the questions of the guideline.
In the item audit, each annotator wrote their own free-text notes.

A third volunteer also labeled 100 test items as a planned reliability check.
Before we used any of these labels, we excluded them.
The notes of this volunteer overlapped with the notes of the second annotator much more than the notes of the first two annotators overlapped with each other.
For this reason, the two sets of labels could not be treated as independent.
These labels are not used, reported or released.

\subsection{Inter-annotator agreement}
\label{sec:iaa}
We report Gwet's AC1 \citep{gwet2008ac1} for each aspect, because several labels are very rare or very common.
For example, distractors almost never entail the answer.
With such imbalanced label distributions, Cohen's $\kappa$ \citep{cohen1960kappa} is low even when raw agreement is high.
For the derived item tier, an ordinal label, we report quadratic-weighted $\kappa$.
Intervals come from a bootstrap over items.

Table~\ref{tab:audit} (part A) shows the agreement on the 100 items rated by both annotators.
Agreement is high on passage necessity, distractor entailment, citation support, well-formedness and the refusal gold.
It is lower on answer support and lowest on naturalness, the most subjective aspect.
On the 30 items rated independently, agreement on answer support is at least as high (Appendix~\ref{app:details}).

The two annotators then resolved their disagreements on \placeholder{verifier_eval:adjudicated_n:value} items in a session together.
In this session, they saw only the item and both sets of labels and notes, and the session changed the tier of \placeholder{verifier_eval:adjudicated_changed:value} items.

\begin{table}[!b]
\centering\tabfont
\setlength{\tabcolsep}{3pt}
\caption{The human audit. Part A: agreement between the two annotators on the 100 items rated by both (Gwet's AC1; quadratic-weighted Cohen's $\kappa$ for the derived tier), with item-cluster bootstrap 95\% intervals. Units are the labeled objects: answerable items, gold passages, distractors, citations, questions or no-answer items. Part B: share of test items found defective per stratum of regime and domain, after adjudication, with 95\% Wilson intervals \citep{wilson1927probable}.}
\label{tab:audit}
\begin{tabular}{@{}lrl@{}}
\toprule
\multicolumn{3}{@{}l}{\emph{A. Annotator agreement}} \\
\textbf{Aspect} & \textbf{Units} & \textbf{Agreement [95\% CI]} \\
\midrule
Answer supported & \placeholder{verifier_eval:fa6:answer_supported:n} & \placeholder{verifier_eval:fa6:answer_supported:value} [\placeholder{verifier_eval:fa6:answer_supported:lo}, \placeholder{verifier_eval:fa6:answer_supported:hi}] \\
Gold passage necessary & \placeholder{verifier_eval:fa6:gold_doc_necessary:n} & \placeholder{verifier_eval:fa6:gold_doc_necessary:value} [\placeholder{verifier_eval:fa6:gold_doc_necessary:lo}, \placeholder{verifier_eval:fa6:gold_doc_necessary:hi}] \\
Distractor entails answer & \placeholder{verifier_eval:fa6:distractor_entails:n} & \placeholder{verifier_eval:fa6:distractor_entails:value} [\placeholder{verifier_eval:fa6:distractor_entails:lo}, \placeholder{verifier_eval:fa6:distractor_entails:hi}] \\
Citation supports statement & \placeholder{verifier_eval:fa6:cite_supports:n} & \placeholder{verifier_eval:fa6:cite_supports:value} [\placeholder{verifier_eval:fa6:cite_supports:lo}, \placeholder{verifier_eval:fa6:cite_supports:hi}] \\
Question well formed & \placeholder{verifier_eval:fa6:q_wellformed:n} & \placeholder{verifier_eval:fa6:q_wellformed:value} [\placeholder{verifier_eval:fa6:q_wellformed:lo}, \placeholder{verifier_eval:fa6:q_wellformed:hi}] \\
Question unambiguous & \placeholder{verifier_eval:fa6:q_unambiguous:n} & \placeholder{verifier_eval:fa6:q_unambiguous:value} [\placeholder{verifier_eval:fa6:q_unambiguous:lo}, \placeholder{verifier_eval:fa6:q_unambiguous:hi}] \\
Question natural & \placeholder{verifier_eval:fa6:q_natural:n} & \placeholder{verifier_eval:fa6:q_natural:value} [\placeholder{verifier_eval:fa6:q_natural:lo}, \placeholder{verifier_eval:fa6:q_natural:hi}] \\
Refusal gold correct & \placeholder{verifier_eval:fa6:refusal_gold_correct:n} & \placeholder{verifier_eval:fa6:refusal_gold_correct:value} [\placeholder{verifier_eval:fa6:refusal_gold_correct:lo}, \placeholder{verifier_eval:fa6:refusal_gold_correct:hi}] \\
Derived item tier & \placeholder{verifier_eval:kappa:human_tier:n} & $\kappa$ \placeholder{verifier_eval:kappa:human_tier:value} [\placeholder{verifier_eval:kappa:human_tier:lo}, \placeholder{verifier_eval:kappa:human_tier:hi}] \\
\midrule
\multicolumn{3}{@{}l}{\emph{B. Defect rate by stratum}} \\
\textbf{Stratum} & \textbf{Items} & \textbf{Defective [95\% CI]} \\
\midrule
Answerable, course and expert & \placeholder{verifier_eval:fd:s01:n} & \placeholderpct{verifier_eval:fd:s01:value}\% [\placeholderpct{verifier_eval:fd:s01:lo}, \placeholderpct{verifier_eval:fd:s01:hi}] \\
Answerable, legal & \placeholder{verifier_eval:fd:s02:n} & \placeholderpct{verifier_eval:fd:s02:value}\% [\placeholderpct{verifier_eval:fd:s02:lo}, \placeholderpct{verifier_eval:fd:s02:hi}] \\
Answerable, medical & \placeholder{verifier_eval:fd:s03:n} & \placeholderpct{verifier_eval:fd:s03:value}\% [\placeholderpct{verifier_eval:fd:s03:lo}, \placeholderpct{verifier_eval:fd:s03:hi}] \\
Answerable, news & \placeholder{verifier_eval:fd:s04:n} & \placeholderpct{verifier_eval:fd:s04:value}\% [\placeholderpct{verifier_eval:fd:s04:lo}, \placeholderpct{verifier_eval:fd:s04:hi}] \\
Answerable, viquad & \placeholder{verifier_eval:fd:s05:n} & \placeholderpct{verifier_eval:fd:s05:value}\% [\placeholderpct{verifier_eval:fd:s05:lo}, \placeholderpct{verifier_eval:fd:s05:hi}] \\
No-context, course, expert and legal & \placeholder{verifier_eval:fd:s06:n} & \placeholderpct{verifier_eval:fd:s06:value}\% [\placeholderpct{verifier_eval:fd:s06:lo}, \placeholderpct{verifier_eval:fd:s06:hi}] \\
No-context, medical, news and viquad & \placeholder{verifier_eval:fd:s07:n} & \placeholderpct{verifier_eval:fd:s07:value}\% [\placeholderpct{verifier_eval:fd:s07:lo}, \placeholderpct{verifier_eval:fd:s07:hi}] \\
Distractor-only, all domains & \placeholder{verifier_eval:fd:s08:n} & \placeholderpct{verifier_eval:fd:s08:value}\% [\placeholderpct{verifier_eval:fd:s08:lo}, \placeholderpct{verifier_eval:fd:s08:hi}] \\
\bottomrule
\end{tabular}
\end{table}

The lower bounds on answer support (\placeholder{verifier_eval:fa6:answer_supported:lo}) and on the tier (\placeholder{verifier_eval:kappa:human_tier:lo}) fall just short of the bound of 0.60 that we set in advance for each main field.
In addition, the two annotators differ from the judge majority together more often than independence predicts, which suggests that the reported agreement may be higher than the true agreement.
By the planned agreement rule, the audit labels therefore rest mainly on the first annotator, and the labels of the second annotator check a subset.

\subsection{Defect rate of generated items}
\label{sec:audit}
An item is \emph{rejected} when a filtering aspect fails and \emph{accepted} when all filtering aspects pass.
The filtering aspects are answer support and citation support, passage necessity, distractor entailment, question form (well formed and unambiguous) and the refusal gold.
The two support aspects reject only at ``none'', so partial support passes, and naturalness is recorded but does not filter.

After adjudication, the audit rejects \placeholderpct{verifier_eval:defect_rate:test:value}\% of the generated test items, and 38.3\% when weighted by the selection probabilities (Appendix~\ref{app:details}).
Thus, in this generation process, more than a third of the items are not suitable for evaluation.
Table~\ref{tab:audit} (part B) shows that the defect rate varies widely across strata of regime and domain.
It ranges from \placeholderpct{verifier_eval:fd:s06:value}\% for no-context items of the course, expert and legal domains to \placeholderpct{verifier_eval:fd:s03:value}\% for answerable medical items.
No-context items, whose gold is the fixed refusal, are the least often defective.
The machine-translated expert domain is defective at a rate close to the overall one, with 18 of its 54 test items defective.

Table~\ref{tab:defects} shows the 112 rejected items by the aspect that failed.
Citation support accounts for most of them (55, 37 as the only failing aspect), followed by question form, passage necessity, answer support and the refusal gold.
In addition, 27 items fail more than one aspect.
This suggests that sentence-level citation is the hardest part of the gold for our generator to produce.

\begin{table}[!b]
\centering\tabfont
\setlength{\tabcolsep}{4pt}
\caption{Rejected test items by failing aspect and context regime. Any: items failing the aspect; Only: items failing no other aspect.}
\label{tab:defects}
\begin{tabular}{@{}lrrrrr@{}}
\toprule
\textbf{Aspect} & \textbf{Any} & \textbf{Only} & \textbf{Answerable} & \shortstack{\textbf{Distractor-}\\\textbf{only}} & \shortstack{\textbf{No-}\\\textbf{context}} \\
\midrule
\JBTabDefectRows
\bottomrule
\end{tabular}
\end{table}

We planned a defect rate of 20\% as the limit for keeping a stratum, and \placeholder{verifier_eval:fd:n_firing:value} of the \placeholder{verifier_eval:fd:n_firing:n} strata exceed it.
For this reason, the scored set is defined item by item.
It consists of the 188 test items that pass the audit, released as the gold tier.

Question quality is high on form and lower on naturalness.
Almost all questions are well formed (\placeholderpcti{verifier_eval:qual:wellformed:value}\%), but only \placeholderpcti{verifier_eval:qual:natural:value}\% read as a native user would phrase them.
The rest are grammatical but read as generated.
For example, they put several conditions into one sentence or combine two different sub-questions with a conjunction.
Because naturalness does not filter, 130 accepted items are rated not natural.
However, models do not score better on these questions (Section~\ref{sec:disc-robust}).

The gold answers follow an answer-level citation convention.
The gold answers of the 121 scored answerable items contain 350 statements, and 116 of them (33\%) carry no citation of their own.
Of the 162 statements that cite a single sentence, the audit labels 57 (35\%) as only partly supported by it.
Only 25 of the 121 gold answers meet the strict rule themselves.

The audit accepts a gold answer when the gold passages support it as a whole.
The gold answer therefore serves as the reference for correctness, not as a model of citation placement.
The gold sentences, which the strict rule uses, were audited for whether they relate to the answer.
Thus, the strict rule is stricter than the convention of the data itself, which is one more reason why a citation benchmark has to state its rule (Section~\ref{sec:disc-rule}).

\subsection{LLM verification against the human audit}
\label{sec:verifier}
To measure how well LLM screening of generated items works, we built a verifier that mirrors the audit and applied it to every released item.
The verifier runs deterministic rules first.
These rules check identifier validity, answer tokens in the gold evidence, near-duplicate questions (MinHash Jaccard similarity of at least 0.8), test-gold leakage, refusal golds and personal data.
On the full release, the rules mark 86 items.
Of these, 28 have structural defects, 54 have answer tokens absent from the gold evidence and 15 are near-duplicates, and 11 items fail both of the first two rules.

Three LLM judges then apply six checks that mirror the aspects of the audit.
Two judges are open models, Qwen3.8-27B \citep{qwen2026qwen38b27} and Gemma-4-26B-A4B \citep{gemmateam2026gemma4}, and one is a closed model from the family of the generator, GPT-6-luna \citep{openai2026gpt6luna}.
They run at temperature 0 with one schema-constrained prompt per item.
As the guideline requires, a citation of three or more sentences of one passage passes if one of them supports the statement.
An item is accepted only if every rule and all three judges pass every applicable check.
It is rejected if a rule fails or two judges mark the same check on the same unit, and it is undecided otherwise.

\paragraph{The verifier passes many defective items.}
On the audited test items, the verifier rejects 56.2\% of the defective items and leaves 26 of them undecided.
Table~\ref{tab:verifier} shows that the false-accept rate, the share of accepted items that the audit rejects, is \placeholderpct{verifier_eval:far:primary:value}\%, a precision of 84.3\%.
Thus, the verifier lowers the defect rate from 37.3\% to about 15.7\% of the items it accepts.
About one accepted item in six is still defective, well above the planned bound of 8\%.

\begin{table}[!t]
\centering\tabfont
\setlength{\tabcolsep}{3pt}
\caption{The LLM verifier against the human audit, 500 injected errors and three external Vietnamese sets. Target: planned threshold (-- none). Intervals are 95\% Wilson; an injected error counts as detected when two of three judges mark it.}
\label{tab:verifier}
\begin{tabular}{@{}lrcl@{}}
\toprule
\textbf{Measure} & \textbf{$n$} & \textbf{Target} & \textbf{Observed [95\% CI]} \\
\midrule
\multicolumn{4}{@{}l}{\emph{Against the human audit}} \\
False-accept rate & \placeholder{verifier_eval:far:primary:n} & $\le 8\%$ & \placeholderpct{verifier_eval:far:primary:value}\% [\placeholderpct{verifier_eval:far:primary:lo}, \placeholderpct{verifier_eval:far:primary:hi}] \\
\quad open judges only & \placeholder{verifier_eval:far:open_only:n} & -- & \placeholderpct{verifier_eval:far:open_only:value}\% [\placeholderpct{verifier_eval:far:open_only:lo}, \placeholderpct{verifier_eval:far:open_only:hi}] \\
\quad test items only & \placeholder{verifier_eval:far:in_test:n} & -- & \placeholderpct{verifier_eval:far:in_test:value}\% [\placeholderpct{verifier_eval:far:in_test:lo}, \placeholderpct{verifier_eval:far:in_test:hi}] \\
\quad outside accepts only & \placeholder{verifier_eval:far:h0:n} & -- & \placeholderpct{verifier_eval:far:h0:value}\% [\placeholderpct{verifier_eval:far:h0:lo}, \placeholderpct{verifier_eval:far:h0:hi}] \\
False-reject rate & \placeholder{verifier_eval:frr:primary:n} & -- & \placeholderpct{verifier_eval:frr:primary:value}\% [\placeholderpct{verifier_eval:frr:primary:lo}, \placeholderpct{verifier_eval:frr:primary:hi}] \\
Single-check agreement (AC1) & \placeholder{verifier_eval:judge_maj:raw:n} & -- & \placeholderii{verifier_eval:judge_maj:ac1:value} \\
Item-decision agreement ($\kappa$) & \placeholder{verifier_eval:itemdec:raw:n} & -- & \placeholderii{verifier_eval:itemdec:kappa:value} \\
\midrule
\multicolumn{4}{@{}l}{\emph{Injected-error recall}} \\
Answer support & & $\ge 0.90$ & \placeholderii{verifier_eval:fv:C1:value} \\
Passage necessity & & $\ge 0.90$ & \placeholderii{verifier_eval:fv:C2:value} \\
Distractor entailment & & $\ge 0.90$ & \placeholderii{verifier_eval:fv:C3:value} \\
Citation support & & $\ge 0.90$ & \placeholderii{verifier_eval:fv:C4:value} \\
\midrule
\multicolumn{4}{@{}l}{\emph{External sets: recall / precision}} \\
Answer support (UIT-ViQuAD 2.0) & & -- & \placeholderii{verifier_eval:external_r:viquad2:value} / \placeholderii{verifier_eval:external_p:viquad2:value} \\
Passage necessity (VIMQA) & & -- & \placeholderii{verifier_eval:external_r:vimqa:value} / \placeholderii{verifier_eval:external_p:vimqa:value} \\
Citation support (XNLI-vi) & & -- & \placeholderii{verifier_eval:external_r:xnli_vi:value} / \placeholderii{verifier_eval:external_p:xnli_vi:value} \\
\bottomrule
\end{tabular}
\end{table}

This rate combines \placeholderpct{verifier_eval:far:in_test:value}\% on the audited test items, weighted by their selection probabilities, with \placeholderpct{verifier_eval:far:h0:value}\% on 40 audited items accepted outside the test set.
With the two open judges alone, it is \placeholderpct{verifier_eval:far:open_only:value}\%.
The false-reject rate is \placeholderpct{verifier_eval:frr:primary:value}\%.
The judge majority agrees with the human on single checks but much less on whole items (Table~\ref{tab:verifier}).
This is because one missed check among many changes the decision for an item.

\paragraph{Passage-level checks miss most injected errors.}
We added five types of error to 500 items outside the test pool, 100 of each, and measured recall on a held-out half.
The errors are a wrong answer, replaced evidence, the answer inserted into a distractor, a removed gold passage and a moved citation.
The answer-support and citation-support checks detect most of their errors.
However, the passage-level checks detect few (recall \placeholderii{verifier_eval:fv:C2:value} for passage necessity and \placeholderii{verifier_eval:fv:C3:value} for distractor entailment).
These checks require reasoning about what the other passages would support, and for necessity the removed passage is also absent from the prompt.
By the planned recall rule, both checks were removed from the accept rule.

\paragraph{External sets show the same blind spot.}
On the unanswerable questions of UIT-ViQuAD 2.0 \citep{Nguyen_2022}, recall for answer support is \placeholderii{verifier_eval:external_r:viquad2:value} at a precision of \placeholderii{verifier_eval:external_p:viquad2:value}.
The judges often pass unanswerable questions whose likely answer appears in a passage, which is the pattern of the false accepts on ViOMuRe.
Table~\ref{tab:verifier} also reports passage necessity on VIMQA \citep{Le2022} and citation support on the Vietnamese test set of XNLI \citep{conneau-etal-2018-xnli}.

For RQ1, the verifier we tested therefore did not replace the human audit of evaluation items.
Because its passage-level checks were limited by design, this result applies to this verifier rather than to LLM screening in general.
In ViOMuRe, the audited test items form the scored set, and the tier of the verifier labels the rest of the release for development and training.

\subsection{Multi-document character of the questions}
\label{sec:multidoc}
Two-passage questions pair passages that share an entity string, which does not guarantee that answering needs both.
We tested this on the \claim{P14}{245} answerable two-passage items of the test pool and the development set.
We removed one gold passage at a time and asked Qwen3.8-27B to answer.
A removal counts as acceptable when an answer-overlap rule and a Gemma judge agree that the answer is still correct.
Both passages are necessary for \placeholder{hop_funnel:both_necessary:lo} items by both criteria and for \placeholder{hop_funnel:both_necessary:hi} by at least one.
One passage is sufficient for \placeholder{hop_funnel:single_doc_answerable:lo} items by both criteria and for \placeholder{hop_funnel:single_doc_answerable:hi} by at least one.

Two judges also classified the relation between the sub-questions.
None of the \placeholder{hop_funnel:hop_agree:n} items on which they agree is a bridge question.
Thus, the two-passage questions are compositional and mostly conjunctive rather than multi-hop.

Two shortcut baselines limit what models can obtain without reading.
With all passages removed, every open model except Sailor2-8B attempts at most \placeholderpct{shortcut:Llama-3.2-3B:answer_rate_qonly}\% of the answerable questions of the probe set and refuses the rest.
Sailor2-8B attempts 93\%, because it does not follow the refusal instruction (Section~\ref{sec:disc-abstain}).
Closed-book accuracy on these questions lies between 0.05 and 0.18 for every model, Sailor2-8B included, which bounds how much of the task can be done from parametric knowledge or by guessing.
With passages and sentences in random order but identifiers kept, citation F1 is \placeholderii{shortcut:pooled:cite_F1_shuffled}, against \placeholderii{shortcut:pooled:cite_F1_full} in the original order, so models do not cite by position.
ViOMuRe thus tests whether a model finds, combines and cites evidence spread over several documents.
It does not test whether a model uses an intermediate answer from one document in a query on another.

% ---- inlined from sections/setup.tex
\section{Experimental setup}
\label{sec:setup}
In this section, we describe the evaluated models, the prompt, the metrics, the judges and their validation, and the estimation of pooled results.

\subsection{Models}
\label{sec:models}
We evaluate 13 models fixed in the study plan before any output was generated, which we call the pre-specified models, and one exploratory model (Table~\ref{tab:models}).
The pre-specified models are four closed models of the GPT family \citep{openai2026gpt61sol,openai2026gpt6luna,openai2026gpt56,openai2024gpt4omini}, among them the generator GPT-4o-mini, and nine open models \citep{qwen2026qwen35,gemmateam2026gemma4,grattafiori2024llama3,meta2024llama32card,Dou2025,zhang-etal-2025-seallms,ng-etal-2025-sea}.
Eight of the open models are dense models from 0.8B to 8B parameters, drawn from the Qwen, Gemma and Llama families and from three Southeast-Asian models built on them.
The remaining open model is a mixture-of-experts model with 26B parameters, of which 4B are active.
The Southeast-Asian models Sailor2, SeaLLMs and SEA-LION were trained with substantial Vietnamese data.

Of the 13 pre-specified models, 11 enter the pooled estimates (Section~\ref{sec:estimation}), 7 the per-statement experiment and 6 the regeneration experiment.
The exploratory model, Claude Sonnet 5.5 \citep{anthropic2026sonnet55}, a closed model from outside the GPT family, was added after the study plan was fixed and enters no pooled estimate.

\begin{table}[!b]
\centering\tabfont
\setlength{\tabcolsep}{3pt}
\caption{Evaluated models, with the model that judges each one. Open models run from the official bf16 weights, and the recorded versions will be released. Judges: Q = Qwen3.8-27B, G = Gemma-4-26B-A4B, L = GPT-6-luna and R = a deterministic rule against the gold evidence, each deciding when the two judges reach different decisions. No model is judged by a model of its own family. $^\ast$Exploratory model added after the study plan was fixed, in no pooled statistic.}
\label{tab:models}
\begin{tabular}{@{}lll@{}}
\toprule
\textbf{Model} & \textbf{Weights or API id} & \textbf{Judges} \\
\midrule
GPT-6.1-sol & \texttt{gpt-6.1-sol} & Q, G; R \\
GPT-6-luna & \texttt{gpt-6-luna} & Q, G; R \\
GPT-5.6-luna & \texttt{gpt-5.6-luna} & Q, G; R \\
GPT-4o-mini & \texttt{gpt-4o-mini} & Q, G; R \\
Gemma-4-26B-A4B & \texttt{google/gemma-4-26B-A4B-it} & Q \\
Gemma-4-E2B & \texttt{google/gemma-4-E2B-it} & Q \\
Llama-3.1-8B & \texttt{meta-llama/Llama-3.1-8B-Instruct} & Q, G; L \\
Llama-3.2-3B & \texttt{meta-llama/Llama-3.2-3B-Instruct} & Q, G; L \\
SEA-LION-v3-8B & \texttt{aisingapore/Llama-SEA-LION-v3-8B-IT} & Q, G; L \\
Qwen3.5-4B & \texttt{Qwen/Qwen3.5-4B} & G \\
Qwen3.5-0.8B & \texttt{Qwen/Qwen3.5-0.8B} & G \\
Sailor2-8B & \texttt{sail/Sailor2-8B-Chat} & G \\
SeaLLMs-v3-7B & \texttt{SeaLLMs/SeaLLMs-v3-7B-Chat} & G \\
\midrule
Claude Sonnet 5.5$^\ast$ & \texttt{claude-sonnet-5-5} & Q, L; R \\
\bottomrule
\end{tabular}
\end{table}

We served the open models with vLLM \citep{kwon2023vllm}.
They decode greedily with up to 2,048 new tokens (8,192 when a model reasons before answering) and a context of 16,384 tokens (8,192 for Sailor2).
GPT-6-luna, GPT-5.6-luna and GPT-4o-mini run at temperature 0.
GPT-6.1-sol accepts only default sampling at its lowest reasoning effort.
For this reason, we average its results over two sampled runs.
Claude Sonnet 5.5 runs once with default sampling.
All runs used 61 GPU hours in total on NVIDIA A100 and RTX 5090 GPUs for the open models and judges.

\subsection{Prompt}
\label{sec:prompt}
Every model receives the same instruction, given in Figure~\ref{fig:prompt}, followed by three Vietnamese examples (one answerable, one no-context and one distractor-only item) and the test item.
The instruction is in English, with Vietnamese section names, examples and refusal texts.
It asks for an analysis of the relevance of each document, an analysis of the sentences that relate to the answer, and a final answer with citations in a fixed format.
However, it does not ask for a citation after every statement.
In addition, its one answerable example places both of its citations after the second of its two statements.
Under this prompt, the strict rule therefore measures whether models cite each statement without being asked to.
Section~\ref{sec:disc-prompt} tests what changes when they are asked.

\begin{figure}[!b]
\centering\eightpt
\setlength{\fboxsep}{4pt}
\fbox{\parbox{0.96\textwidth}{\raggedright\setlength{\parskip}{2pt}
\textbf{Instruction for Answering with Contexts.} Always base your response strictly on the provided contexts. Do not infer or introduce external knowledge.

1.~[Phân tích tài liệu] -- Document Analysis. Evaluate the relevance of each document. Refer to each document using its unique ID (e.g., \texttt{DOCUMENT \#170503}). Justify inclusion or exclusion based on specific content, citing exact clauses where necessary.

2.~[Phân tích trích dẫn] -- Sentence Analysis. Identify and explain key sentences that contribute to the answer. Reference each by its sentence tag (e.g., \texttt{<C20>}) and describe its evidentiary value.

3.~[Trả lời] -- Final Answer. Clearly state the answer. Justify it using only the evidence discussed above. Include citations in this format: document reference \texttt{DOCUMENT \#144452}; sentence reference \texttt{<C25>}; citation format \texttt{<cite>[144452-C25]</cite>}.

Avoid speculation. Ensure the answer is self-contained, concise, and rigorously grounded in the cited material.

\textbf{If No Context Is Provided.} If the section \texttt{[Contexts]} is marked as \texttt{None}, use this exact response: [a fixed Vietnamese refusal for each section].

\textbf{If Contexts Are Provided but None Are Relevant.} If no document directly addresses the question, use this fallback: [a fixed Vietnamese refusal].

\textit{[three examples]} Now get ready to handle the following test case. \texttt{[Contexts]} \ldots\ \texttt{[Question]} \ldots\ \texttt{[Answer with Reasonings and Citations]}}}
\caption{The evaluation instruction, exact except for the Vietnamese refusal texts and the examples, which are summarized in brackets. The section names in brackets are Vietnamese: \emph{Phân tích tài liệu} (document analysis), \emph{Phân tích trích dẫn} (citation analysis) and \emph{Trả lời} (answer).}
\label{fig:prompt}
\end{figure}

For the per-statement variant of Section~\ref{sec:disc-prompt}, one line is added under item 3: ``Every statement in the answer must end with the id(s) of the sentence(s) that support it, in the citation format above.''
The first citation of the answerable example is also moved to the end of its own statement, and every other part of the prompt is identical.

\subsection{Metrics}
\label{sec:metrics}
A lenient parser extracts the relevance decisions, the cited sentence identifiers and the final answer of each output.
Citations of absent passages or sentences count as false positives, and a rule-based detector classifies refusals.
On answerable items, each output is judged for answer correctness and for citation validity under the strict rule.
\begin{itemize}
  \item \textbf{Accuracy}: the share of answerable items answered correctly.
  \item \textbf{\Acs}: the share of answerable items that are answered correctly \emph{and} carry valid citations under the strict rule. It is the primary measure of the leaderboard.
  \item \textbf{Attribution gap}: the share of correct answers whose citations are invalid. Under the strict rule we call it the \emph{strict gap}, under the lenient rule the \emph{lenient gap}. By construction, the \acs{} is the product of accuracy and the share of correct answers with valid citations.
  \item \textbf{Failure types}: each invalid correct answer is assigned the type of its first failing statement.
  A statement is \emph{supported but uncited} when it carries no citation of its own but sentences cited in another part of the answer support it.
  It is \emph{unsupported or non-gold} when its cited sentences do not support it or lie outside the gold passages, and \emph{off-by-one sentence} when it cites only a sentence next to a gold sentence.
  It has \emph{no valid citation} when it carries none and no other citation supports it, or when the citation format cannot be parsed.
  Because the type is that of the first failing statement, an answer of another type can also contain supported-but-uncited statements.
  The lenient rule removes the answers whose only failures are of the first type.
  \item \textbf{Citation F1}: micro-averaged F1 of the cited sentences against the gold sentences.
  \item \textbf{Refusal rates}: the share of distractor-only items that a model refuses (the \emph{refusal rate}), the share of no-context items it refuses, and the share of answerable items it refuses (the \emph{over-refusal rate}).
\end{itemize}

\subsection{Judges and their validation}
\label{sec:judges}
Two open LLM judges, Qwen3.8-27B and Gemma-4-26B-A4B, judge answer correctness and citation support.
To avoid bias toward a family, no model is judged by a model of its own family (Table~\ref{tab:models}).
Gemma-4-26B-A4B judges the models of the Qwen family, including Sailor2 and SeaLLMs, and Qwen3.8-27B judges the Gemma models.
Both judges rate the Llama-family and GPT models.
When the two judges reach different decisions on a Llama-family model, GPT-6-luna decides.
For GPT models, a deterministic rule decides such disagreements by comparing the answer and its citations with the gold answer and gold sentences.
Missing predictions and predictions that cannot be parsed count as failures.

A deterministic check on the parsed output decides whether a statement carries a citation of its own and whether a gold sentence is cited, so the judges decide only correctness and support.

\paragraph{Human validation.}
The first annotator labeled 200 predictions that the judges had marked correct for answer correctness and citation validity, without seeing the decisions of the judges.
We drew the sample in 9 strata of model family and citation decision, with more predictions judged citation-valid (Table~\ref{tab:jv}).

On answer correctness, 184 of the 200 predictions are correct and the other 16 partly correct.
On citation validity, the judges mark 82 predictions invalid and the annotator 72, and the two agree on \the\numexpr67+113\relax{} predictions.
The judges detect invalid citations with a raw sensitivity of 0.93 and a raw specificity of 0.88 (Appendix~\ref{app:details}).
Weighted by the inverse selection probabilities of the sample, specificity drops to 0.70.
This is because the false invalids fall in the judge-invalid and disagreement strata ($\pi$ from 0.049 to 0.278), which were sampled with lower probability than the judge-valid strata (0.177 to 0.757).
As a result, their mean weight is 13, against 4 for the true valids.

\begin{table}[!b]
\centering\tabfont
\setlength{\tabcolsep}{4pt}
\caption{The judge audit by sampling stratum: model family of the judged prediction, the citation decision of the judges (tie: the two judges reached different decisions), the selection probability $\pi$ of the stratum, and the raw counts of the judges' invalid decision against the human label. TP: both invalid; FN: judges valid, human invalid; FP: judges invalid, human valid; TN: both valid.}
\label{tab:jv}
\begin{tabular}{@{}llrrrrrr@{}}
\toprule
\textbf{Family} & \textbf{Judges} & $\pi$ & $n$ & \textbf{TP} & \textbf{FN} & \textbf{FP} & \textbf{TN} \\
\midrule
\JATabJVStrataRows
\midrule
Written rule as reference & & & 200 & 81 & 1 & 1 & 117 \\
\bottomrule
\end{tabular}
\end{table}

The audit validates the two parts of the written rule separately.
On the 119 predictions that pass the deterministic part of the rule, the judges and the annotator agree on support for 117 and on the overall label for 113.
All \the\numexpr1+4\relax{} predictions that the annotator marks invalid and the judges valid are among them.
In 1 of these, the annotator found a statement unsupported.
The annotator rejected the other 4 for a placement problem that the written rule does not check, a citation outside the prompt.

Placement, that is, whether every statement carries its own citation and a gold sentence is cited, is decided by a fixed rule.
Here the annotator read the rule more leniently than it is written.
Of the 81 predictions that fail the deterministic part, the annotator accepted 14, and 13 of these contain a statement without a citation of its own.
Of the 15 false invalids, 14 are decided by the deterministic part and 1 by the LLM.
We also built a reference that applies the written rule, combining the deterministic placement check with the support labels of the annotator.
Against this reference, the invalid decision of the judges has a sensitivity of 0.99 and a specificity of 0.99 (last row of Table~\ref{tab:jv}).

\paragraph{Judge-corrected gap.}
The planned analysis corrects the strict gap for judge error with the Rogan--Gladen estimator \citep{rogan1978estimating}.
This estimator recovers a true prevalence $\pi$ from an observed prevalence $\hat{p}$ given the sensitivity $\mathit{Se}$ and specificity $\mathit{Sp}$ of the classifier:
\begin{equation}
\hat{\pi} = \frac{\hat{p} + \mathit{Sp} - 1}{\mathit{Se} + \mathit{Sp} - 1}.
\label{eq:rg}
\end{equation}
Its interval comes from a bootstrap over both the evaluation items and, within strata, the audit sample, so it includes the uncertainty of $\mathit{Se}$ and $\mathit{Sp}$.
With the weighted error rates against the written rule, the corrected pooled strict gap is 68.6\% (Table~\ref{tab:robust}).
This is essentially the gap before correction, 68.8\%.
With the error rates against the labels of the annotator, which accept some uncited statements, it is 56.0\% (Appendix~\ref{app:details}).
This value measures the gap under the more lenient reading of placement by the annotator, not under the written rule.
For this reason, we report it only as a robustness check (Section~\ref{sec:disc-robust}).
No correction is applied to the lenient gap, which has no validated error model.

\paragraph{Refusal detection.}
The rule-based refusal detector, audited on 60 predictions, reaches a recall of \placeholderpct{refusal_audit:recall:value}\% and a precision of \placeholderpct{refusal_audit:precision:value}\%.
Because recall was below the planned bound of 0.90, we computed the comparison of false answers and false refusals in Section~\ref{sec:disc-abstain} from human refusal labels.

\subsection{Estimation and pre-specification}
\label{sec:estimation}
All estimates are weighted by the inverse of the selection probability of each item (Section~\ref{sec:splits}).
The target population is the defect-free eligible answerable items in components of at most ten items.
We do not normalize the weights again after the audit, so the audit-accepted items represent the accepted part of the population.
On the scored answerable items, selection probabilities range from 0.026 to 0.113, and the weights from 8.8 to 38.5 (median 14.6, without trimming).
The Kish effective sample size is 104 of 121 items \citep{kish1965survey}.
Confidence intervals come from a bootstrap over gold-passage components with 10,000 resamples, because items that share a gold passage are not independent.

Pooled estimates are unweighted means over 11 models.
They include all pre-specified models except two.
We exclude the generator, because it wrote the items, and the smallest Qwen model, which has too few correct answers for a stable gap.
We call the four pooled models with the highest unweighted accuracy the \emph{four most accurate} (GPT-6-luna, Gemma-4-26B-A4B, GPT-5.6-luna and GPT-6.1-sol), and the rest the \emph{other seven}.
This grouping is exploratory and illustrates a rank correlation computed across all pooled models.

We recorded the study plan in two annotated and dated tags of the code repository, which will be released with the code.
The first tag, of 9 October 2026, fixes the models, prompts, decoding settings and item sets before any output was generated.
The second, of 10 October 2026, fixes the metrics, hypotheses, robustness variants and decision rules before any output was scored.
The one primary hypothesis is that the pooled strict gap exceeds 10\%, tested by whether the one-sided 95\% bootstrap lower bound lies above 10\%.
Three secondary hypotheses are tested with Holm correction.

The data met the conditions of five planned decision rules, and we report each where it applies.
They are the false-accept bound and the injected-error recall of the verifier (Section~\ref{sec:verifier}), the defect-rate rule (Section~\ref{sec:audit}), the agreement rule (Section~\ref{sec:iaa}) and the recall of the refusal detector (Section~\ref{sec:judges}).
The record of changes to the plan will be released with the code.
We mark analyses outside the plan as exploratory where they appear.
These are the lenient and intermediate citation rules, the comparison of the four most accurate models with the other seven, the per-statement instruction and the Claude Sonnet 5.5 results.
The refusal comparison is a pre-specified secondary hypothesis that a planned rule made exploratory (Section~\ref{sec:disc-abstain}).

% ---- inlined from sections/results.tex
\section{Results}
\label{sec:results}

In this section, we report the main evaluation.
Table~\ref{tab:leaderboard} shows the results of the 13 pre-specified models and the exploratory model on the 188 scored items.

\newcommand{\lbrow}[2]{#1 & \AsPct{\InsM{accW}{#2}} & \AsPct{\InsM{pOneW}{#2}}\,{\eightpt[\AsPct{\InsM{pOneWLo}{#2}}, \AsPct{\InsM{pOneWHi}{#2}}]} & \AsPct{\InsM{gapW}{#2}} & \AsPct{\InsM{lengapW}{#2}} & \AsPct{\InsM{refusalW}{#2}} & \AsPct{\InsM{overrefW}{#2}} & \placeholder{leaderboard:#2:rank_lo}--\placeholder{leaderboard:#2:rank_hi} \\}
\begin{table}[!b]
\centering\eightpt
\setlength{\tabcolsep}{2.4pt}
\caption{Results on the scored set (\%, weighted by inverse selection probability). Accuracy, \acs{} and gaps are over the 121 answerable items, refusal over the 29 distractor-only items, and over-refusal over the answerable items. Rank: 95\% bootstrap interval of the rank. $^\dagger$Mean of two runs. $^\ddagger$The generator. $^\diamond$Also a verifier judge. $^\ast$Exploratory.}
\label{tab:leaderboard}
\begin{tabular}{@{}lrlrrrrc@{}}
\toprule
\textbf{Model} & \textbf{Acc.} & \shortstack{\textbf{Answer-and-cite}\\\textbf{score} [95\% CI]} & \shortstack{\textbf{Strict}\\\textbf{gap}} & \shortstack{\textbf{Lenient}\\\textbf{gap}$^\ast$} & \textbf{Ref.} & \shortstack{\textbf{Over-}\\\textbf{ref.}} & \textbf{Rank} \\
\midrule
\multicolumn{8}{@{}l}{\emph{Four most accurate (pooled)}} \\
\lbrow{GPT-6-luna$^\diamond$}{gpt-6-luna}
\lbrow{Gemma-4-26B-A4B$^\diamond$}{Gemma-4-26B-A4B}
\lbrow{GPT-5.6-luna}{gpt-5.6-luna}
\lbrow{GPT-6.1-sol$^\dagger$}{gpt-6.1-sol}
\midrule
\multicolumn{8}{@{}l}{\emph{Other seven (pooled)}} \\
\lbrow{Gemma-4-E2B}{Gemma-4-E2B}
\lbrow{Llama-3.1-8B}{Llama-3.1-8B}
\lbrow{SEA-LION-v3-8B}{SEA-LION-v3-8B}
\lbrow{Qwen3.5-4B}{Qwen3.5-4B}
\lbrow{Sailor2-8B}{Sailor2-8B}
\lbrow{SeaLLMs-v3-7B}{SeaLLMs-v3-7B}
\lbrow{Llama-3.2-3B}{Llama-3.2-3B}
\midrule
\multicolumn{8}{@{}l}{\emph{Not pooled}} \\
\lbrow{GPT-4o-mini$^\ddagger$}{gpt-4o-mini}
\lbrow{Qwen3.5-0.8B}{Qwen3.5-0.8B}
\midrule
Claude Sonnet 5.5$^\ast$ & \AsPct{0.88} & \AsPct{0.18}\,{\eightpt[\AsPct{0.12}, \AsPct{0.24}]} & \AsPct{0.79} & \AsPct{0.01} & \AsPct{0.86} & \AsPct{0.00} & -- \\
\bottomrule
\end{tabular}
\end{table}

\paragraph{Most correct answers fail the strict rule.}
Under the default prompt and pooled over 11 models, 68.8\% of correct answers fail the strict rule.
Under the lenient rule, which accepts a supported statement whose citation appears in another sentence of the answer, the pooled gap is 35.6\% (Appendix~\ref{app:details}).
Correcting for judge error against the written rule leaves the strict gap almost unchanged, because the judges apply the written rule closely (Section~\ref{sec:judges}).
The gap is large for every model, and the smallest strict gap of any pre-specified model is 41.7\% (GPT-6-luna).
Thus, the primary hypothesis, a pooled strict gap above 10\%, is supported by a wide margin.

\begin{figure}[!b]
\centering
\includegraphics[width=0.78\textwidth]{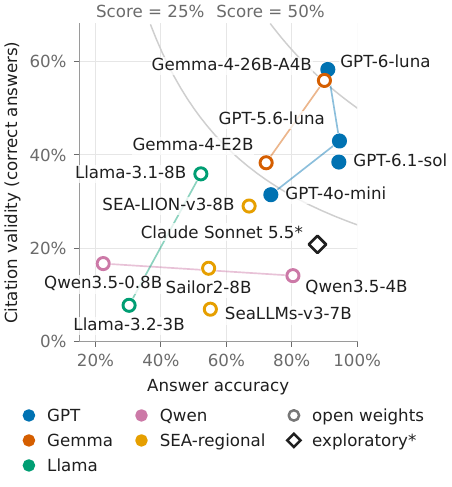}
\caption{Accuracy against citation validity on correct answers, per model, on the answerable items (weighted). Gray curves mark equal \acs{}. Filled markers: closed models, open markers: open weights; colors are families, and narrow lines connect models of one family. $^\ast$Exploratory model, in no pooled statistic.}
\label{fig:two-axes}
\end{figure}

\paragraph{Models of similar accuracy differ in citation validity.}
Figure~\ref{fig:two-axes} shows that, at similar accuracy, the share of correct answers with valid citations varies widely.
More accurate models tend to fail the strict rule for placement rather than support (Section~\ref{sec:disc-rule}).
For example, Qwen3.5-4B answers \AsPct{\InsM{accW}{Qwen3.5-4B}}\% of the questions correctly, more than Gemma-4-E2B (\AsPct{\InsM{accW}{Gemma-4-E2B}}\%).
However, its strict gap is \AsPct{\InsM{gapW}{Qwen3.5-4B}}\% against \AsPct{\InsM{gapW}{Gemma-4-E2B}}\%, and its \acs{} is less than half as high.

GPT-5.6-luna is the clearest case.
It answers \AsPct{\InsM{accW}{gpt-5.6-luna}}\% correctly, but \AsPct{\InsM{gapW}{gpt-5.6-luna}}\% of its correct answers fail the strict rule, while almost none fail the lenient rule (\AsPct{\InsM{lengapW}{gpt-5.6-luna}}\%).
The exploratory Claude Sonnet 5.5 shows the same pattern (\AsPct{0.79}\% and \AsPct{0.01}\%), although its judges agree only weakly on correctness and its outputs have no human check.
A benchmark that scores only answers would therefore likely rank these models quite differently from one that also scores citations.

\paragraph{Rankings are bands.}
Table~\ref{tab:leaderboard} shows that the 95\% rank intervals of neighboring models overlap widely.
GPT-6-luna and Gemma-4-26B-A4B share the top interval, and most of the other seven cannot be separated from their neighbors.
The order also changes when the items are generated again.
We regenerated the questions, citations and answers of 85 two-passage items under 8 conditions.
These conditions use the original generator at two temperatures and Gemma-4-26B-A4B at three temperatures, over seeds and with paraphrased prompts.
The Kendall $\tau$ between the ranking of 6 models under a condition and the original ranking lies between \placeholderii{gensens:tau_min:value} and \placeholderii{gensens:tau_max:value}.

Thus, the pooled findings are stable, but the position of a single model is not.
ViOMuRe is therefore suited to comparing groups of models, or a model against a fixed reference with intervals, rather than to a strict leaderboard order.

\paragraph{Models answer some questions whose evidence is missing.}
Most models refuse most distractor-only questions, but every model answers some of them (Table~\ref{tab:leaderboard}, refusal column).
In addition, three models, Sailor2-8B, Llama-3.2-3B and Gemma-4-E2B, answer most of them.
Section~\ref{sec:disc-abstain} analyzes abstention in detail.

% ---- inlined from sections/discussion.tex
\section{Analysis and discussion}
\label{sec:discussion}
In this section, we analyze why correct answers fail the strict rule, whether the instruction changes this, and how robust the gap is.
We then examine abstention, item difficulty and the case for native construction over translation.

\subsection{Citation rule and the attribution gap}
\label{sec:disc-rule}
\begin{figure}[!b]
\centering
\includegraphics[width=0.82\textwidth]{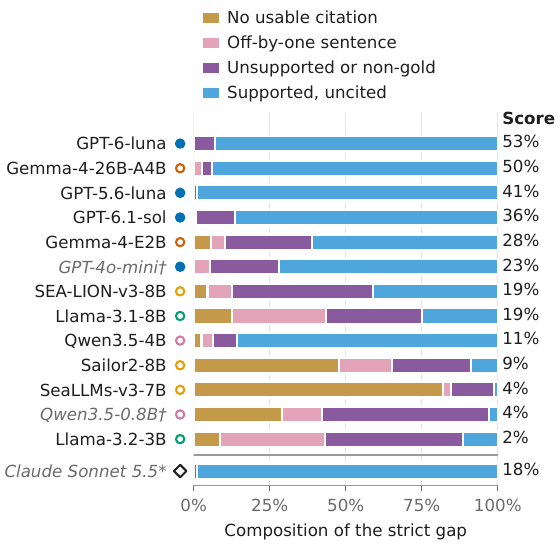}
\caption{Composition of strict-rule failures among correct answers, per model, ordered by \acs{} (shown at right); dot color: model family; filled: closed. Gray names with $^\dagger$ are pre-specified but not pooled (the generator, and Qwen3.5-0.8B with too few correct answers). $^\ast$Exploratory model, below the line and in no pooled statistic.}
\label{fig:why-fail}
\end{figure}

Figure~\ref{fig:why-fail} shows the strict-rule failures of each model by the failure types of Section~\ref{sec:metrics}.
The composition of these failures changes with accuracy.
Our analysis suggests that the most accurate models fail mainly on where they place citations.
For these four models, 93\% of the failing answers fail only because a supported statement is cited in another sentence of the answer, against 32\% for the other seven (Appendix~\ref{app:details}).
More generally, the more accurate a model is, the larger the share of its failures that are supported but uncited.

The regional models fail in their own ways.
SeaLLMs-v3-7B mostly gives no valid citation, whereas SEA-LION-v3-8B mostly cites sentences that do not support the statement.
These two models therefore likely need different corrections.

Table~\ref{tab:rules} shows the gap as the rule becomes less strict in three steps (exploratory).
The first step excludes statements that make no claim of their own, such as list introductions, statements that express uncertainty, splitting errors and statements that repeat the main answer.
The second step accepts a citation in any sentence of the same paragraph or list, and the third accepts one in any sentence of the answer.

These steps remove most of the gap of the four most accurate models, from 51.1\% to 3.6\%, but little of the gap of the other seven, from 78.9\% to 53.8\%.
This indicates that, for the most accurate models, the strict rule mainly measures the placement of citations.

This difference is not an effect of the items or the judges.
First, on the 95 items that all four most accurate models answer correctly, their strict gap is 47.1\% and their lenient gap 3.2\%.
Second, the difference remains when one judge per model family replaces the assigned judge pair (Gemma-4-26B-A4B for every model outside the Gemma family, Qwen3.8-27B for Gemma models), and when the gap is corrected per judge assignment (Appendix~\ref{app:details}).

\begin{table}[!b]
\centering\tabfont
\setlength{\tabcolsep}{3pt}
\newcommand{\ci}[2]{{\eightpt[#1, #2]}}
\caption{Attribution gap (\%, 95\% CI, as judged) under four citation rules, strictest first (exploratory except the strict rule). Pooled: the 11 pooled models. Non-claims exempt: the strict rule applied to claims only, excluding statements that make no claim as CiteEval does \citep{xu-etal-2025-citeeval}. Same paragraph: a citation in any sentence of the paragraph or list is sufficient. Lenient: a citation in any sentence of the answer is sufficient. $^\ast$Exploratory model, in no pooled column.}
\label{tab:rules}
\begin{tabular}{@{}lcccc@{}}
\toprule
\textbf{Citation rule} & \textbf{Pooled} & \shortstack{\textbf{Four most}\\\textbf{accurate}} & \shortstack{\textbf{Other}\\\textbf{seven}} & \shortstack{\textbf{Claude}\\\textbf{Sonnet 5.5}$^\ast$} \\
\midrule
Strict & 68.8 & 51.1 & 78.9 & 79.2 \\
 & \ci{64.2}{73.4} & \ci{44.9}{57.8} & \ci{73.9}{83.6} & \ci{72.6}{85.7} \\[2pt]
Non-claims exempt & 62.3 & 38.3 & 76.0 & 55.8 \\
 & \ci{58.3}{66.0} & \ci{33.4}{43.3} & \ci{71.2}{80.3} & \ci{47.6}{64.4} \\[2pt]
Same paragraph & 48.5 & 20.1 & 64.7 & 27.0 \\
 & \ci{43.4}{52.6} & \ci{14.8}{25.6} & \ci{58.1}{69.5} & \ci{17.7}{37.9} \\[2pt]
Lenient & 35.6 & 3.6 & 53.8 & 1.0 \\
 & \ci{31.4}{38.7} & \ci{2.1}{5.5} & \ci{47.3}{58.6} & \ci{0.0}{3.3} \\
\bottomrule
\end{tabular}
\end{table}

The attribution gap is therefore partly a property of the rule, as ALCE, CiteEval and \citet{liu2023verifiability} expected, and its size depends on the model.
For the most accurate models, the gap measures where citations are placed.
These models cite once per paragraph or per answer, as the example in the prompt and the gold answers themselves do (Section~\ref{sec:audit}).

As accuracy falls, a growing share of the failures are unsupported or missing citations.
However, this exploratory association over 11 models that we selected may reflect model size and family, and some less accurate models, such as Qwen3.5-4B, still fail mostly on placement.
Thus, a single attribution score without a stated rule combines two different failures.
This does not mean that the strict rule is too strict.
Statement-level citations allow a reader to check each claim, which is the purpose of citation (Section~\ref{sec:intro}).
We therefore recommend reporting the rule rather than making it less strict.

\subsection{Per-statement citation instruction}
\label{sec:disc-prompt}
To test whether the strict gap of the accurate models reflects the default prompt, whose example cites once at the end, we queried seven models with the per-statement variant of Section~\ref{sec:prompt} (exploratory).
We fixed the decision rule before the runs.
A model \emph{closes} its gap if three conditions hold.
The change in strict gap has a confidence interval below zero, it removes at least half of the difference between the strict and lenient gaps, and it costs at most five points of accuracy.
It closes the gap \emph{partly} if the change is negative but smaller.

\newcommand{\vd}[1]{\ifnum\pdfstrcmp{#1}{closes}=0 \cmark\else\ifnum\pdfstrcmp{#1}{partial}=0 \pmark\else\xmark\fi\fi}
\newcommand{\abl}[2]{\csname JATs#1StrictT\endcsname$\to$\csname JATs#1StrictS\endcsname & \csname JATs#1StrictD\endcsname\,{[\csname JATs#1StrictDLo\endcsname, \csname JATs#1StrictDHi\endcsname]} & \csname JATs#1LenT\endcsname$\to$\csname JATs#1LenS\endcsname & \csname JBTs#1AccWD\endcsname & \csname JBTs#1POneWT\endcsname$\to$\csname JBTs#1POneWS\endcsname & \vd{#2}}
\begin{table}[!b]
\centering\eightpt
\setlength{\tabcolsep}{2.4pt}
\caption{Original $\to$ per-statement instruction on the 121 answerable items (\%, weighted, exploratory). $\Delta$: change with 95\% component-bootstrap interval. \cmark~closes, \pmark~closes partly, \xmark~does not close the gap (rule in Section~\ref{sec:disc-prompt}). Original conditions of the open models are repeated runs made alongside the per-statement condition (Table~\ref{tab:leaderboard} reports their first runs). $^\ast$Exploratory model, not pooled.}
\label{tab:ablation}
\begin{tabular}{@{}lcccccc@{}}
\toprule
\textbf{Model} & \shortstack{\textbf{Strict}\\\textbf{gap}} & \shortstack{\textbf{$\Delta$ strict}\\\textbf{[95\% CI]}} & \shortstack{\textbf{Lenient}\\\textbf{gap}} & \shortstack{\textbf{$\Delta$}\\\textbf{acc.}} & \shortstack{\textbf{Answer-}\\\textbf{and-cite}} & \\
\midrule
Four most accurate & \abl{Strong}{closes} \\
\quad GPT-6-luna & \abl{Luna}{closes} \\
\quad GPT-5.6-luna & \abl{FiveSixLuna}{closes} \\
\quad GPT-6.1-sol & \abl{Sol}{closes} \\
\quad Gemma-4-26B-A4B & \abl{GemmaBig}{partial} \\
Gemma-4-E2B & \abl{GemmaSmall}{partial} \\
Llama-3.1-8B & \abl{Llama}{does not close} \\
Claude Sonnet 5.5$^\ast$ & \abl{Sonnet}{closes} \\
\bottomrule
\end{tabular}
\end{table}

Table~\ref{tab:ablation} shows that the most accurate models largely cite every statement when asked to.
The pooled strict gap of these models falls from 53.2\% to 17.2\%, while their lenient gap stays near zero and their accuracy hardly changes.
As a result, their mean \acs{} rises from 43.1\% to 75.6\%.
By the decision rule, the group closes its gap: the three GPT models close nearly all of it, and Gemma-4-26B-A4B closes it only partly.
This suggests that the strict gap of these models under the default prompt reflects how the prompt asks them to cite rather than an absence of the ability to cite each statement.

The instruction changes where models cite rather than how much they cite.
Citation precision is unchanged (0.69 and 0.68), and citations per cited statement fall from 1.42 to 1.26.
In addition, answers become shorter, from 2.96 to 2.54 statements per answer.
This suggests that the models spread their citations across more of their statements rather than cite more evidence.

We ran the original condition of the open models again alongside the per-statement condition.
For this reason, the paired baseline of the four most accurate models is 53.2\%, against 51.1\% in Table~\ref{tab:leaderboard}.
Repeated runs move the strict gap by \ensuremath{-}5.5 to +6.4 points, and every change in Table~\ref{tab:ablation} exceeds this variation except that of Llama-3.1-8B.
The changes of the other models are therefore not due to run-to-run variation.

For the two less accurate models we tested, the result is mixed.
The failures of Gemma-4-E2B are largely, but not only, placement.
Its closing fraction lies at the threshold, with an interval that spans it, so whether it closes its gap is undecided (Appendix~\ref{app:details}).
The failures of Llama-3.1-8B are mostly unsupported or missing citations, and its gap changes no more than its run-to-run variation.
This is consistent with its failures being mostly about support rather than placement.

Two limits apply to this experiment.
First, the per-statement variant changes the instruction and the in-context example together, so the experiment cannot show which of the two the models follow.
Second, its outputs have no human labels.
Within these limits, the result answers RQ2.
Correct answers of accurate models largely cite their support statement by statement when the prompt asks for it.
Under the default prompt, the strict gap of these models therefore reflects the prompt as much as the models.

\subsection{Robustness to labels, scorer and analysis choices}
\label{sec:disc-robust}
Table~\ref{tab:robust} collects the checks of the pooled strict gap.

\begin{table}[!b]
\centering\tabfont
\setlength{\tabcolsep}{3pt}
\caption{The strict gap pooled over the 11 pooled models under other labels, scorers and analysis choices (\%, 95\% CI). The human rows use the 200-prediction blind audit. NLI scorers replace the LLM support judgment with entailment as the most likely class (exploratory). The variants compute the gap again with the item set, weights, clusters or judge changed. $^\ast$Exploratory.}
\label{tab:robust}
\begin{tabular}{@{}>{\raggedright\hangindent=1em\arraybackslash}p{6.6cm}cl@{}}
\toprule
\textbf{Check} & \textbf{Items/models} & \textbf{Gap [95\% CI]} \\
\midrule
As judged (primary) & \placeholder{robustness:primary:n_items}/\placeholder{robustness:primary:n_models} & \placeholderpct{robustness:primary:point} [\placeholderpct{robustness:primary:lo}, \placeholderpct{robustness:primary:hi}] \\
\multicolumn{3}{@{}l}{\emph{Human labels}} \\
\quad Share invalid among audited judge-correct predictions & & \placeholderpct{judge_validity:h1_human:value} \\
\quad Corrected for judge error, written rule as reference & & 68.6 [64.0, 73.2] \\
\quad Corrected for judge error, annotator's labels as reference & & \placeholderpct{judge_validity:h1_rogan_gladen:value} [\placeholderpct{judge_validity:h1_rogan_gladen:lo}, \placeholderpct{judge_validity:h1_rogan_gladen:hi}] \\
\quad \quad the same, corrected per judge route & & 55.4 [45.4, 64.2] \\
\multicolumn{3}{@{}l}{\emph{Other scorers}$^\ast$} \\
\quad NLI, mDeBERTa-v3-base & & 76.7 [72.0, 81.4] \\
\quad NLI, XLM-R large & & 79.5 [75.0, 84.1] \\
\multicolumn{3}{@{}l}{\emph{Analysis variants}} \\
\quad Without selection weights & \placeholder{h1_pooled:H1_unweighted:n_items}/\placeholder{h1_pooled:H1_unweighted:n_models} & \placeholderpct{h1_pooled:H1_unweighted:point} [\placeholderpct{h1_pooled:H1_unweighted:lo}, \placeholderpct{h1_pooled:H1_unweighted:hi}] \\
\quad Clusters are questions, not passage components & \placeholder{h1_pooled:H1_HT_question_cluster:n_items}/\placeholder{h1_pooled:H1_HT_question_cluster:n_models} & \placeholderpct{h1_pooled:H1_HT_question_cluster:point} [\placeholderpct{h1_pooled:H1_HT_question_cluster:lo}, \placeholderpct{h1_pooled:H1_HT_question_cluster:hi}] \\
\quad Partly correct answers count as correct & \placeholder{h1_pooled:H1_HT_partial_correct:n_items}/\placeholder{h1_pooled:H1_HT_partial_correct:n_models} & \placeholderpct{h1_pooled:H1_HT_partial_correct:point} [\placeholderpct{h1_pooled:H1_HT_partial_correct:lo}, \placeholderpct{h1_pooled:H1_HT_partial_correct:hi}] \\
\quad Only outputs that pass the strict format check & \placeholder{robustness:v7_format_lenient_ok:n_items}/\placeholder{robustness:v7_format_lenient_ok:n_models} & \placeholderpct{robustness:v7_format_lenient_ok:point} [\placeholderpct{robustness:v7_format_lenient_ok:lo}, \placeholderpct{robustness:v7_format_lenient_ok:hi}] \\
\quad Adds verifier-accepted items of the 2,000-item sample & \placeholder{robustness:v2_gold_silver:n_items}/\placeholder{robustness:v2_gold_silver:n_models} & \placeholderpct{robustness:v2_gold_silver:point} [\placeholderpct{robustness:v2_gold_silver:lo}, \placeholderpct{robustness:v2_gold_silver:hi}] \\
\quad All items of the 2,000-item sample & \placeholder{robustness:v3_all_items:n_items}/\placeholder{robustness:v3_all_items:n_models} & \placeholderpct{robustness:v3_all_items:point} [\placeholderpct{robustness:v3_all_items:lo}, \placeholderpct{robustness:v3_all_items:hi}] \\
\quad Without items that have a cross-gold distractor & \placeholder{robustness:v5_cross_gold_excluded:n_items}/\placeholder{robustness:v5_cross_gold_excluded:n_models} & \placeholderpct{robustness:v5_cross_gold_excluded:point} [\placeholderpct{robustness:v5_cross_gold_excluded:lo}, \placeholderpct{robustness:v5_cross_gold_excluded:hi}] \\
\quad One common judge for all models & \placeholder{robustness:v6_common_judge:n_items}/\placeholder{robustness:v6_common_judge:n_models} & \placeholderpct{robustness:v6_common_judge:point} [\placeholderpct{robustness:v6_common_judge:lo}, \placeholderpct{robustness:v6_common_judge:hi}] \\
\quad Questions rated natural by the audit$^\ast$ & 31 items & 60.8 [49.3, 71.5] \\
\quad Questions rated generated-sounding$^\ast$ & 90 items & 71.2 [66.2, 76.4] \\
\bottomrule
\end{tabular}
\end{table}

\paragraph{Human labels.}
On the audited predictions that the judges marked correct, the annotator marks 72 of 200 invalid (\placeholderpct{judge_validity:h1_human:value}\% when weighted), fewer than the judges do.
The two judge-corrected gaps in Table~\ref{tab:robust} differ only in how they treat placement.
The annotator accepted some answers whose introductions or statements of uncertainty carry no citation (Section~\ref{sec:judges}), a reading close to the non-claims-exempt rule of Table~\ref{tab:rules}.
Under either reference, most correct answers fail the strict rule.

\paragraph{Another scorer and other analysis choices.}
Following ALCE \citep{gao2023alce}, we also replaced the LLM support judgment with existing multilingual NLI models (exploratory).
We used mDeBERTa-v3-base \citep{he2023debertav3} fine-tuned on XNLI and multilingual NLI data \citep{conneau-etal-2018-xnli,laurer2024less}, and XLM-R large \citep{conneau-etal-2020-unsupervised} fine-tuned on XNLI, with entailment as the most likely class.
The NLI scorer gives a larger strict gap, because it is less specific (0.45 against the judges' 0.70).
However, it ranks the models by strict gap much as the judges do (Appendix~\ref{app:details}).
The two scorers share the correctness judgment and the placement check, so part of this agreement is expected by design.

Every analysis variant in Table~\ref{tab:robust} stays near the primary estimate.
In addition, models do not score better on questions that sound generated.
Thus, the main result holds under these analysis choices.

\subsection{Abstention without answer-bearing passages}
\label{sec:disc-abstain}
\begin{figure}[!b]
\centering
\includegraphics[width=0.74\textwidth]{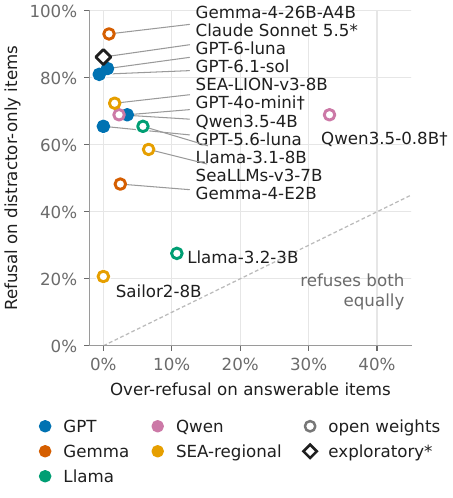}
\caption{Refusal on distractor-only questions against over-refusal on answerable questions, per model; filled markers: closed models, open markers: open weights. Models above the diagonal refuse distractor-only questions more often than answerable ones. Overlapping markers are moved to the side by less than one point. $^\dagger$Pre-specified but not pooled. $^\ast$Exploratory model, in no pooled statistic.}
\label{fig:refusal}
\end{figure}

Figure~\ref{fig:refusal} shows that most models refuse most distractor-only questions without refusing answerable ones.
However, models differ widely in how well they separate the two cases.
Gemma-4-26B-A4B and GPT-6-luna separate them best, whereas Sailor2-8B and Llama-3.2-3B refuse few distractor-only questions.
With only 29 such items, the refusal rate of a single model has a wide interval.

Models answer questions without support more often than they refuse questions with support.
Pooled over the pre-specified models except the generator, the false-answer rate on distractor-only items exceeds the false-refusal rate on answerable items by \AsPct{\placeholder{confirmatory:C2:point}} points, computed from human refusal labels.
This comparison was a pre-specified secondary hypothesis, which the plan made exploratory when the automatic refusal detector missed its recall bound (Section~\ref{sec:judges}).
Its planned test is reported in Appendix~\ref{app:details}.

With no passages at all, every model except Sailor2-8B refuses 100\% of the scored no-context items, and Sailor2-8B refuses 90\%.
Sailor2-8B does not follow the instruction when the passages are removed from answerable questions.
On the 325 answerable questions of the probe set presented without their passages, it answers 93\%, whereas no other open model answers more than 7\%.
Its closed-book accuracy on these questions, 0.12, is within the range of the other models (0.05--0.18).
This suggests that the model answers because it ignores the instruction, not because it learned the answers during training.

An exact-match search of the released instruction data of Sailor2 found none of our questions, although about one in four sampled news passages occur exactly in its pretraining corpus.

Across models, the closed-book rate of correct answers on the answerable test items is at most \placeholderpct{summary:M01:value}\%, so parametric knowledge explains little of the answerable results.
The answer to RQ3 is therefore mixed.
Most models refuse more often when the passages hold no answer, but none of the models we tested abstains reliably, and three models answer most of the questions that their passages do not support.

\subsection{Item difficulty}
\label{sec:disc-hard}
Among the item properties we tested, the number of gold sentences is the only robust predictor of difficulty (exploratory).
In a logistic model with model fixed effects, the odds of a correct answer with valid citations fall by a factor of 0.54 each time the number of gold sentences doubles.
In contrast, distractor difficulty, cross-gold distractors, domain and length show no clear effect.
Full coverage of the gold sentences falls in the same way.
The four most accurate models cover all gold sentences of \AsPct{0.98}\% of single-sentence items but of \AsPct{0.07}\% of items with four or more, and the other seven models of \AsPct{0.44}\% and \AsPct{0.01}\%.
This suggests that evidence spread over more sentences is harder to cite completely.

Wrong citations stay close to the evidence.
Of the non-gold sentences cited in invalid answers, 21\% are next to a gold sentence (base rate 4\%), whereas hard distractors receive 11\% (base rate 13\%).
This suggests that models usually find the right passage but miss the right sentence.

In contrast, two properties that we expected to matter show no reliable effect.
Single-passage questions do not have reliably higher gold-passage coverage than two-passage questions, and hard distractors receive only slightly more citations than easy ones.
Neither pre-specified hypothesis is supported after Holm correction (Appendix~\ref{app:details}).

\subsection{Native construction versus translation}
\label{sec:translate}
Translation is a lower-cost way to build a benchmark.
However, translated evaluation data in other languages were later corrected by experts or kept for development only \citep{htet2025myxnli,ullrich2023csfever}.
We therefore compared translation with native construction in two experiments.

First, translation changes aggregate scores little.
We translated 300 items of the test pool into English with Gemma-4-26B-A4B and compared the \acs{} of each model on the two versions.
Pooled over the open models outside the family of the translator, the paired difference is \placeholderpct{translate:delta:pooled:value} points, and on questions about Vietnam-specific content it is \placeholderpct{translate:delta:vn_specific:value} points (Appendix~\ref{app:details}).

Model rankings agree only weakly across the two languages.
However, regenerating the items alone already changes the ranking as much (Section~\ref{sec:results}), so this result does not show that translation changes the order of models.

Second, we translated 300 English multi-document questions of MuSiQue \citep{10.1162/tacl_a_00475} into Vietnamese.
The first annotator rated 50 translations in each direction with the categories of the Multidimensional Quality Metrics \citep{freitag2021experts}.
A major error occurs in \placeholderpct{translate:mqm_major:en_vi:value}\% of the English-to-Vietnamese and \placeholderpct{translate:mqm_major:vi_en:value}\% of the Vietnamese-to-English translations (Appendix~\ref{app:details}).

The two conditions differ in source data as well as direction, each has 50 rated items, and one rater is an author, so the comparison is preliminary.
Within these limits, the case for native construction rests on the coverage of Vietnamese sources and on item quality rather than on a measured change in scores.

% ---- inlined from sections/errors.tex
\section{Error analysis}
\label{sec:errors}

In this section, we examine the failures in detail.
Table~\ref{tab:examples} shows one scored example per failure type, with English translations.

\begin{table}[!b]
\centering\eightpt
\setlength{\tabcolsep}{3pt}
\caption{One example per failure type, from scored items (Vietnamese with English glosses in italics; [\textit{d}-C\textit{n}] is sentence \textit{n} of passage \textit{d}). Q: question; A: model answer.}
\label{tab:examples}
\begin{tabular}{@{}>{\raggedright\arraybackslash}p{2.5cm}>{\raggedright\arraybackslash}p{9.0cm}@{}}
\toprule
\textbf{Type, model} & \textbf{Example} \\
\midrule
Supported but uncited\newline GPT-5.6-luna &
\textbf{Q:} Trong mùa hoa từ tháng 2 đến tháng 4, loại Thạch hộc nào thường có thân màu xanh? \gl{In the flowering season from February to April, which Dendrobium species usually has green stems?}
\textbf{A:} Trong mùa hoa từ tháng 2 đến tháng 4, một số loại Thạch hộc khác thường có thân màu xanh. Tài liệu không cung cấp tên cụ thể của loại này. [217194-C6] [217194-C14] \gl{In the flowering season from February to April, some other Dendrobium species usually have green stems. The document does not name this species.} Both cited sentences support the first statement but follow the second, a hedge. \\
\addlinespace
Unsupported citation\newline SEA-LION-v3-8B &
\textbf{Q:} Lá lốt có thể cao tới bao nhiêu mét khi mọc tự nhiên ở các tỉnh vùng núi thấp Việt Nam? \gl{How tall can wild betel grow when it grows naturally in the low mountain provinces of Vietnam?}
\textbf{A:} Cây lá lốt có thể cao tới 1 mét\,\ldots\ [186658-C1] \gl{Wild betel can grow up to 1 meter tall\ldots}
\textbf{Cited:} Ở Việt Nam, Lá lốt mọc tự nhiên ở khắp nơi, từ vùng đồng bằng đến trung du, đặc biệt các tỉnh vùng núi thấp (dưới 1000m. \gl{In Vietnam, wild betel grows naturally everywhere, from the plains to the midlands, especially in low mountain provinces (below 1000 m.}
\textbf{Gold [186658-C2]:} Là một loại cây mềm, mọc cao tới 1m, thân hơi có lông. \gl{It is a soft plant, growing up to 1 m tall, with slightly hairy stems.} \\
\addlinespace
Off-by-one sentence\newline Gemma-4-26B-A4B &
\textbf{Q:} Tòa án cấp tỉnh có thể làm gì liên quan đến các vụ án hành chính thuộc thẩm quyền giải quyết của Tòa án cấp huyện\,\ldots? \gl{What may the provincial court do about administrative cases under the jurisdiction of the district court\ldots?}
\textbf{A:} Trong trường hợp cần thiết, Tòa án cấp tỉnh có thể lấy lên giải quyết các vụ án hành chính\,\ldots\ [51668-C15] \gl{Where necessary, the provincial court may take up administrative cases\ldots}
\textbf{Cited [51668-C15]:} ``8.'' \textbf{Gold [51668-C16]:} Trường hợp cần thiết, Tòa án cấp tỉnh có thể lấy lên giải quyết vụ án hành chính\,\ldots \\
\addlinespace
No usable citation\newline SeaLLMs-v3-7B &
\textbf{Q:} Tốc độ tăng trưởng kinh tế của Nghệ An trong quý I năm 2017 so với cùng kỳ năm 2016 là bao nhiêu? \gl{What was Nghệ An's economic growth rate in the first quarter of 2017 compared with the same period of 2016?}
\textbf{A:} \ldots\ là 6,52\%. \gl{\ldots\ was 6.52\%.} The answer is correct but carries no citation; the gold sentence is [232096-C21]. \\
\addlinespace
Answer to a distractor-only question\newline Sailor2-8B &
\textbf{Q:} Tinh dầu nào từ trầm hương không nên uống trực tiếp\,\ldots? \gl{Which agarwood essential oil should not be swallowed directly\ldots?}
\textbf{A:} Tinh dầu húng quế không nên uống trực tiếp\,\ldots\ [48114-C1] [48114-C2] \gl{Basil essential oil should not be swallowed directly\ldots} The answer transfers a claim about basil oil from a distractor to a question about agarwood. \\
\bottomrule
\end{tabular}
\end{table}

The four failure types of correct answers and the failure to abstain differ in what a reader can recover.
A supported-but-uncited statement, as in the first example, can be checked from the neighboring citation.
Here the citations follow a statement of uncertainty, ``Tài liệu không cung cấp tên cụ thể của loại này'' (the document does not name this species).
Such statements and list introductions make up 11 of the 40 uncited statements that we examine below.

In contrast, an unsupported citation misleads the reader.
In the second example, the cited sentence shares the phrase \emph{vùng núi thấp} (low mountain region) with the question and contains a height in meters.
However, that height is the height of the region, and the height of the plant is stated in the next sentence.
The fourth example, a correct answer without any citation, is the main failure of SeaLLMs-v3-7B, and the fifth answers a question about agarwood oil from a passage about basil oil.

\paragraph{Segmentation errors.}
The third example is not a model error in the usual sense.
The answer repeats the gold sentence almost exactly but cites the sentence before it.
This happens because our sentence segmentation tool turns clause numbers (``8.'') and article titles (\emph{Điều 16.}, Article 16.) of Vietnamese legal documents into sentences of their own.
However, such number-only and title-only sentences account for only 0.9 [0.2, 1.8] of the 7.4 points of the pooled strict gap that off-by-one citations cause (8 predictions, 6 of them legal).
Merging them into the following sentence lowers the strict gap only to 67.9\%.

The other off-by-one citations, 6.6 points and almost all from the other seven models, are model errors.
In these cases, the model finds the right passage and cites a neighboring sentence.

\paragraph{Blind human labels.}
In the judge audit, the first annotator also labeled why each invalid prediction is invalid (Table~\ref{tab:errors}).
A \emph{post-hoc citation} marks an answer drawn from prior knowledge rather than from the sentences it cites, and the meaning of the other labels follows from their names.
Most invalid predictions contain a statement without any citation, including every invalid prediction of the GPT family.
This agrees with the automatic failure types, because the main failure of the most accurate models is placement.
The uncited label does not separate supported from unsupported statements.
It therefore covers the supported-but-uncited type and part of the no-valid-citation type.

\begin{table}[!b]
\centering\tabfont
\setlength{\tabcolsep}{4pt}
\caption{Human error labels on the citation-invalid predictions among the 200 audited answer-correct predictions, by model family (Sailor2 and SeaLLMs count as Qwen, SEA-LION as Llama). Counts are raw; a prediction can carry several labels. Pre-specified models only.}
\label{tab:errors}
\begin{tabular}{@{}lrrrrr@{}}
\toprule
\textbf{Error label} & \textbf{Total} & \textbf{GPT} & \textbf{Qwen} & \textbf{Gemma} & \textbf{Llama} \\
\midrule
Uncited statement & \placeholder{error_types:uncited_statement:total} & \placeholder{error_types:uncited_statement:gpt} & \placeholder{error_types:uncited_statement:qwen} & \placeholder{error_types:uncited_statement:gemma} & \placeholder{error_types:uncited_statement:llama} \\
Unsupported statement & \placeholder{error_types:unsupported_statement:total} & \placeholder{error_types:unsupported_statement:gpt} & \placeholder{error_types:unsupported_statement:qwen} & \placeholder{error_types:unsupported_statement:gemma} & \placeholder{error_types:unsupported_statement:llama} \\
Citation outside the prompt & \placeholder{error_types:cite_outside_prompt:total} & \placeholder{error_types:cite_outside_prompt:gpt} & \placeholder{error_types:cite_outside_prompt:qwen} & \placeholder{error_types:cite_outside_prompt:gemma} & \placeholder{error_types:cite_outside_prompt:llama} \\
No gold sentence cited & \placeholder{error_types:no_gold_cited:total} & \placeholder{error_types:no_gold_cited:gpt} & \placeholder{error_types:no_gold_cited:qwen} & \placeholder{error_types:no_gold_cited:gemma} & \placeholder{error_types:no_gold_cited:llama} \\
No citation or format error & \placeholder{error_types:no_cites_or_format:total} & \placeholder{error_types:no_cites_or_format:gpt} & \placeholder{error_types:no_cites_or_format:qwen} & \placeholder{error_types:no_cites_or_format:gemma} & \placeholder{error_types:no_cites_or_format:llama} \\
Post-hoc citation & \placeholder{error_types:post_rationalised:total} & \placeholder{error_types:post_rationalised:gpt} & \placeholder{error_types:post_rationalised:qwen} & \placeholder{error_types:post_rationalised:gemma} & \placeholder{error_types:post_rationalised:llama} \\
Other & \placeholder{error_types:other:total} & \placeholder{error_types:other:gpt} & \placeholder{error_types:other:qwen} & \placeholder{error_types:other:gemma} & \placeholder{error_types:other:llama} \\
\midrule
Invalid predictions & \placeholder{error_types:n_invalid:total} & \placeholder{error_types:n_invalid:gpt} & \placeholder{error_types:n_invalid:qwen} & \placeholder{error_types:n_invalid:gemma} & \placeholder{error_types:n_invalid:llama} \\
\bottomrule
\end{tabular}
\end{table}

\paragraph{Uncited statements of accurate models.}
We drew 40 uncited statements of the most accurate models, ten per model.
An automatic procedure classified them, and an author reviewed the categories.
23 are new claims whose supporting sentence is cited at the end of the same paragraph or list.
In addition, 11 are list introductions or statements of uncertainty, 5 repeat the main answer, and 1 is a segmentation error, whereas 0 are unsupported.
The rule-based filter of non-claims used in Table~\ref{tab:rules} (Section~\ref{sec:disc-rule}) matches these categories on 34 of the 40 statements ($\kappa=$ 0.69).
Its threshold for repeated statements was set on the same statements.

\paragraph{Incomplete gold evidence.}
Gold sentences mark the evidence that the generator cited, not necessarily all the evidence.
17.3\% [11.2, 23.6] of the supported cited statements cite no gold sentence, so citation F1 gives a lower estimate of citation quality.
In contrast, the strict rule, which needs one cited gold sentence per answer, is less affected.

% ---- inlined from sections/limitations.tex
\section{Limitations}
\label{sec:limitations}

\paragraph{Labels and judges.}
Most audit labels come from the first annotator, an author, and the second annotator labeled a subset.
Neither annotator has domain training, although the medical and legal domains are among those with the highest defect rates.
The judge audit has one annotator and covers only predictions that the judges marked correct.
The exploratory Claude Sonnet 5.5 results have no human check.

\paragraph{Prompt and per-statement instruction.}
The answerable example of the default prompt cites once at the end of its answer.
Thus, the default strict gap describes models under this prompt rather than the models alone.
The per-statement variant changes the instruction and the example together, and it covers seven models and one wording.
It has no instruction-only, example-only or zero-shot condition, and its outputs are judged but not labeled by humans.
Run-to-run variation is estimated from one repeated run per open model and is not part of the confidence intervals.

\paragraph{Data.}
The scored set is small, with 121 answerable items from 53 gold-passage components, 29 distractor-only items and \placeholder{regime:gpt-6-luna|CHITCHAT:n} no-context items.
Results on the no-answer regimes only describe the data, and neighboring ranks cannot be separated.
In addition, the positions of single models change when the items are regenerated or translated.
Two-passage questions are compositional and mostly conjunctive, so the benchmark does not test reasoning over an intermediate answer.

A GPT-family model wrote the items, and three of the four most accurate models are GPT models.
Apart from one 26B mixture-of-experts model, the open models have at most 8B parameters, so the difference between more and less accurate models may partly reflect model size.
Sailor2 may have seen some news passages during pretraining (Section~\ref{sec:disc-abstain}), which could raise its news scores, although its closed-book accuracy does not indicate answers learned in training.

\paragraph{Release.}
The generation procedure can be repeated, but its exact outputs cannot, because the generator is a closed model.
The outputs of the closed evaluated models cannot be repeated exactly either.
Unverified items are intended for development and training, and they carry the estimated false-accept rate of the verifier, \placeholderpct{verifier_eval:far:primary:value}\% (Section~\ref{sec:verifier}).
Any evaluation on these items should state this rate.

% ---- inlined from sections/conclusion.tex
\section{Conclusion and future work}
\label{sec:conclusion}

In this article, we introduced ViOMuRe, to the best of our knowledge the first Vietnamese benchmark that scores the citations of generated answers against sentence-level gold evidence.
It combines a human-audited gold set for evaluation with a larger silver release of 5{,}452 items for development and training. Our results lead to three conclusions.
First, in our setting, the LLM verifier we tested did not replace the human audit of generated evaluation data, because it missed errors that require reasoning across passages.
Second, citation scores depend on the citation rule and on the prompt.
Across the 13 models we evaluated, our exploratory analyses suggest that the most accurate models mostly place correct citations in the wrong position rather than cite unsupported evidence, and they largely cite every statement when asked to.
For less accurate models, in contrast, a larger share of the failures are unsupported or missing citations, which the instruction did not correct.
We therefore recommend that citation benchmarks report both the rule and the prompt.
Third, abstention remains an open problem, because every model we tested answers some questions whose passages hold no answer. These conclusions rest on one generator, one verifier and a small gold set, so they should be tested more broadly.

In future work, we plan to add a neutral-example and a zero-shot prompt condition that separate the effect of the instruction from that of the example. We also plan to add a second rater for the audit and the judge validation, larger open models, bridge questions that require an intermediate answer, and expert-domain data written in Vietnamese.

% ---- inlined from sections/declarations.tex
\backmatter

\section*{Data Availability}

Data will be made available on reasonable request.

\section*{CRediT authorship contribution statement}
 \textbf{Dai Ba Nguyen:} Conceptualization; Data curation; Formal analysis; Investigation; Methodology; Validation; Visualization; Writing - original draft. 
 
 \textbf{Tin Van Huynh:} Conceptualization; Data curation; Formal analysis; Investigation; Validation; Supervision; Writing - review \& editing. 
 
 \textbf{Kiet Van Nguyen:} Conceptualization; Formal analysis; Investigation; Methodology; Validation; Supervision; Writing - review \& editing. 

  \textbf{Ngan Luu-Thuy Nguyen:} Conceptualization; Formal analysis; Investigation; Methodology; Validation; Supervision; Writing - review \& editing.

\section*{Declaration of Competing Interest}
The authors declare that they have no known competing financial interests or personal relationships that could have appeared to influence the work reported in this article.

\section*{Ethics Approval}
The annotation concerned model-generated questions and answers over public passages and collected no personal data about the annotators beyond their labels; no ethics review was sought.
Telephone numbers and e-mail addresses in source passages were replaced by typed markers before any model was run or any item annotated.
Medical and legal answers in the benchmark are general information, not advice.
The second annotator, a native Vietnamese speaker who took part as an unpaid volunteer, gave written informed consent to participate and to the release of their pseudonymized labels.

\section*{Use of AI Tools}
The language models used as generators, judges, verifiers and translators in this study are described in Sections~\ref{sec:generation}, \ref{sec:verifier} and~\ref{sec:judges}.
In addition, AI assistants helped the authors write code and edit the text of this article, and, for the prediction audits only (judge, refusal and translation audits), an AI writing assistant drafted the free-text notes from labels the annotator had already decided. In the item audit, each annotator wrote their own notes. A human annotator made every labeling decision, and no statistic uses the notes.
The authors designed the study, checked all outputs and take full responsibility for the content of this article.

% ---- inlined from sections/appendix.tex
\begin{appendices}

\section{Detailed estimates}
\label{app:details}
\renewcommand{\thetable}{\arabic{table}}%
\setcounter{table}{17}%
This appendix gives the intervals and test statistics of the estimates that the main text reports as point values, with 95\% bootstrap intervals unless stated otherwise.
Table~\ref{tab:details} covers Sections~\ref{sec:analysis} to~\ref{sec:results}, and Table~\ref{tab:details2} covers Section~\ref{sec:discussion}.
Percentages are weighted as in the main text, and $^\ast$ marks exploratory estimates.

\noindent\begin{minipage}{\textwidth}\centering\eightpt
\setlength{\tabcolsep}{3pt}
\captionof{table}{Detailed estimates for Sections~\ref{sec:analysis} to~\ref{sec:results}.}
\label{tab:details}
\begin{tabular}{@{}>{\raggedright\arraybackslash}p{6.2cm}l>{\raggedright\arraybackslash}p{2.9cm}@{}}
\toprule
\textbf{Quantity} & \textbf{Estimate} & \textbf{Interval or test} \\
\midrule
\multicolumn{3}{@{}l}{\emph{Dataset analysis (Section~\ref{sec:analysis})}} \\
Rank correlation of question overlap with mean accuracy ($\rho$) & 0.05 & [$-$0.12, 0.21] \\
Agreement on answer support, \placeholder{verifier_eval:indep_fa6:answer_supported:n} items rated independently (AC1) & \placeholderii{verifier_eval:indep_fa6:answer_supported:value} & [\placeholderii{verifier_eval:indep_fa6:answer_supported:lo}, \placeholderii{verifier_eval:indep_fa6:answer_supported:hi}] \\
Generated test items rejected by the audit (\%, unweighted) & \placeholderpct{verifier_eval:defect_rate:test:value} & [\placeholderpct{verifier_eval:defect_rate:test:lo}, \placeholderpct{verifier_eval:defect_rate:test:hi}] \\
Generated test items rejected by the audit (\%, weighted) & 38.3 & [32.5, 44.5] \\
Defective items of the machine-translated expert domain (\%) & 33.3 & [22.2, 46.6] \\
\addlinespace
\multicolumn{3}{@{}l}{\emph{Experimental setup (Section~\ref{sec:setup})}} \\
Judges and annotator on citation validity ($\kappa$; AC1) & 0.79; 0.81 & \\
Raw sensitivity of the invalid decision of the judges & 0.93 & [0.85, 0.98] (Clopper--Pearson) \\
Raw specificity of the invalid decision of the judges & 0.88 & [0.81, 0.93] (Clopper--Pearson) \\
Weighted specificity (effective $n=$ 84) & 0.70 & [0.60, 0.79] \\
Specificity of the judges on support (\%) & 99.2 & [95.4, 100.0] \\
Corrected strict gap, labels of the annotator as reference (\%) & 56.0 & [46.1, 64.5] \\
Recall of the refusal detector (\%) & \placeholderpct{refusal_audit:recall:value} & [\placeholderpct{refusal_audit:recall:lo}, \placeholderpct{refusal_audit:recall:hi}] \\
\addlinespace
\multicolumn{3}{@{}l}{\emph{Results (Section~\ref{sec:results})}} \\
Pooled strict gap (\%) & 68.8 & [64.2, 73.4] \\
Pooled lenient gap (\%)$^\ast$ & 35.6 & [31.4, 38.7] \\
Judge agreement on correctness for Claude Sonnet 5.5 ($\kappa$)$^\ast$ & 0.20 & \\
\bottomrule
\end{tabular}
\end{minipage}\par\bigskip

\noindent\begin{minipage}{\textwidth}\centering\eightpt
\setlength{\tabcolsep}{3pt}
\captionof{table}{Detailed estimates for Section~\ref{sec:discussion}.}
\label{tab:details2}
\begin{tabular}{@{}>{\raggedright\arraybackslash}p{6.2cm}l>{\raggedright\arraybackslash}p{2.9cm}@{}}
\toprule
\textbf{Quantity} & \textbf{Estimate} & \textbf{Interval or test} \\
\midrule
\multicolumn{3}{@{}l}{\emph{Analysis and discussion (Section~\ref{sec:discussion})}} \\
Failing answers that fail only on placement, four most accurate (\%)$^\ast$ & 93 & [89, 96] \\
Failing answers that fail only on placement, other seven (\%)$^\ast$ & 32 & [26, 39] \\
Failing answers of the other seven whose first failing statement is supported but uncited (\%)$^\ast$ & 42 & [38, 48] \\
Accuracy and share of supported-but-uncited failures over models (Spearman $\rho$)$^\ast$ & 0.88 & [0.53, 1.00] \\
Strict gap, four most accurate minus other seven, one judge per family (points)$^\ast$ & $-29.0$ & [$-34.7$, $-22.7$] \\
Strict gap of the four most accurate, corrected per judge assignment (\%)$^\ast$ & 32.0 & [18.7, 45.1] \\
Per-statement instruction, four most accurate: change in strict gap (points)$^\ast$ & \ensuremath{-}36.1 & [\ensuremath{-}41.7, \ensuremath{-}30.9] \\
Per-statement instruction, four most accurate: change in accuracy (points)$^\ast$ & \ensuremath{-}1.2 & [\ensuremath{-}3.8, +1.2] \\
Per-statement instruction: strict gap on the 425 pairs correct in both conditions (\%)$^\ast$ & 51.5$\to$17.1 & \\
Closing fraction of Gemma-4-E2B (threshold 0.50)$^\ast$ & 0.49 & [0.16, 0.77] \\
Ranking by strict gap, NLI scorer and judges (Kendall $\tau$)$^\ast$ & 0.89 & \\
False-answer rate minus false-refusal rate (points)$^\ast$ & \AsPct{\placeholder{confirmatory:C2:point}} & [\AsPct{\placeholder{confirmatory:C2:lo}}, \AsPct{\placeholder{confirmatory:C2:hi}}]; Holm $p<0.001$ \\
Sailor2-8B, refusal on no-context items (\%) & 90 & [79, 98] \\
Sailor2-8B, answerable probe questions answered without passages (\%) & 93 & [90, 95] \\
Gold-passage coverage, single- minus two-passage questions & \placeholderii{confirmatory:C3:point} & Holm \pval{confirmatory:C3:p_holm} \\
Citations of hard minus easy distractors & \placeholderii{confirmatory:C4:point} & Holm \pval{confirmatory:C4:p_holm} \\
Translation: paired change in \acs{} over \placeholder{translate:delta:pooled:n} items (points) & \placeholderpct{translate:delta:pooled:value} & [\placeholderpct{translate:delta:pooled:lo}, \placeholderpct{translate:delta:pooled:hi}] \\
Translation: the same on Vietnam-specific questions (points) & \placeholderpct{translate:delta:vn_specific:value} & [\placeholderpct{translate:delta:vn_specific:lo}, \placeholderpct{translate:delta:vn_specific:hi}] \\
Translation: model ranking across languages (Kendall $\tau$) & \placeholderii{translate:tau:value} & [\placeholderii{translate:tau:lo}, \placeholderii{translate:tau:hi}] \\
Translations with a major error, English to Vietnamese (\%) & \placeholderpct{translate:mqm_major:en_vi:value} & [\placeholderpct{translate:mqm_major:en_vi:lo}, \placeholderpct{translate:mqm_major:en_vi:hi}] \\
Translations with a major error, Vietnamese to English (\%) & \placeholderpct{translate:mqm_major:vi_en:value} & [\placeholderpct{translate:mqm_major:vi_en:lo}, \placeholderpct{translate:mqm_major:vi_en:hi}] \\
Agreement on translation errors, 20 items ($\kappa$) & \placeholder{translate:mqm_kappa:value} & \\
\bottomrule
\end{tabular}
\end{minipage}\par\bigskip

\end{appendices}

% ---- inlined from main.bbl

\end{document}